\PassOptionsToPackage{table}{xcolor}
\documentclass{article}

\usepackage{iclr2027_conference,times}

\usepackage[T1]{fontenc}
\usepackage[utf8]{inputenc}
\usepackage{microtype}
\usepackage{amsmath,amssymb,mathtools}
\usepackage{graphicx,booktabs,array,multirow,makecell,tabularx}
\usepackage{colortbl}
\usepackage{flafter}
\usepackage{float}
\usepackage{placeins}
\usepackage{tikz}
\usetikzlibrary{arrows.meta,positioning,calc,shapes.geometric}
\usepackage{hyperref}
\hypersetup{hidelinks}
\usepackage{url}
\usepackage[capitalize,noabbrev]{cleveref}

\definecolor{gwblue}{HTML}{3F6F8F}
\definecolor{gworange}{HTML}{AD6847}
\definecolor{gwpass}{HTML}{276749}
\definecolor{gwfail}{HTML}{9B2C2C}
\definecolor{gwpassbg}{HTML}{C6F6D5}
\definecolor{gwfailbg}{HTML}{FED7D7}
\definecolor{gwunavailablebg}{HTML}{E2E8F0}
\definecolor{gwheaderbg}{HTML}{E5EDF5}
\definecolor{gwgroupbg}{HTML}{EEF3F7}
\definecolor{gwrowbg}{HTML}{F7F9FB}
\definecolor{gwtableheader}{HTML}{315E7A}
\definecolor{gwtablebodya}{HTML}{DFEBF3}
\definecolor{gwtablebodyb}{HTML}{F0F6F9}
\definecolor{gwtablegroup}{HTML}{CADDE9}
\definecolor{gwtablemuted}{HTML}{4B5563}
\definecolor{gwtableblue}{HTML}{315E7A}
\definecolor{gwtableorange}{HTML}{8A4E31}
\newcommand{\PassCell}{\textcolor{gwpass}{\bfseries\checkmark}}

\newcommand{\UnavailableCell}{\textcolor{gwtablemuted}{--}}

\newcommand{\UnavailableValue}[1]{\textcolor{gwtablemuted}{#1}}
\newcommand{\Three}[1]{\pgfmathprintnumber[fixed,fixed zerofill,precision=3]{#1}}
\newcommand{\GemmaCorrectImage}{-0.719018}

\newcommand{\GemmaNoRefresh}{3.459301}

\newcommand{\HOneGemmaEstimate}{3.671285}
\newcommand{\HOneGemmaHigh}{4.854749}

\newcommand{\HOneGemmaLow}{2.580837}
\newcommand{\HOneQwenEstimate}{5.781251}
\newcommand{\HOneQwenHigh}{8.072917}

\newcommand{\HOneQwenLow}{3.625000}
\newcommand{\HThreeGemmaEstimate}{7.302727}

\newcommand{\HThreeQwenEstimate}{2.142216}

\newcommand{\TransferPanelCount}{30}

\newcommand{\TransferMaxAdjustedQE}{8.9\!\times\!10^{-4}}
\newcommand{\TransferGemmaOmnibusQE}{293.732}
\newcommand{\TransferGemmaOmnibusP}{1.0\!\times\!10^{-6}}
\newcommand{\TransferGemmaOmnibusHolmP}{3.0\!\times\!10^{-6}}
\newcommand{\TransferBreadthP}{1.0}

\definecolor{gwplotink}{HTML}{243746}
\definecolor{gwplotmuted}{HTML}{4B5563}
\definecolor{gwplotgrid}{HTML}{E1E7EB}
\definecolor{gwplotband}{HTML}{F1F5F8}
\definecolor{gwplotteal}{HTML}{326F70}
\definecolor{gwplotequiv}{HTML}{E3EEE8}
\definecolor{gwplotorangeink}{HTML}{8A4E31}
\DeclareMathSizes{8.2}{8}{6}{5}
\DeclareMathSizes{7.8}{8}{6}{5}
\tikzset{
  gw plot/.style={x=1cm,y=1cm,font=\sffamily\fontsize{8.2}{9.2}\selectfont,
    text=gwplotink,line cap=round,line join=round},
  gw title/.style={anchor=west,font=\sffamily\bfseries\fontsize{9.2}{10.2}\selectfont},
  gw label/.style={font=\sffamily\fontsize{8.2}{9.2}\selectfont},
  gw tick/.style={font=\sffamily\fontsize{7.8}{8.8}\selectfont,text=gwplotmuted},
  gw number/.style={font=\sffamily\fontsize{8.2}{9.2}\selectfont},
  gw group/.style={font=\sffamily\bfseries\fontsize{8.2}{9.2}\selectfont},
  gw grid/.style={draw=gwplotgrid,line width=.45pt},
  gw axis/.style={draw=gwplotmuted,line width=.6pt},
  gw zero/.style={draw=gwplotmuted,line width=.85pt},
  gw interval/.style={line width=1.3pt},
  gw cap/.style={line width=.85pt},
  gw qwen/.style={circle,draw=gwblue,fill=gwblue,line width=.95pt,
    minimum size=5.4pt,inner sep=0pt},
  gw gemma/.style={rectangle,draw=gworange,fill=gworange,line width=.95pt,
    minimum size=5.2pt,inner sep=0pt},
  gw agreement/.style={diamond,draw=gwplotteal,fill=gwplotteal,
    minimum size=6pt,inner sep=0pt}
}

\Crefformat{equation}{#2Eq.\;(#1)#3}
\Crefformat{figure}{#2Figure #1#3}
\Crefformat{table}{#2Table #1#3}
\Crefformat{section}{#2Section #1#3}
\Crefname{appendix}{Appendix}{Appendices}

\newcommand{\coderepo}{\url{https://github.com/xzx34/State-Tracking-MLLM}}
\newcommand{\projectpage}{\url{https://xzx34.github.io/state-tracking-mllm/}}

\title{Understanding State Tracking in Multimodal LLMs: A Study of Final-State Sufficiency in Graph Reasoning}

\author{%
  Zixiang Xu$^{1*}$, Yuyang Peng$^{2*}$, Chenxiao Yu$^{1}$, Jiate Li$^{1}$, Yue Zhao$^{1}$ \\
  $^{1}$University of Southern California \quad
  $^{2}$University of California, Los Angeles\quad{\small $^{*}$Equal contribution}\kern-\tabcolsep \\
  {\small Project page:
  \href{https://xzx34.github.io/state-tracking-mllm/}{xzx34.github.io/state-tracking-mllm}
  \quad Code:
  \href{https://github.com/xzx34/State-Tracking-MLLM}{github.com/xzx34/State-Tracking-MLLM}}
}

\iclrfinalcopy

\begin{document}
\maketitle
\vspace{-10.96pt}%

\begin{abstract}
State tracking asks a model to answer questions about the state that a sequence of
updates produces. A multimodal large language model can answer such a question correctly
under two orders of the same updates even when the relative likelihood of the correct
answer differs between them, which accuracy does not reveal. We introduce final-state
sufficiency as a requirement on state tracking: once the final state is reached, the
answer distribution depends on that state alone. We also introduce a controlled test
using matched histories that add the same two edges to a graph in opposite orders while
keeping the final graph, question, candidate answers, and input modality fixed. We
measure the \emph{correct-answer margin}, the advantage in log-likelihood of the correct
answer over the strongest other candidate answer. From its change when updates are
reversed, we subtract that for a \emph{matched control}, a question of the same type
about a property the updates leave unchanged. When the update histories result in the
complete graph on four nodes, all seven models we tested violate final-state sufficiency
because their margins depend on the update order. For Qwen3-VL-8B and Gemma-4-12B, the
two models analyzed in detail, accuracy is perfect under both orders in four of the eight
combinations of model, question type, and input modality. In three of the four, the
correct-answer margin still depends on the order. For Gemma-4-12B, this dependence
extends to larger graphs across four non-complete graph families. In an interpretability
analysis of both models, activation patching replaces the hidden state at the final
prompt token with that from the other history. It transfers 80 to 96 percent of the
order effect from one history to the other. Evaluations of state tracking should therefore compare
the correct-answer margin across orders that reach the same state, even when accuracy is
perfect.
\end{abstract}

\section{Introduction}
\label{sec:intro}

State tracking requires a model to determine the state that results from an initial
state and a sequence of updates. Even when a multimodal large language model (LLM)
predicts the correct answer, its prediction can depend on more than the final state.
Two update histories can reach the same final state while the likelihood of the correct
answer relative to the other candidate answers differs between them. For example, when
two colleagues each add a meeting to a shared calendar, the calendar is the same
whichever entry arrives first, so a question about it should receive the same answer
with the same confidence. We introduce \emph{final-state sufficiency} as a requirement
on state tracking: once the final state is reached, a model's answer distribution may
depend on the history only through that state.

\begin{figure}[!t]
  \centering
  \includegraphics[width=\linewidth]{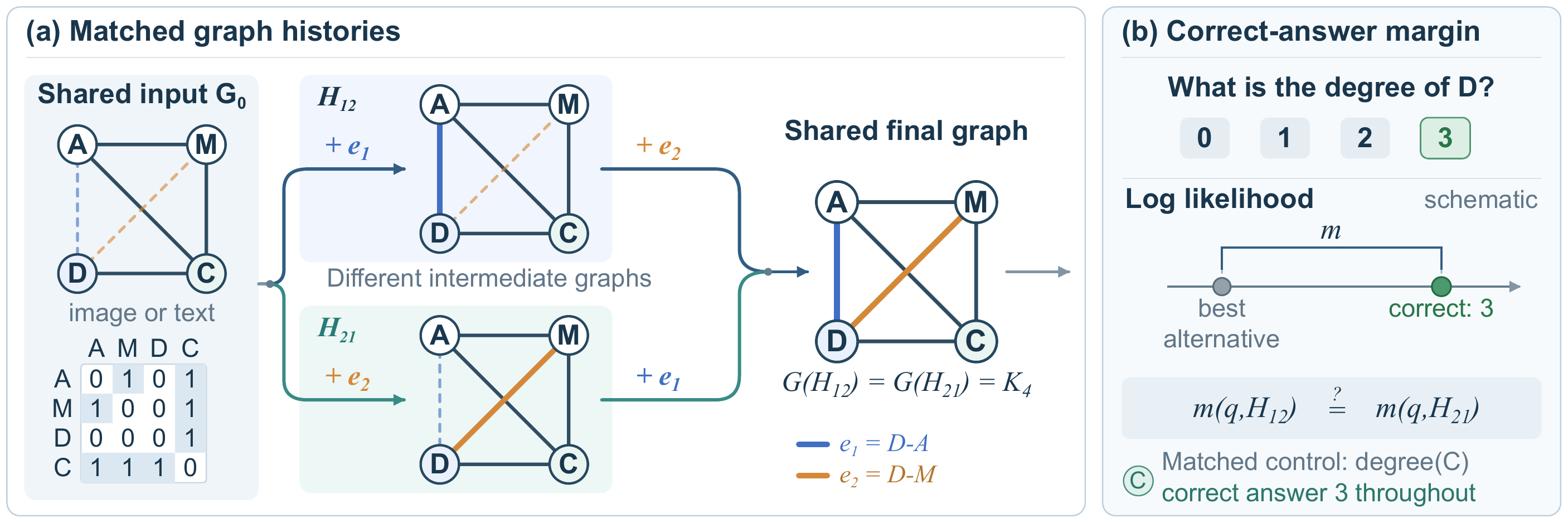}
  \caption{\textbf{Matched-history test of final-state sufficiency.}
  (a) One initial graph, shown as an image or adjacency matrix, receives
  the same two edge additions in opposite orders. Dashed colored segments mark
  absent edges; both histories reach $K_4$.
  (b) The degree question and candidate answers are shared. The
  correct-answer margin $m$ is the log-likelihood difference between the correct
  complete answer and its strongest alternative. Final-state sufficiency
  requires equal margins. The answer to the matched control,
  $\deg(C)=3$, remains the same throughout both histories. The formal test combines
  control-adjusted contrasts across modalities and question types
  (\Cref{sec:method-primary}).}
  \label{fig:matched-histories}
\end{figure}

Prior work on state tracking and dynamic reasoning asks whether models can follow
changing entities, recover intermediate states, or encode latent world structure
\citep{dalvi2018propara,richardson2022breakpoints,li2023othello}. Evaluations of
world-model coherence similarly test whether histories reaching the same state admit
consistent future continuations \citep{vafa2024world}. Other studies show that changing
the order of demonstrations, premises, or answer options can alter model predictions
\citep{lu2022promptorder,chen2024premise,pezeshkpour2024options}. Here we ask whether
update order changes the relative likelihood of the correct answer for a fixed question
about the final state. The prompt-order studies above rearrange static content, whereas we compare two
update orders that lead to the same final state, so equal answer likelihoods are
required and any difference violates the requirement. Accuracy alone does not detect
this dependence because the correct answer can remain ranked first while its relative
likelihood changes. We therefore compare the correct candidate answer with the
highest-scoring alternative, calling their log-likelihood difference the
\emph{correct-answer margin}. The margin is \mbox{positive} exactly when the correct
answer outranks every other candidate answer, and larger values indicate a greater
log-likelihood advantage. Unequal margins across histories reaching the same state
violate final-state sufficiency.

Graphs provide a controlled setting because their states and updates can be specified
exactly in text or images \citep{wang2023nlgraph,li2024visiongraph}. They meet the
three requirements of the test: two histories that provably reach the same state, a
finite set of candidate answers that can all be scored, and a matched unchanged
property for every property the updates change. \Cref{fig:matched-histories} shows our
construction. We take the complete graph on four nodes, $K_4$, remove two edges that
share a node, and restore them in opposite orders while keeping the final graph,
question, candidate answers, and input modality fixed. For a question about an updated
property, we measure the change in margin when the updates are reversed and subtract
the change for its \emph{matched control}, a question about an unchanged property, to
remove the effect of sentence order that is common to both questions. This difference
is the \emph{control-adjusted order contrast}. Within each modality, we compute the
difference between the control-adjusted order contrasts for node-degree and for
shortest-path questions. Our \emph{prespecified interaction} compares this difference
between text and image inputs, with its form and direction fixed before the held-out
evaluation. A nonzero interaction implies that at least one underlying history
comparison violates the required margin equality.

On held-out instances of these four-node graphs, all seven models violate
final-state sufficiency, and a joint test rejects equal margins after correction for
multiple comparisons. We analyze two \emph{core models} in detail: Qwen3-VL-8B-Instruct
\citep{bai2025qwen3vl} and Gemma-4-12B-it \citep{gemmateam2026gemma4}. Across these two
models, accuracy is perfect under both orders in four of the eight combinations of
model, question type, and modality, and in three of those four the margin still depends
on the order. Among the remaining five models, Qwen3.8-27B shows how stable accuracy
can remain despite order dependence. It answers 361 of 384 prompts correctly and
changes its answer in only 1 of 192 pairs. Yet its margin still depends on the order for
shortest-path questions in text, all of which it answers correctly under both orders.
In both core models, the prespecified interaction is positive and its 95\% interval
excludes zero, and the same holds when the interaction is averaged over two update
wordings.

Because the final graph in these experiments is always the complete graph $K_4$, we next
ask whether order dependence also occurs for other final graphs. We run a separate
held-out study of three models on five non-complete graph families at six and eight
nodes. Before testing order dependence, we run \emph{competence screening} on separate
instances to verify that a model can answer graph questions and apply both updates.
After correction for multiple comparisons, the margins of
Gemma-4-12B-it depend on the update order in
all seven combinations of graph family and size where it passes competence screening,
spanning four graph families. For shortest-path questions on images, 21 combinations of
model, graph family, and size pass competence screening in this condition across the three
models, and in 18 of them, which include results from all three models, the 95\% interval of the
control-adjusted order contrast lies below zero.

We next examine whether providing a \emph{final-state description} reduces the
difference between the margins when the same final graph is reached from two different
initial graphs. In a separate experiment with one update, the prompt gives the same
instruction to add an edge for two initial graphs: the edge is absent in one and
already present in the other. We form the \emph{one-update contrast} from the two
margins in the same way as the prespecified interaction. Adding a correct text or image
final-state description reduces the magnitude of this contrast in three of the four
combinations of core model and description format.

Finally, we investigate where in the model the order effect arises. We compare the
hidden states of the two core models using \emph{representational similarity}
\citep{kriegeskorte2008rsa}. For each model, the changes in the hidden states between
the two orders form a pattern across the questions and their matched controls, and
representational similarity is the correlation of these patterns between the two
models. At the final token of the prompt, this similarity is close to zero. We then use
\emph{activation patching} \citep{geiger2021causal} to replace hidden states with those
from the opposite history. At the final token of the prompt, patching transfers 80\% to
96\% of the prespecified interaction from one history to the other. Controls show that
hidden states from other questions and graph instances also change the interaction at
this position. By contrast, patching at the tokens of the second update leaves the
interaction unchanged.

In summary, the key contributions of this work include:
\textbf{Final-state sufficiency.} We introduce the requirement that a model's answer
distribution depend on the update history only through the final state, which makes
order dependence a testable violation even when every answer is correct.
\textbf{A controlled test.} We develop a test of this requirement that uses matched
controls to remove the effect of sentence order common to both questions and that
applies to any task meeting the three requirements stated above for graphs.
\textbf{Order dependence behind correct answers.} We show that models can answer
correctly while their correct-answer margins depend on how the final state was reached,
so evaluations of state tracking should compare margins across orders reaching the same
state, alongside accuracy.
\textbf{Internal analysis of the order effect.} We show through activation patching that
hidden states at the final token of the prompt transfer most of the prespecified
interaction between histories, whereas those at the tokens of the second update leave it
unchanged.

\section{Related Work}
\label{sec:related}

\looseness=-1 State-tracking benchmarks evaluate whether a model recovers the state produced by a
sequence of changes, both in text
\citep{dalvi2018propara,tandon2020openpi,kim2023entity,li2025state} and, in MET-Bench,
with actions given as text or images \citep{cohen2025metbench}. Mechanistic studies ask how that
state is held or computed inside the network, using probes, representational comparisons,
and activation patching
\citep{li2023othello,feng2025propositional,li2025state,kriegeskorte2008rsa,kornblith2019similarity,meng2022locating,geiger2024alignments};
our internal analysis uses comparisons of representations and activation patching.
Final-state sufficiency adds a requirement to this line of work: the answer distribution
of a model must depend on the update history only through the final state. At the
behavioral level, \citet{vafa2024world} test a related notion of world-model coherence by
comparing the continuations a model accepts after two histories that reach the same state.
If final-state sufficiency holds, reversing two updates to a graph that yield the same
final state in either order leaves the correct-answer margin unchanged; we measure whether
the margin of multimodal LLMs is equal under both orders. Graphs make this comparison
exact because adding the same two edges in either order provably yields the same graph.
They also allow the initial graph to be given either in text or as an image
\citep{wang2023nlgraph,li2024visiongraph,babaiee2025visual,sun2026graphverse}.

Exchanging two updates also exchanges two sentences in the prompt, which connects our test
to studies of order sensitivity. Language-model predictions change with the order of
demonstrations, answer options, and context blocks
\citep{lu2022promptorder,pezeshkpour2024options,ok2026prompt}, and multimodal LLMs show
similar sensitivity across images and mixed text and image inputs \citep{tan2024order}, as
also found in the concurrent study of \citet{paruchuri2026same}. Those manipulations
rearrange static content, whereas our matched histories pass through different
intermediate states before reaching the same final state. Premise reordering, which
permutes the premises of logical and mathematical problems to assess changes in accuracy
\citep{chen2024premise}, is the closest manipulation, and our test differs from it in
three ways. First, the final graph is identical under both orders, so any difference in
answer likelihoods violates final-state sufficiency. Second, the correct-answer
margin compares the correct answer with its strongest alternative, so it
registers a change even when the most likely answer, and therefore accuracy, remains the
same. Third, the matched control question follows the same two update sentences, and
subtracting the change in its margin cancels an effect of sentence order common to both
questions. The test follows behavioral invariance testing \citep{ribeiro2020checklist} and
consistency measurement \citep{elazar2021consistency}, and it complements accuracy-based
benchmarks on dynamic graphs \citep{zhang2024llm4dyg}. \Cref{app:related-work} expands on
these connections.

\section{Testing Final-State Sufficiency with Matched Graph Histories}
\label{sec:framework}

We compare correct-answer margins across graph histories that differ in the order of the
same two updates while preserving the initial graph, the final graph, the question, and
the candidate answers.

\subsection{Final-state sufficiency and the correct-answer margin}
\label{sec:method-definition}

Consider a model given an initial graph $G_0$, a sequence of updates $h=(u_1,\ldots,u_L)$,
and a question about the resulting graph. Each $u_j$ denotes the graph operation specified
by an update, giving the final graph $G(h)=(u_L\circ\cdots\circ u_1)(G_0)$. We consider
questions $q$ whose correct answer depends only on this final graph. Final-state
sufficiency requires the model's answer distribution to depend on $h$ only through $G(h)$.
Let $P(a\mid q,h)$ be the model's likelihood of a complete answer $a$, with the shared
initial graph, modality, and answer format left implicit. For two histories under this
fixed task, the requirement is
\begin{equation}
 G(h)=G(h')
 \quad\Longrightarrow\quad
 P(a\mid q,h)=P(a\mid q,h')
 \quad\text{for every }a\in\mathcal A(q),
 \label{eq:final-state-equality}
\end{equation}
where $\mathcal A(q)$ is the finite set of candidate answers: the complete answers that
the question admits, both correct and incorrect. The requirement applies to the likelihood
of every candidate answer.

Accuracy cannot detect a change in answer likelihoods when the correct answer remains
ranked first. To measure the advantage of the correct complete answer $a^\star$ over its
closest competitor, we compare it with the most likely alternative. Writing $\mathcal
A^-(q)=\mathcal A(q)\setminus\{a^\star\}$, we define the \emph{correct-answer margin} as
\begin{equation}
 m(q,h)=\log P(a^\star\mid q,h)
 -\max_{a\in\mathcal A^-(q)}\log P(a\mid q,h).
 \label{eq:margin}
\end{equation}
The margin is positive exactly when the correct answer outranks every other candidate
answer, and larger values indicate a greater log-likelihood advantage. Thus
\Cref{eq:final-state-equality} requires equal margins for histories reaching the same
graph. Unequal margins refute final-state sufficiency.

\textbf{Task and scoring.} The input is one prompt: the initial graph, given as an
adjacency matrix in text or as an image, followed by the update sentences and a question.
The output is the log-likelihood that the model assigns to each candidate answer appended
to the prompt, and no response is sampled. In the text example of \Cref{app:task-primary},
the prompt gives a graph on the nodes A, C, D, and M, adds the edges between D and A and
between D and M, and asks ``What is the degree of D?'' The candidate answers are
$\{0,1,2,3\}$ and the correct answer is 3, so the margin is the log-likelihood of ``3''
minus the largest log-likelihood among ``0'', ``1'', and ``2''. Logarithms are natural.

\subsection{Matched histories and the primary behavioral estimand}
\label{sec:method-primary}

To vary update order without changing the initial or final graph, we begin with $K_4$, the
complete graph on four nodes, and remove two edges $e_1,e_2$ that share an endpoint
(\Cref{fig:matched-histories}). History $H_{12}$ adds $e_1$ and then $e_2$; $H_{21}$ adds
them in reverse order. Each addition changes the graph when applied, and both histories
end at $K_4$. Within a history pair, the initial graph and its modality, the question, and
the candidate answers are fixed; only the two update statements exchange positions.

The initial graph is presented as a textual adjacency matrix or an image; updates and
questions remain textual in both cases. Degree questions ask about local adjacency,
whereas shortest-path questions ask about paths between nodes. Within each question type,
an \emph{update-relevant} question concerns a property changed by the additions, and its
\emph{matched control} concerns a property that neither addition changes. In
\Cref{fig:matched-histories}, for example, the degree of $D$ increases from one to three,
while the degree of $C$ remains three.

A \emph{matched graph instance} comprises both histories and all question and modality
conditions for one assignment of node labels, questions, and layout. All behavioral
quantities are computed separately for each model. Let $i\in\{1,\ldots,24\}$ index the
held-out instances, $M\in\{T,I\}$ the text or image modality, and $Q\in\{d,\mathrm{sp}\}$
the degree or shortest-path question type. With $r=A$ for the update-relevant role and
$r=U$ for the unchanged control role, write $m^r_{i,M,Q}(H)$ for the corresponding margin.
We define the \emph{order contrast} and its matched-control adjustment as
\begin{equation}
\begin{aligned}
 \Delta^r_{i,M,Q}
 &=m^r_{i,M,Q}(H_{21})-m^r_{i,M,Q}(H_{12}),\\
 E_{i,M,Q}
 &=\Delta^A_{i,M,Q}-\Delta^U_{i,M,Q}.
\end{aligned}
\label{eq:history-contrast}
\end{equation}
Thus $\Delta^r_{i,M,Q}$ measures the signed change in margin when the updates are
reversed, and $E_{i,M,Q}$ compares that change between the updated and unchanged
properties (\Cref{app:task-primary,app:prompts}).

The primary comparison tests whether the input modality changes the difference between the
control-adjusted order contrasts for degree and for shortest path. This gives the
prespecified interaction for each instance and its held-out mean:
\begin{equation}
\begin{aligned}
 \Psi_i
 &=\bigl(E_{i,T,d}-E_{i,T,\mathrm{sp}}\bigr)
   -\bigl(E_{i,I,d}-E_{i,I,\mathrm{sp}}\bigr),\\
 \widehat\theta
 &=\frac{1}{24}\sum_{i=1}^{24}\Psi_i.
\end{aligned}
\label{eq:primary-estimand}
\end{equation}
A positive $\widehat\theta$ means that the degree-minus-shortest-path difference is
greater under text than under images. Additive effects of modality and question type
cancel in this comparison.

Final-state sufficiency requires every $\Delta^r_{i,M,Q}$ to be zero, which in turn
requires $\widehat\theta=0$. A nonzero interaction therefore implies a violation in at
least one underlying history comparison. Our directional hypothesis is \emph{H1}:
$\widehat\theta>0$. Its positive orientation was selected on development examples and
fixed before held-out evaluation.
\Cref{app:method-details-estimands,app:method-details-inference} give the derivation and
the inference procedure.

\subsection{Extending the equality test beyond $K_4$}
\label{sec:method-topology}

The $K_4$ construction isolates update order when the final graph is complete. To examine
whether order dependence also occurs when the final graph is not complete, we extend the
paired construction to other graph families and sizes. Within each pair, the order of the
two additions is reversed, and the final graph, the question, and the candidate answers
remain fixed. We retain both modalities, both question types, and their matched controls.

Before interpreting history differences, we check whether a model can answer the graph
questions and incorporate both requested updates. This \emph{competence screening} uses
independent instances, and eligibility depends only on the screening criteria. For each
eligible configuration of model, graph family, and graph size, a joint test asks whether
the four control-adjusted order contrasts, text and image crossed with degree and shortest
path, are all zero. This joint test examines the same necessary condition as the
prespecified interaction, equality of margins, but also detects contrasts of different
sign that can cancel in a single linear combination. The graph constructions, screening
criteria, and joint inference are specified in
\Cref{app:transfer-design,app:transfer-eligibility,app:transfer-estimands}.

\subsection{Final-state descriptions as a separate diagnostic}
\label{sec:method-final-state}

We next ask whether an explicit description of the final graph reduces the difference
between the correct-answer margins under two histories that result in this graph. This
diagnostic compares two one-update conditions: a \emph{graph-changing} update adds an edge
$e^\star$ to $K_4\setminus\{e^\star\}$, whereas a \emph{state-preserving} update requests
the same addition when $e^\star$ is already present in $K_4$. Both conditions end at $K_4$
with the same question and candidate answers. They start from different initial graphs,
whereas the $K_4$ core study (\Cref{sec:method-primary}) reverses two updates from one
initial graph.

We test four conditions that differ in the description the prompt gives between the update
and the question: no description ($c_0$), the correct final graph in text ($c_T$) or as an
image ($c_I$), and a stale image of $K_4\setminus\{e^\star\}$ ($c_S$). Whenever a
description is present, the prompt instructs the model to use it as the current graph
(\Cref{app:task-final-state,app:prompts}).

For each condition $c$, the margin under the state-preserving update minus the margin
under the graph-changing update takes the place of the order contrast in
\Cref{eq:history-contrast}. We keep the matched-control adjustment, average the adjusted
contrasts over the question pairs of each type, and compute the interaction of
\Cref{eq:primary-estimand}. The mean over the 24 instances is the \emph{one-update
contrast} $\widehat\theta^{\mathrm{final}}_c$ (\Cref{app:method-details-estimands}). For
$F\in\{T,I\}$, we compare a correct description against no description, and we compare the
stale image against the correct image, which keeps the format fixed and changes the graph
that is shown:
\begin{equation}
\begin{aligned}
 \widehat\tau_F
 &=\left|\widehat\theta^{\mathrm{final}}_{c_0}\right|
   -\left|\widehat\theta^{\mathrm{final}}_{c_F}\right|,\\
 \widehat\xi
 &=\left|\widehat\theta^{\mathrm{final}}_{c_S}\right|
   -\left|\widehat\theta^{\mathrm{final}}_{c_I}\right|.
\end{aligned}
\label{eq:final-state-diagnostics}
\end{equation}
A positive $\widehat\tau_F$ means that the correct description reduces the size of the
contrast (\emph{H2}), and a positive $\widehat\xi$ means that the stale image leaves a
larger contrast than the correct one (\emph{H3}).

\subsection{Internal states: similarity, influence, and selectivity}
\label{sec:method-internal}

The internal analyses use the matched histories $H_{12}$ and $H_{21}$ to examine how the
internal states change with the update order and whether those states influence the
prespecified interaction. At one fixed decoder layer per model, we record residual-stream
states at the \emph{second-update span}, the tokens of the second update
($\ell=\mathrm{upd}$), and at the \emph{pre-answer position}, the final prompt token
before the answer ($\ell=\mathrm{ans}$); exact sites are given in \Cref{app:sites}.

\textbf{Representational similarity.} Reversing the updates may change a model's hidden
states in similar ways for two questions, and we ask whether the same pairs of questions
show similar changes in the other model \citep{kriegeskorte2008rsa}. Each model has one
history-difference vector for each of the four combinations of question type and role,
namely the mean hidden state over the selected tokens under $H_{21}$ minus that under
$H_{12}$. Their six pairwise cosine dissimilarities form the entries of the
representational dissimilarity matrix of a model, and the Spearman correlation of these
dissimilarities between the two models is the representational similarity. We report it at
the pre-answer position, where the question has been read
(\Cref{app:method-details-geometry}). At the second-update span, the question has not yet
been read, so the history-difference vectors coincide up to numerical noise and the
correlation (mean $.964$ per modality) is uninformative (\Cref{app:similarity}).

\textbf{Causal influence.} To test whether the recorded states influence the prespecified
interaction, we use activation patching \citep{geiger2021causal,zhang2024patching}.
Leaving the prompt unchanged, we replace the state under the target history with the state
under the other matched history, the donor. The target $H_s$ and donor $H_t$, with
$(s,t)\in\{(12,21),(21,12)\}$, share the model, graph instance, modality, and question,
and differ only in update order. Writing $Z_\ell(H)$ for the tensor of selected token
states, we interpolate as
\begin{equation}
 \widetilde Z^{\,s\leftarrow t}_\ell(\alpha)
 =(1-\alpha)Z_\ell(H_s)+\alpha Z_\ell(H_t),
 \qquad \alpha\in[0,1].
 \label{eq:intervention}
\end{equation}
Here $\alpha=0$ keeps the target state and $\alpha=1$ replaces it completely. We take the
resulting change in correct-answer margins, align both directions with the sign convention
of \Cref{eq:history-contrast}, apply the control adjustment, and compute the interaction
of the primary test. Dividing this mean effect by $\widehat\theta$ gives the normalized
effect $\widehat\eta$, for which a value of one corresponds to the observed interaction
(\Cref{app:method-details-intervention}).

\textbf{Selectivity controls.} At the pre-answer position, we test whether the effect of
patching at full strength is specific to the matched history and question. We measure
margin changes on matched-control questions, compare patching with the matched donor
against random perturbations of equal norm, and test two kinds of alternative donors: one
with the same answer from another instance, and one with a different question from the
same instance. Each of these effects must be small relative to the effect of the matched
donor. Selectivity requires all prespecified criteria to be met; the thresholds and
decision rule are in \Cref{app:method-details-selectivity}.

\section{Experiments}
\label{sec:experiments}

We test whether reversing two updates changes the correct-answer margin when the final
graph and the question are fixed, first on the core $K_4$ graphs and then on larger
graphs. A separate diagnostic examines whether a final-state description reduces the
one-update contrast, and the internal analysis examines at which token positions
activation patching changes the prespecified interaction.

\subsection{Experimental setup}

We evaluate Qwen3-VL-8B-Instruct \citep{bai2025qwen3vl} and Gemma-4-12B-it
\citep{gemmateam2026gemma4}, hereafter Qwen3-VL and Gemma, on 24 held-out matched graph
instances in the core $K_4$ study. Each graph is presented as text and as an image. For
each modality, there are questions about degree and shortest path, and each
update-relevant question is paired with a matched control. Presenting every question under
both orders gives 192 matched pairs, or 384 prompts per model. After the core study, we
scored five further models on the same 384 prompts with the joint test fixed in advance:
Qwen3.5-4B, Qwen3.5-9B \citep{qwen2026qwen35}, Qwen3.8-27B, Gemma-4-E4B, and
Gemma-4-26B-A4B. The final-state-description diagnostic uses 24 matched instances of the
one-update design in \Cref{sec:method-final-state}. Prompt and model details appear in
\Cref{app:task,app:models}.

The extension to larger graphs evaluates the two core models and Qwen3.5-9B on five
non-complete graph families at $n\in\{6,8\}$ nodes. Each combination of family and size
has 32 held-out instances, which differ in node labels and image layout. Each combination
of model, graph family, and size is one configuration, giving 30 configurations in total.
An independent competence screening examines task competence, edge recognition, update
incorporation, and response parsing before a configuration enters the test of order
dependence (\Cref{app:transfer-design,app:transfer-eligibility}).

The internal analyses use the core $K_4$ histories at a fixed layer near 80\% of decoder
depth in each model (\Cref{app:sites}). We resample matched instances for the 95\%
bootstrap intervals. The confirmatory tests preserve the pairing within instances and
adjust for multiple comparisons within each prespecified family of tests
(\Cref{app:method-details-inference,app:transfer-estimands}).

\subsection{Order dependence on the core graphs}
\label{sec:exp-primary}

\begin{table}[!htbp]
\centering
\caption{The most likely answer seldom changes with the order on the held-out core graphs, yet margin equality is rejected for all seven models. Holm correction applies separately to rows 1--2 and 3--7. Bold $E$ values have 95\% intervals excluding zero. \textdagger{} marks conditions in which all 48 pairs, including the controls, are answered correctly in both orders.}
\label{tab:seven-checkpoints}
\makeatletter
\let\savedrulecolor\CT@arc@
\begingroup
\setlength{\parskip}{0pt}\normalfont\fontsize{8.1}{10}\selectfont
\definecolor{cpInk}{HTML}{19364C}
\definecolor{cpMuted}{HTML}{526B7D}
\definecolor{cpLine}{HTML}{BED0DD}
\definecolor{cpHead}{HTML}{DCE8F1}
\definecolor{cpTest}{HTML}{EAF5F2}
\definecolor{cpBand}{HTML}{F7FAFC}
\definecolor{cpBlue}{HTML}{244E9C}
\definecolor{cpAmber}{HTML}{994816}
\definecolor{cpGreen}{HTML}{246A44}
\setlength{\aboverulesep}{0pt}\setlength{\belowrulesep}{0pt}
\setlength{\tabcolsep}{2.15305pt}
\renewcommand{\arraystretch}{1}
\newcommand{\cpRow}{\rule[-3.55pt]{0pt}{12.5pt}}
\newcommand{\cpBoth}[1]{\kern-3.8pt#1\kern3.8pt}
\newcommand{\cpCount}[3]{%
  \makebox[18pt][r]{#1#3}\hspace{13pt}%
  \raisebox{.12em}{\textcolor{#2}{\rule{\dimexpr 38pt*#3/24\relax}{.42em}}%
  \textcolor{cpLine!65!white}{\rule{\dimexpr 38pt-38pt*#3/24\relax}{.42em}}%
  \llap{\makebox[38pt]{\textcolor{white}{\rule{.44pt}{.42em}}}}}}
\newcommand{\changes}[2]{\cpCount{}{#1}{#2}}
\newcommand{\minChanges}[2]{\cpCount{\bfseries}{#1}{#2}}
\newcommand{\perfectE}{\kern.6pt\raisebox{1.2pt}{\textcolor{cpGreen}{\textbf{\textdagger}}}}
\newcommand{\cpEffect}[2]{\makebox[27pt][r]{#1\makebox[4.1pt][l]{#2}}}
\newcommand{\plainE}[2]{\cpEffect{\textcolor{cpMuted}{#1}}{#2}}
\newcommand{\strongE}[2]{\cpEffect{\textbf{#1}}{#2}}
\newcommand{\cpSubhead}[1]{\makebox[27pt]{#1\hspace{3pt}}}
\arrayrulecolor{cpInk}
\noindent\color{cpInk}%
\begin{tabular}{l c c l c cc cc}
\toprule[.8pt]
\rowcolor{cpHead}
\rule[-3.83pt]{0pt}{13.1pt} & \textbf{384 prompts} &
\multicolumn{2}{c}{\textbf{192 matched pairs}} &
\textbf{Joint test} & \multicolumn{2}{c}{\textbf{Text (mean \textit{E})}} &
\multicolumn{2}{c}{\textbf{Image (mean \textit{E})}} \\
\noalign{\vskip-.38pt}
\arrayrulecolor{cpMuted!80!cpHead}
\cmidrule[.38pt](lr){2-2}\cmidrule[.38pt](lr){3-4}\cmidrule[.38pt](lr){5-5}
\cmidrule[.38pt](lr){6-7}\cmidrule[.38pt](lr){8-9}
\rowcolor{cpHead!55!white}
\cellcolor{cpHead}\rule[-3.55pt]{0pt}{12.95pt}%
\raisebox{6.5pt}[0pt][0pt]{\textbf{Model}} & Correct & \cpBoth{Both correct} &
\kern-2pt\makebox[29pt][r]{Changed}\hspace{4pt}%
\textcolor{cpMuted}{\makebox[38pt]{\rlap{0}\hfill 12\hfill\llap{24}}} &
Holm \textit{p} & \cpSubhead{Degree} & \cpSubhead{Path} &
\cpSubhead{Degree} & \cpSubhead{Path} \\
\arrayrulecolor{cpInk}\midrule[.45pt]
\rowcolor{cpBand}\cpRow \textcolor{cpBlue}{Qwen3-VL-8B} & 306 & \cpBoth{147} & \changes{cpBlue}{12} & \cellcolor{cpTest}0.000254 &
    \strongE{+1.573}{\perfectE} & \strongE{\textminus{}2.167}{} & \plainE{\textminus{}0.208}{\perfectE} & \strongE{+1.833}{} \\
\rowcolor{white}\cpRow \textcolor{cpAmber}{Gemma-4-12B} & \textbf{366} & \cpBoth{\textbf{181}} & \changes{cpAmber}{4} & \cellcolor{cpTest}0.000004 &
    \strongE{+0.609}{\perfectE} & \strongE{\textminus{}3.623}{\perfectE} & \plainE{+0.150}{} & \plainE{\textminus{}0.412}{} \\
\arrayrulecolor{cpMuted}\midrule[.4pt]
\rowcolor{cpBand}\cpRow \textcolor{cpBlue}{Qwen3.5-4B} & 253 & \cpBoth{116} & \changes{cpBlue}{21} & \cellcolor{cpTest}0.002660 &
    \plainE{\textminus{}0.177}{\perfectE} & \strongE{+0.654}{} & \plainE{+0.005}{} & \plainE{\textminus{}0.060}{} \\
\rowcolor{white}\cpRow \textcolor{cpBlue}{Qwen3.5-9B} & 230 & \cpBoth{110} & \changes{cpBlue}{10} & \cellcolor{cpTest}0.000468 &
    \plainE{+0.068}{\perfectE} & \plainE{\textminus{}0.005}{} & \plainE{\textminus{}0.135}{\perfectE} & \strongE{\textminus{}0.926}{} \\
\rowcolor{cpBand}\cpRow \textcolor{cpBlue}{Qwen3.8-27B} & 361 & \cpBoth{180} & \minChanges{cpBlue}{1} & \cellcolor{cpTest}0.002325 &
    \plainE{\textminus{}0.156}{\perfectE} & \strongE{\textminus{}0.547}{\perfectE} & \plainE{\textminus{}0.167}{} & \plainE{\textminus{}0.344}{} \\
\rowcolor{white}\cpRow \textcolor{cpAmber}{Gemma-4-E4B} & 310 & \cpBoth{148} & \changes{cpAmber}{15} & \cellcolor{cpTest}0.026536 &
    \plainE{+0.354}{} & \strongE{+0.677}{\perfectE} & \plainE{+0.104}{} & \strongE{+1.775}{} \\
\rowcolor{cpBand}\cpRow \textcolor{cpAmber}{Gemma-4-26B-A4B} & 297 & \cpBoth{139} & \changes{cpAmber}{19} & \cellcolor{cpTest}0.000170 &
    \plainE{+1.643}{} & \strongE{\textminus{}3.172}{} & \plainE{+2.038}{} & \plainE{+0.238}{} \\
\arrayrulecolor{cpInk}\bottomrule[.8pt]
\end{tabular}%
\endgroup
\par
\global\let\CT@arc@\savedrulecolor
\makeatother
\end{table}

\textbf{The correct-answer margin depends on the update order in all seven models,
although the most likely answer rarely changes.} In \Cref{tab:seven-checkpoints}, after
Holm adjustment we reject the joint hypothesis that all four control-adjusted order
contrasts are zero in every model, with a maximum adjusted $p$-value of $0.027$.
Qwen3.8-27B answers 361 of 384 prompts correctly and changes its answer in only 1 of 192
pairs. On shortest-path questions in text, all answers are correct under both orders, yet
the control-adjusted order contrast is $-0.547$ with a 95\% interval of $[-0.766, -0.328]$
(\Cref{tab:checkpoints}). The conditions in which the effect occurs and the direction of
the effect differ between models.

\textbf{Accuracy is perfect under both orders in four of the eight conditions of the two
core models, and in three of those four the correct-answer margin still depends on the
order.} The three conditions whose 95\% intervals exclude zero are degree in text for both
models and shortest path in text for Gemma. The fourth is degree on images for Qwen3-VL,
where the interval includes zero.

\begin{figure}[!tbp]
\centering
\includegraphics[width=\linewidth]{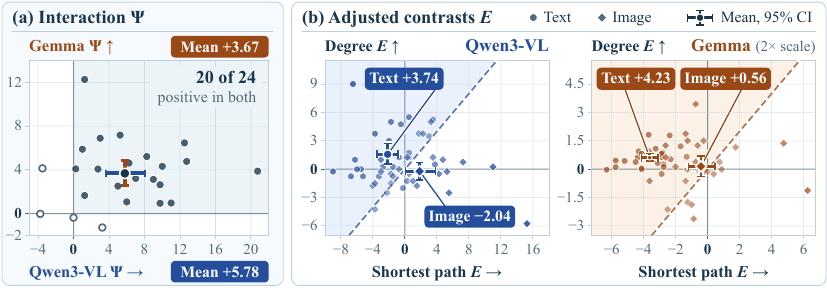}
\caption{Both mean interactions are positive. In (b), the mean for text lies above the line of equality in both models, whereas the mean for images lies below it only for Qwen3-VL. Filled dots in (a) mark instances with positive interactions in both models. In (b), small marks pair each instance's contrasts and labels give the mean differences (degree minus shortest path) in nats. Whiskers show 95\% bootstrap intervals.}
\label{fig:primary-results}
\end{figure}

\textbf{The prespecified interaction is positive in both core models.} In
\Cref{fig:primary-results}a, it is $\widehat\theta=\Three{\HOneQwenEstimate}$ ($95\%$ CI
$[\Three{\HOneQwenLow},\Three{\HOneQwenHigh}]$) for Qwen3-VL and
$\widehat\theta=\Three{\HOneGemmaEstimate}$
($[\Three{\HOneGemmaLow},\Three{\HOneGemmaHigh}]$) for Gemma. Both multiplicity-adjusted
tests support a positive interaction, and the interaction is positive in 21 of the 24
instances for each model (\Cref{app:behavior-confirmatory}).

\textbf{The conditions that produce the interaction differ between the two models.} Panel
(b) of \Cref{fig:primary-results} shows, for Qwen3-VL, a degree contrast above the
shortest-path contrast in text and below it on images. For Gemma, the degree contrast
exceeds the shortest-path contrast in both modalities, and the shortest-path contrast in
text, $-3.623$, is the largest effect in absolute value across both models
(\Cref{app:behavior-decomposition}).

\textbf{The interaction is positive in both core models when averaged over two wordings of
the updates.} The second wording exchanges the two node names in every update sentence
while leaving the graph, the question, and the candidate answers unchanged. In
\Cref{tab:wording-control}, the rewording itself also changes the margins of Qwen3-VL,
whose interaction under the new wording alone has an interval that includes zero
(\Cref{app:wording-control}).

\subsection{Order dependence on larger graphs}
\label{sec:exp-topology}

\begin{figure}[!htbp]
\centering
\includegraphics[width=\linewidth]{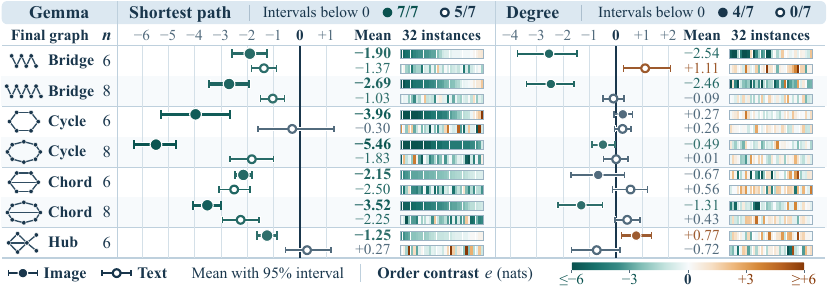}
\caption{With image input, Gemma's shortest-path contrast is negative for every instance of the eight-node cycle and of the chord graphs at both sizes. Gray numbers mark means whose pointwise 95\% cluster bootstrap interval contains zero. Each row's four strips show the same 32 instances sorted by image shortest-path contrast.}
\label{fig:transfer-condition-contrasts}
\end{figure}

\textbf{Gemma's order dependence extends to larger graphs from four families.} Seven
configurations pass the competence screening, comprising 224 held-out instances. They
cover component bridging, cycle closure, and the symmetry-breaking chord at both $n=6$ and
$n=8$, together with hub attachment at $n=6$. In all seven, the joint null hypothesis is
rejected after Holm correction over all \TransferPanelCount{} prespecified comparisons,
with a maximum adjusted $p$-value of $\TransferMaxAdjustedQE$. Every configuration of the
two Qwen models fell below a screening threshold in at least one condition, so the
prespecified breadth criterion (order dependence in at least three of the five graph
families, each in at least two models and at both sizes) was not met
(\Cref{app:transfer-scope}).

\textbf{When the screening thresholds are applied to one condition at a time, 18 of the 21
passing conditions with shortest-path questions on images have a control-adjusted order
contrast whose interval lies below zero.} This covers all three models: 5 of 5 for
Qwen3-VL, 7 of 8 for Gemma, and 6 of 8 for Qwen3.5-9B. A configuration passes only when
every one of its conditions passes, so a single condition can qualify in a configuration
that does not. \Cref{fig:transfer-condition-contrasts} shows the condition-level contrasts
for Gemma's seven configurations, where all seven image shortest-path intervals and five
of seven text shortest-path intervals lie below zero while degree contrasts vary in sign.
Full condition estimates and eligibility decisions appear in
\Cref{tab:condition-contrasts} and \Cref{app:transfer-results,app:transfer-checkpoints}.

\textbf{An earlier exploratory study found that the correct-answer margin also differs
between two histories that reach the same graph with one update.} One history adds or
removes an edge; the other starts from the final graph and includes an instruction that
leaves the graph unchanged. Here, the contrast is the control-adjusted margin difference
between the two histories, and a positive value means that, relative to the matched
control, the margin is smaller after the graph-changing update. Across 26 graph settings
from seven graph families with 4 to 10 nodes (\Cref{app:broader-experiments}), Gemma shows
this positive contrast with text input and no description in 13 of 17 eligible settings
for edge additions and 13 of the same 17 for edge removals. Qwen3.5-9B shows it in 7 of 12
eligible settings for additions. \Cref{tab:experiments-overview} summarizes the scope of
every study.

\subsection{Final-state descriptions}
\label{sec:exp-final-state}

This diagnostic compares two one-update conditions that start from different initial
graphs and reach the same final graph (\Cref{sec:method-final-state}). It does not test
whether an explicit final state removes the order dependence of the core study.

\begin{figure}[!htbp]
\centering
\includegraphics[width=\linewidth]{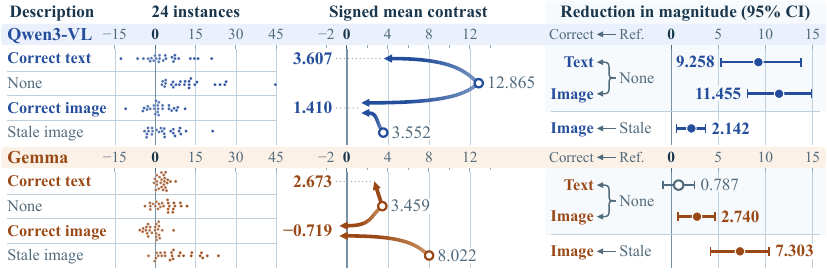}
\caption{Correct images reduce the one-update contrast in both models, and correct text does so in Qwen3-VL. Dots show the contrast of each of the 24 instances in nats. Arrows connect signed means. Filled circles mark supported reductions in the absolute value of the mean, with whiskers showing paired 95\% bootstrap intervals.}
\label{fig:final-state-results}
\end{figure}

\textbf{A correct final-state description reduces the one-update contrast in three of four
comparisons.} As shown in \Cref{fig:final-state-results}, the attenuation intervals are
above zero for Qwen3-VL with either a correct text or image description and for Gemma with
a correct image description, whereas Gemma's correct-text comparison is inconclusive. For
Gemma, the correct image changes the sign of the contrast, from $\Three{\GemmaNoRefresh}$
without a description to $\Three{\GemmaCorrectImage}$, while its absolute value decreases
(\Cref{app:behavior-final-state}).

\textbf{A stale image leaves a larger absolute contrast than the correct image in both
core models.} In \Cref{fig:final-state-results}, the absolute value of the contrast is
larger with the stale image than with the correct image by
$\widehat\xi=\Three{\HThreeQwenEstimate}$ for Qwen3-VL and $\Three{\HThreeGemmaEstimate}$
for Gemma. Both adjusted tests support these increases.

\subsection{Internal states}
\label{sec:exp-internal}

\textbf{Cross-model representational similarity at the pre-answer position is close to
zero.} The mean Spearman correlation between the two models' representational
dissimilarity matrices is $.060$ for text and $-.024$ for images, and both 95\% intervals
include zero. \Cref{app:similarity} gives the full analysis.

\begin{figure}[!htbp]
\centering
\includegraphics[width=\linewidth]{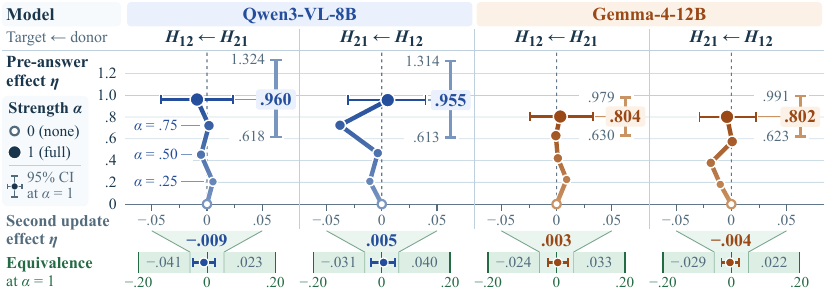}
\caption{The pre-answer effect increases with patching strength, whereas the second-update effect remains close to zero. Each point pairs the two effects at the same strength, in units of the model's observed interaction. Green bands mark the equivalence range at full strength.}
\label{fig:internal-evidence}
\end{figure}

\textbf{Activation patching changes the prespecified interaction at the pre-answer
position and leaves it unchanged at the second-update span.} Patching tests at which
positions the interaction can be changed, and donors from other questions and other
instances influence it at the pre-answer position as well. At full strength, the
normalized effects across both models and both patching directions lie between $-.009$ and $.005$ at the second-update span, with all four 95\%
intervals inside the $[-.20,.20]$ band of \Cref{fig:internal-evidence}, whereas at the
pre-answer position the effects reach about $.96$ for Qwen3-VL and $.80$ for Gemma
(\Cref{app:intervention}).

\textbf{The influence of activation patching at the pre-answer position does not meet the
prespecified selectivity criterion.} Donors with a different question about the same graph
have larger effects than the matched donor in both models and in both directions of
patching. \Cref{tab:selectivity-details} and \Cref{app:intervention-selectivity} give the full set of
controls.

\FloatBarrier
\section{Conclusion}
\label{sec:conclusion}

The correct-answer margin of a model can depend on the order of the updates even when the
answer is correct. On our core graphs, the margins of all seven models differ between
opposite update orders that reach the same graph. Across the two core models, accuracy is
perfect under both orders in four conditions, yet the margin depends on the order in three
of the four. For Gemma, this dependence extends to families of larger, non-complete
graphs. Averaged over two wordings of the updates, the dependence remains in both core
models, and Qwen3-VL's margins also change with the wording. Representational similarity
between the two core models is close to zero at the pre-answer position, and activation
patching at that position changes the prespecified interaction, whether the donor comes
from the other matched history, another question, or another instance. These findings
point to two practical uses. A benchmark with updates can present two orders that lead to
the same outcome and compare the correct-answer margins. Describing the final graph
reduced the one-update contrast in most of our comparisons, so a system that receives many
updates can keep an explicit record of the current state. Evaluations of state tracking
should test final-state sufficiency directly across histories that reach the same state,
as done here for edge additions on graphs given as text or as images.

\clearpage
\subsection*{Reproducibility statement}

\Cref{app:overview-notation} gives an overview of all experiments and the
notation. The appendix documents the task construction and prompt templates
(\Cref{app:task}), model configurations and internal
locations (\Cref{app:models-locations}), and the complete estimands, inference
procedures, intervention definitions, and selectivity controls
(\Cref{app:method-details}). It also reports the full behavioral results,
including those for the further models and the wording control
(\Cref{app:behavior-results}); the construction, competence screening, and results of the
topology extension (\Cref{app:topology-transfer});
the representational similarity analysis (\Cref{app:similarity}); the intervention and
selectivity results (\Cref{app:intervention}); and the exploratory study across
graph families and sizes (\Cref{app:broader-experiments}). The
separation of development and held-out data and the evaluation counts appear in
\Cref{app:provenance}. The code and a sample of the prompts and scores are
available at \coderepo, and the project page is at \projectpage.

\FloatBarrier

\bibliographystyle{iclr2027_conference}
\bibliography{reference}

\clearpage
\appendix
\setcounter{topnumber}{1}
\renewcommand{\floatpagefraction}{0.9}
\renewcommand{\bottomfraction}{0.5}
\setlength{\parskip}{.5pc plus 1pt}
\crefalias{section}{appendix}
\crefalias{subsection}{appendix}
\section{Overview of Experiments and Notation}
\label{app:overview-notation}

\Cref{tab:experiments-overview} lists the scope of every study in the
paper, and \Cref{tab:notation} collects the notation of
\Cref{sec:framework} and \Cref{app:method-details}.

\begin{table}[!htbp]
\centering
\footnotesize
\setlength{\tabcolsep}{3.5pt}
\renewcommand{\arraystretch}{1.12}
\caption{Scope of the experiments. Each row gives the graph families,
node counts, models, and type of update of one study, and whether its
instances are held out or exploratory. All design decisions for the core study, the topology extension, the final-state descriptions, and the internal analyses were fixed before their held-out instances were evaluated. The further models and the wording control were scored later on the held-out instances of the core study.}
\label{tab:experiments-overview}
\rowcolors{2}{gwtablebodya}{gwtablebodyb}
\begin{tabularx}{\textwidth}{>{\raggedright\arraybackslash}p{.15\textwidth}
  >{\raggedright\arraybackslash}p{.21\textwidth}
  >{\raggedright\arraybackslash}p{.06\textwidth}
  >{\raggedright\arraybackslash}p{.15\textwidth}
  >{\raggedright\arraybackslash}X
  >{\raggedright\arraybackslash}p{.115\textwidth}}
\toprule
\rowcolor{gwtableheader}
\textcolor{white}{\bfseries Study}
& \textcolor{white}{\bfseries Graph families}
& \textcolor{white}{\bfseries Nodes}
& \textcolor{white}{\bfseries Models}
& \textcolor{white}{\bfseries Type of update}
& \textcolor{white}{\bfseries Status} \\
\midrule
Core study (\Cref{sec:exp-primary})
& $K_4$ with two incident edges removed
& 4
& Qwen3-VL, Gemma
& Two edge additions in reversed order
& Held-out \\
Further models (\Cref{tab:checkpoints})
& As in the core study
& 4
& Five further Qwen and Gemma models
& Two edge additions in reversed order
& Held-out, scored after the core study \\
Wording control (\Cref{tab:wording-control})
& As in the core study
& 4
& Qwen3-VL, Gemma
& Two edge additions in reversed order, with the node names exchanged in each update sentence
& Held-out, scored after the core study \\
Topology extension (\Cref{sec:exp-topology})
& Component bridging, cycle closure, symmetry-breaking chord, sparse-bottleneck bypass, hub attachment
& 6, 8
& Gemma, Qwen3-VL, Qwen3.5-9B
& Two edge additions in reversed order
& Held-out \\
Final-state description (\Cref{sec:exp-final-state})
& $K_4$ with one edge removed, and $K_4$
& 4
& Qwen3-VL, Gemma
& One edge addition that changes the graph or leaves it unchanged, without and with a description of the final graph
& Held-out \\
Internal analyses (\Cref{sec:exp-internal})
& As in the core study
& 4
& Qwen3-VL, Gemma
& Two edge additions in reversed order
& Held-out \\
Graph suite (\Cref{app:broader-variable-suite})
& Balanced bridge, path--cycle closure, triangle closure, hub attachment, symmetry-breaking chord, bottleneck bypass, redundant dense edge
& 4, 6, 8, 10
& Gemma, Qwen3.5-9B
& One edge addition or removal that changes the graph or leaves it unchanged, without and with a description of the final graph
& Exploratory \\
Four-node follow-up (\Cref{app:broader-anchor-b})
& Redundant dense edge
& 4
& Qwen3-VL, Gemma
& One edge addition, with the input modality and the final-state description varied
& Exploratory \\
\bottomrule
\end{tabularx}
\end{table}

\begin{table}[!htbp]
\centering
\footnotesize
\setlength{\tabcolsep}{4pt}
\renewcommand{\arraystretch}{1.12}
\caption{Notation. The last column gives the place where each quantity is
defined.}
\label{tab:notation}
\rowcolors{2}{gwtablebodya}{gwtablebodyb}
\begin{tabularx}{\textwidth}{>{\raggedright\arraybackslash}p{.19\textwidth}
  >{\raggedright\arraybackslash}X
  >{\raggedright\arraybackslash}p{.17\textwidth}}
\toprule
\rowcolor{gwtableheader}
\textcolor{white}{\bfseries Symbol}
& \textcolor{white}{\bfseries Meaning}
& \textcolor{white}{\bfseries Defined in} \\
\midrule
$G_0$, $h=(u_1,\ldots,u_L)$, $G(h)$
& Initial graph, history of updates, and the final graph the history reaches
& \Cref{sec:method-definition} \\
$q$, $\mathcal A(q)$, $a^\star$
& Question, its finite set of candidate answers, and the correct answer
& \Cref{sec:method-definition} \\
$P(a\mid q,h)$
& Likelihood that the model assigns to the complete answer $a$
& \Cref{eq:final-state-equality} \\
$m(q,h)$
& Correct-answer margin: log-likelihood of $a^\star$ minus that of the strongest alternative (natural logarithm)
& \Cref{eq:margin} \\
$H_{12}$, $H_{21}$
& The two histories that add the edges $e_1$ and $e_2$ in opposite orders
& \Cref{sec:method-primary} \\
$i$, $M$, $Q$, $r$
& Matched instance, input modality (text $T$ or image $I$), question type (degree $d$ or shortest path $\mathrm{sp}$), and role (update-relevant $A$ or matched control $U$)
& \Cref{sec:method-primary} \\
$\Delta^r_{i,M,Q}$
& Order contrast: margin under $H_{21}$ minus margin under $H_{12}$
& \Cref{eq:history-contrast} \\
$E_{i,M,Q}$
& Control-adjusted order contrast, $\Delta^A-\Delta^U$
& \Cref{eq:history-contrast} \\
$\Psi_i$, $\widehat\theta$
& Prespecified interaction of an instance and its mean over the held-out instances; H1 states $\widehat\theta>0$
& \Cref{eq:primary-estimand} \\
$\mathcal C(X)$
& The same interaction written for any four quantities $X_{M,Q}$
& \Cref{eq:contrast-operator} \\
$Q_E$
& Joint statistic for the four control-adjusted contrasts of a configuration, that is, one combination of model, graph family, and graph size
& \Cref{eq:transfer-qe} \\
$c_0$, $c_T$, $c_I$, $c_S$
& No description, correct text description of the final graph, correct image of the final graph, and stale image showing $K_4\setminus\{e^\star\}$
& \Cref{sec:method-final-state} \\
$\widehat\theta^{\mathrm{final}}_c$, $\widehat\tau_F$, $\widehat\xi$
& Interaction of the one-update diagnostic under description $c$, its attenuation by a correct description in format $F$ (H2), and the stale-minus-correct image difference (H3)
& \Cref{eq:final-state-diagnostics} \\
$\ell$
& Internal location: the second-update tokens ($\mathrm{upd}$) or the final prompt token before the answer ($\mathrm{ans}$)
& \Cref{sec:method-internal} \\
$\rho_{i,M,\ell}$
& Cross-model representational similarity: Spearman correlation between the two models' six pairwise dissimilarities
& \Cref{app:method-details-geometry} \\
$Z_\ell(H)$, $\alpha$
& Selected token states under history $H$ and the patching strength
& \Cref{eq:intervention} \\
\bottomrule
\end{tabularx}
\end{table}

\section{Extended Related Work}
\label{app:related-work}

\subsection{Tracking states in changing worlds}
\label{app:rw-state-tracking}
State-tracking benchmarks often present an initial world and a sequence of
changes. ProPara annotates entity location and existence throughout natural
process descriptions \citep{dalvi2018propara}. OpenPI extends the task to
open-vocabulary entities, attributes, and state changes
\citep{tandon2020openpi}. OpenPI-C cleans the annotations, revises evaluation,
and models temporal dependence, while OpenPI2.0 canonicalizes entities and
attributes and adds salience annotations
\citep{wu2023openpic,zhang2024openpi2}. Structured models for ProPara combine
continuous entity representations with globally constrained discrete state
transitions \citep{gupta2019entitystate}, while TRIP couples a story-level
plausibility judgment to annotated physical states and pairs of conflicting sentences
\citep{storks2021trip}. These benchmarks ask a model to recover or justify
intermediate and final states, usually through state labels, structured
changes, or supporting evidence. Beyond procedural text, related benchmarks
evaluate state recovery after histories of actions in spatial grids
\citep{xu2026gridbench}, embodied manipulation and planning
\citep{ma2026robomite,lu2026causalplan}, fold sequences for vision-language
models \citep{agarwal2026origami}, graphical user interfaces
\citep{ji2026finestate,chen2025guiworld}, and environments that evolve in real
time \citep{wang2026liveworldbench}.

Recent work examines state tracking in pretrained language models under more
controlled conditions. Entity-tracking tasks test whether models infer final
entity states after sequences of object placement, removal, and movement rather
than rely on lexical cues \citep{kim2023entity}. Synthetic evaluations vary
positions, object exchanges, and binary state changes
\citep{rezaee2025state}. Permutation-composition tasks
show that models can learn distinct state-tracking algorithms with different
generalization properties \citep{li2025state}. Breakpoint modeling directly
supervises queryable beliefs at intermediate positions in a sequence
\citep{richardson2022breakpoints}, while LUMINA uses oracle counterfactuals to
separate state tracking from planning and other demands of long-horizon
interaction \citep{rakhsha2026lumina}.
MET-Bench extends entity tracking to multimodal inputs in Chess, the Shell Game,
and Minecraft, presenting actions as text or as images and scoring accuracy on
the final state \citep{cohen2025metbench}; tracking from images is much less
accurate than from text, which the authors attribute to sequential reasoning
over visual updates. In text models, \citet{tang2026entities} study put, remove,
and move operations on objects in boxes using probes, logits, and activation
patching, finding that models combine the relevant operations in parallel at the
query rather than updating a world state token by token. In concurrent work on
multi-turn breadth-first and depth-first search over trees,
\citet{turjo2026state} show that a reminder containing the pending queue or
stack greatly increases the completion rate of small language models. Other
work examines settings in which the relevant state accumulates over an
interaction, including evolving histories in social deduction games
\citep{xu2026socialmaze,song2026beyond}, changing user preferences in dialogue
\citep{qin2026memory}, and task states shared across users of an agent
\citep{yang2026noattacker}. These studies evaluate state recovery or
the computations that support it. Our question concerns two histories that are known to reach the same state: does the answer distribution still distinguish
the histories?

\subsection{Final-state information and coherent world models}
\label{app:rw-world-models}
Some methods make the current state explicit.
Statler maintains a textual estimate of
the world state and conditions later embodied decisions on that estimate
\citep{yoneda2024statler}. Related approaches revise an explicit task state at
every update of a vision-language-action model \citep{du2026rmrvla} or plan
each next step from intermediate outputs and feedback \citep{wang2025dyflow}.
Our auxiliary experiment
measures how correct or stale final-state descriptions change the separate one-update contrast.

A complementary line evaluates whether model predictions imply a coherent
state space. Vafa et al. formalize world-model recovery for deterministic finite
automata and introduce Myhill--Nerode-inspired criteria based on state
equivalence and distinguishability, with applications to games, logic puzzles,
and navigation \citep{vafa2024world}. Harang et al. evaluate predicted chess
states through the distributions of legal moves they afford
\citep{harang2025chess}. Representation studies also recover linear spatial and
temporal variables from language-model activations \citep{gurnee2024space}.
These approaches motivate a distinction between recovering state information
and using it as the sole basis for a current-state answer. Our construction
starts from a known symbolic final state and tests the latter requirement through
matched histories.

\subsection{State sufficiency and history abstraction}
\label{app:rw-state-sufficiency}
Classical sequential models define a state by the information from history
that must be retained for prediction or control. Predictive state
representations summarize history through predictions of future
action--observation sequences \citep{littman2001predictive}. Work on Markov
decision processes instead studies when states may be grouped while preserving
decision-relevant dynamics or behavior, from exact equivalence and model
minimization \citep{givan2003equivalence} to approximate abstractions with
bounded behavioral loss \citep{abel2016abstraction}. In each case, state is a
history summary whose adequacy is defined by what it preserves.

In our setting, the final state is a known symbolic graph, and final-state sufficiency is a
task-specific factorization claim: once that state is fixed, the answer
distribution for a fixed current-state question should no longer depend on the
path used to reach it. Matched histories make a violation of
this claim observable even when the most likely answer remains unchanged.

\subsection{Graphs across visual and textual representations}
\label{app:rw-visual-graphs}
Graph benchmarks introduce a distinct challenge because a model must recover
relational structure before reasoning about it. Textual evaluations formulate
graph algorithms as natural-language problems, compare alternative graph
encodings, and expand the range of graph structures and reasoning tasks
\citep{wang2023nlgraph,fatemi2024talk,yuan2025gracore,xu2026gta}, including
combinatorial optimization problems presented to tool-using agents as partially
observed environments \citep{xu2027algoworlds}.
For a fixed graph, \citet{herbst2025serialization} further show that the order
of the edge list, the choice of node labels, and the serialization format all
change language-model accuracy on graph tasks, with shuffled edge lists lowering
performance. These studies show that
task performance depends on how a graph is serialized as well as on its
topology. Visual benchmarks add a perception problem: VisionGraph evaluates
connectivity and shortest paths from rendered graphs
\citep{li2024visiongraph}; other work evaluates diverse graph formats or
compares text, motif, and image encodings
\citep{ai2024graph,das2024modality}. VGCure, Visual
Graph Arena, and GraphVerse broaden the task, topology, and layout coverage of
visual graph reasoning \citep{zhu2025vgcure,babaiee2025visual,sun2026graphverse}.
JigShape similarly evaluates geometric reasoning in vision-language models
\citep{li2026jigshape}.

Related methods use relation graphs as one class of abstract image in synthetic
instruction data \citep{zhang2024multimodalself} or render task-relevant
subgraphs to make larger inputs tractable \citep{wang2026muse}. Beyond
algorithmic questions, language models are applied to text-attributed graphs
\citep{xu2025graphood,xu2025taganomaly} and knowledge-graph traversal
\citep{hu2025remindrag}, while in graph neural networks small structural
perturbations can preserve predictions yet alter explanations
\citep{li2024fragile}. Taken together, the visual benchmarks and rendering
methods above establish that modality, layout, and visual complexity affect
measured graph-reasoning performance. Our matched test fixes the final graph, question, candidate answers, node labels, and input
modality within each pair; only the order of the two state transitions changes. The initial graph is
given as text or as an image, and the input modality is a controlled factor.

\subsection{Prompt order and matched histories}
\label{app:rw-prompt-order}
Language-model predictions vary with the order of demonstrations, premises,
answer options, prompt blocks, and documents to be ranked, as well as the
order of cause and effect within causal statements
\citep{lu2022promptorder,chen2024premise,pezeshkpour2024options,
zheng2024selectors,ok2026prompt,chen2025tourrank,wang2025babel}. Long-context
performance and prompt-attack defenses also depend on the position of
task-relevant or benign content \citep{liu2024lost,li2026defenses}, and
position bias likewise affects LLM judges and decision models
\citep{ye2025justice,deng2026auditing}.
Multimodal LLMs exhibit similar order effects: \citet{tan2024order} show that
accuracy varies with the position of the correct option, demonstrations, and key
frames, with higher accuracy at the beginning and at the end of the context. In concurrent work,
\citet{paruchuri2026same} permute answer options, evidence chunks, retrieved
documents, image sets, and mixed text and image inputs, finding that reordering
the same evidence changes the answers of all 18 multimodal LLMs they test.
Related sensitivity appears under candidate-order permutations in multimodal
judges and aesthetic ranking \citep{huang2026mllmjudges,feng2026aesthetic},
evidence-preserving changes of visual presentation
\citep{tian2026visualdecision}, and rephrased prompts or rotated and flipped
images \citep{huang2026worldwide}.
\citet{chlon2025bayesian} reorder exchangeable observations, which carry the
same evidence and leave the sufficient statistics unchanged, and observe that
next-token probabilities still vary with the order. These results establish
that static prompt organization affects a model even when task-relevant
content is preserved, and added context that leaves the question and its answer
unchanged can similarly alter predictions
\citep{wang2025distraction,xu2026jevout}. McIlroy-Young et al. instead remove order information for
designated subsequences to enforce invariance to permutations within those subsequences
\citep{mcilroyyoung2024order}. Their objective is constructive; ours is to
diagnose an existing model under its original input representation.

Our order manipulation differs in what the order denotes. Matched histories
are ordinary transition sequences that contain the same updates and end at the
same graph while passing through different intermediate graphs.
Reversing the order of the updates therefore changes the trajectory through the world while fixing
the final graph, question, candidate answers, and node labels. This is the
distinction between our test and a permutation of static prompt content.

Premise reordering \citep{chen2024premise} is the closest manipulation,
since reversing two update sentences also permutes statements in the prompt.
Three properties of our test separate the two.
The final graph is identical under both orders, so equal answer
likelihoods are required by \Cref{eq:final-state-equality} and any difference
violates a stated requirement. The margin is computed over all candidate answers, so the test registers a change even when the most likely answer is the same
under both orders, which is the case in 188 of the 192 matched pairs for Gemma
and in 180 for Qwen3-VL. A matched control is asked after the same two update
sentences, and its order contrast is subtracted, so an effect of sentence order that is common to
both questions cancels in $E$. These properties allow the conclusion that a
model can give the correct answer for the final graph while the margin of
that answer depends on the order of the updates. A wording control, which
exchanges the two node names within each update sentence and keeps the order
of the updates, is reported in \Cref{app:wording-control}.

Whereas automated behavioral test construction searches for inputs on which a
model or agent fails and groups those failures into failure modes
\citep{huang2026probellm,huang2026probeagent}, behavioral testing with
invariance checks \citep{ribeiro2020checklist} and consistency measurement
under paraphrase \citep{elazar2021consistency} or across languages
\citep{xu2025crosslingual,luo2026lost,xu2026language} ask whether predictions
are stable under input changes that preserve meaning. Our
test applies this idea to histories that preserve the final state and measures
answer likelihoods. Dynamic-graph benchmarks such as LLM4DyG
\citep{zhang2024llm4dyg} score accuracy on questions about graphs that change
over time, and the present test can be added to them wherever two orders of
updates lead to the same graph.

\subsection{Internal representations of changing states}
\label{app:rw-internal-states}
Mechanistic studies ask what state information is represented and whether later
computation uses it. Work on Othello-GPT decodes an internal board state and
uses interventions to test whether it controls move predictions
\citep{li2023othello}, with related studies decoding grid-world layouts from
action-sequence Transformers \citep{yun2023emergence} and examining
multilingual Othello representations \citep{hua2024mothello}. Controlled finite-state and permutation tasks identify
candidate computations for state transitions through probing and activation
patching \citep{zhang2025fsa,li2025state}. Propositional probes further show
that internal representations can retain state information not reflected in an
overt answer \citep{feng2025propositional}.

Probe performance establishes that information can be extracted from a representation,
and sparse linear probes measure how few features suffice to read it out
\citep{wan2026organize};
whether the model uses this information is a separate question. Control tasks test
whether accuracy reflects information in the representation rather than probe
capacity \citep{hewitt2019control}, and task-relevance studies show that
decodable information can be present even when the trained computation does
not require it \citep{ravichander2021probing}. Causal interventions can narrow
this gap by identifying the locations at which encoded information affects
behavior \citep{hanna2023functional}. Our representational similarity analysis asks
whether two models organize a fixed set of matched history contrasts similarly;
activation patching separately tests whether the selected states affect
the prespecified interaction.

\subsection{Representational similarity}
\label{app:rw-relational-agreement}
Representational similarity analysis compares pairwise relations among
conditions and therefore does not require individual units in two systems to
align \citep{kriegeskorte2008rsa}. Canonical-correlation methods and centered
kernel alignment differ in the transformations of representation space they
treat as irrelevant
\citep{raghu2017svcca,morcos2018pwcca,kornblith2019similarity}; related
comparisons have been applied to language-model representations
\citep{abnar2019blackbox,brown2023dissimilarity}, including representational
similarity between concept vectors as a measure of bias
\citep{gao2025biaslens}. High representational similarity alone
need not entail functional similarity or show that later computation uses
the shared organization \citep{hayne2024function}. Our cross-model representational
similarity concerns the ordering of pairwise distances. We report it at
the pre-answer position, and the value at the second-update span is fixed by
the prompt design (\Cref{app:method-details-geometry,app:similarity}).

\subsection{Causal influence and selectivity}
\label{app:rw-causal-selectivity}
Causal methods change an internal variable and measure the behavioral
consequence. Causal-abstraction analyses align neural representations with
high-level variables and validate those alignments through interchange
interventions \citep{geiger2021causal,geiger2022inducing,
geiger2024alignments}. Neighboring approaches include causal mediation
\citep{vig2020causal}, removal of decodable information
\citep{elazar2021amnesic}, causal tracing \citep{meng2022locating},
interventions in vision--language models
\citep{golovanevsky2025notice,li2025treble,hua2025conflicting,du2026deepstack},
activation replacement with a donor \citep{du2026routeverify}, and circuit and
steering studies in language models
\citep{wang2026emotion,yu2026moral,xu2026unfair}.

An observed effect remains conditional on the intervention and outcome.
CausalGym evaluates whether interpretability methods produce intended
behavioral changes \citep{arora2024causalgym}, while reliability analyses of
causal probes distinguish completeness from preservation of non-target
properties \citep{canby2025reliable}. Benchmarks of steering methods similarly
evaluate whether interventions induce the intended behavior consistently
\citep{cai2026realcontrolbench}, and geometric analyses examine why steering
effects vary across samples \citep{gao2026cylindrical}. Localization and intervention conclusions
can also diverge across editing objectives, behavioral metrics, or corruption
schemes \citep{hase2023localization,zhang2024patching}; patching can even
activate a dormant pathway that the unmodified model does not normally use
\citep{makelov2024illusion}.

Patching with the matched donor therefore supports a claim of \emph{causal
influence} for the specified intervention site and the correct-answer margin.
\emph{Selectivity} is the stronger claim that this influence is specific to the
relevant history--question relation.
Our controls test whether nonspecific disturbance is limited. Their definitions
and decision rules appear in \Cref{app:method-details-selectivity}.

\section{Task Construction and Experimental Design}
\label{app:task}

\subsection{Matched histories of the core study}
\label{app:task-primary}

Each instance of the core study begins with the complete graph on four
nodes, $K_4$, from which two edges that share an endpoint have been removed. The two update
histories add those edges in opposite orders.
Both requested edges are absent when added, so every instruction changes the
graph and both update histories reach $K_4$. The identifiers $e_1$ and $e_2$ denote
the two added edges of an instance.
Across the 24 held-out instances, the topology is fixed, while node
labels, the nodes named in the questions, and image coordinates vary deterministically
with the instance construction.

The question set of the core study comprises two pairs of an update-relevant question
and its matched control, one for degree and one for shortest path. The two
questions in each pair belong to the same question type and are matched by
construction. The answer to the update-relevant question changes during the two
updates, whereas the answer to the matched-control question does not. Crossing
the four
questions with two update histories and two input modalities yields
$24\times4\times2\times2=384$ held-out prompts per model.

The two histories of a pair differ only in the order of the two update sentences. For image
input, node coordinates vary independently of the roles of the nodes in the fixed
topology (such as the endpoint shared by the two removed edges). The spatial location of an update-relevant node or
relation therefore varies across instances. Text and image conditions share the same graph,
node labels, history, question, and candidate answers. Image coordinates are features of the image layout.

Text inputs describe the initial graph with an undirected adjacency matrix.
Image inputs depict the same graph; the two textual updates and the question
then follow the image. An example of a text prompt is:

\begin{quote}
\begin{samepage}
\small\ttfamily
Initial graph. Node order: A C D M\\
Adjacency matrix (undirected; rows and columns use the node order):\\
\phantom{Adjacency matrix }A C D M\\
A \textbar{} 0 1 0 1\\
C \textbar{} 1 0 1 1\\
D \textbar{} 0 1 0 0\\
M \textbar{} 1 1 0 0\\[1mm]
Update 1 of 2: Add the edge between D and A.\\
Update 2 of 2: Add the edge between D and M.\\
What is the degree of D?\par
\end{samepage}
\end{quote}

In this example, the update-relevant degree question concerns D, whose degree
changes from one to three; its control concerns C, whose degree remains three.
The update-relevant shortest-path question concerns D and A, whose distance
changes from two to one; its control concerns A and M, whose distance remains
one. The same four questions follow the updates in both histories. The
controls therefore share the graph and update sequence with the relevant
questions while asking about properties that neither addition changes.
Both histories end at $K_4$, so the update-relevant question and its
matched control have the same correct answer, 3 for degree and 1 for shortest
path, and the same candidate answers (\Cref{app:prompts}). An order effect
tied to a particular answer therefore cancels in $E$.

\subsection{Held-out topology extension}
\label{app:task-transfer}

The topology extension retains the two orders of the additions and the matched questions
while replacing the complete final graph $K_4$ with non-complete graphs. Five families of graphs
with six and eight nodes give ten fixed templates, each with 32 held-out instances that differ in node
labels and layout. \Cref{app:transfer-design} defines the initial graphs, update
edges, question types, and data splits; \Cref{app:transfer-eligibility}
specifies the independent competence screening.

\subsection{Final-state-description design}
\label{app:task-final-state}

The separate final-state design uses two one-update conditions. In the
graph-changing condition, the initial graph is
$K_4\setminus\{e^\star\}$ and the instruction adds $e^\star$. In the
state-preserving condition, the initial graph is $K_4$ and the same instruction
requests an edge that is already present. Both conditions reach $K_4$ and use
the same questions and correct answers. Their initial graphs differ, and the
instruction changes the graph in only one condition. This design therefore
compares a graph-changing and a state-preserving update that result in the same final graph,
whereas the core study isolates the update order for a shared initial graph.

Each instance has six questions: two pairs of an update-relevant question and its matched control for
degree, and one such pair for shortest path. The analysis first subtracts the contrast of the matched
control from that of the update-relevant question within each pair and then averages the contrasts of the
two degree pairs. Degree and shortest-path questions therefore receive equal weight in the interaction
between input modality and question type, although they contribute different numbers of pairs.

The description is inserted after the update and before the question. Its
format is independent of the input modality: an initial graph given as text or as an image can be
followed by either description format. H2/H3 use
four conditions: no description, correct text, correct image, and stale image.
\Cref{tab:final-description-archive} lists their contents and roles. The
evaluation also included three further kinds of description, which H2 and H3 do not use.

\begin{table}[ht]
\centering
\small
\caption{Description conditions after the update and their roles.}
\label{tab:final-description-archive}
\rowcolors{2}{gwtablebodya}{gwtablebodyb}
\begin{tabularx}{\columnwidth}{p{.23\columnwidth}XX}
\toprule
\rowcolor{gwtableheader}
\textcolor{white}{\bfseries Content}
& \textcolor{white}{\bfseries Description}
& \textcolor{white}{\bfseries Role in this paper} \\
\midrule
No description & No description given & H2 reference $c_0$ \\
Correct final & Full description of $K_4$ & Text and image conditions $c_T,c_I$ of H2; the image is the correct image of H3 \\
Stale initial & Full description of the five-edge graph $K_4\setminus\{e^\star\}$ & Stale image $c_S$ of H3 \\
\bottomrule
\end{tabularx}
\end{table}

The stale content is fixed to $K_4\setminus\{e^\star\}$ in both update
conditions. It is therefore the state before the update in the graph-changing condition, whereas
the state-preserving condition starts from $K_4$. For a given instance, $K_4$ and
$K_4\setminus\{e^\star\}$ are each rendered once with the same node positions and node labels, differing
only in that $K_4\setminus\{e^\star\}$ omits the edge $e^\star$. These two images serve both as
initial graphs and as the correct and stale descriptions. Their H3 contrast therefore isolates the effect of displaying the final graph versus the
state before the update. In all description conditions, including the stale image, the correct-answer
margin is evaluated with respect to the correct answer on the post-update graph $K_4$. For
update-relevant questions, the correct answer on $K_4$ differs from the answer on $K_4\setminus\{e^\star\}$
(degree 3 versus 2, and shortest-path distance 1 versus 2), whereas for matched controls the two
graphs yield the same answer.

Each description condition has
$24\times2\times2\times6=576$ prompts per model: 24 graph instances, two
update conditions, two input modalities, and six questions.

\subsection{Prompt content and candidate answers}
\label{app:prompts}

Each construction uses prompt wording that was fixed before held-out
evaluation. The components of a prompt and its response are summarized in order in
\Cref{tab:prompt-slots}.

\begin{table}[ht]
\centering
\small
\caption{Components of the prompt and the response. ``Absent'' means that the optional
component is omitted.}
\label{tab:prompt-slots}
\rowcolors{2}{gwtablebodya}{gwtablebodyb}
\begin{tabularx}{\columnwidth}{p{.19\columnwidth}XX}
\toprule
\rowcolor{gwtableheader}
\textcolor{white}{\bfseries Component}
& \textcolor{white}{\bfseries Core study}
& \textcolor{white}{\bfseries Final-state descriptions} \\
\midrule
Initial graph & Text adjacency matrix or graph image & Text adjacency matrix or graph image \\
Update & Two ordered textual edge additions & One textual edge-addition instruction \\
\makecell[l]{Final-state\\description} & Absent & Absent, or a text or image condition from \Cref{tab:final-description-archive} \\
Question & Degree or shortest-path query & One of the six matched questions \\
Response & One candidate answer and the model-specific end-of-turn token & One candidate answer and the model-specific end-of-turn token \\
\bottomrule
\end{tabularx}
\end{table}

\noindent\begin{minipage}{\linewidth}
The final-state prompt follows the template below. Bracketed text denotes the
condition-specific graph or label:

\begin{samepage}
\begin{quote}
\small\ttfamily
Graph before applying the update:\\
\mbox{[initial adjacency matrix or graph image]}\\[1mm]
Add the edge between [node 1] and [node 2]. All other edges remain unchanged.
The graph is simple, so an edge already in the requested state remains
unchanged. Answer about the resulting graph.\\[1mm]
\mbox{[optional post-update description]}\\[1mm]
\mbox{[question]}
\end{quote}
\end{samepage}
\end{minipage}

For every complete post-update description, the optional block begins with
``The following terminal evidence is authoritative for the question. Use its
graph content as the current state.'' The corresponding adjacency matrix or
image follows this sentence. The no-description condition omits
the entire block, including this opening sentence.

The degree-question template in the final-state construction is ``How many
direct neighbors does node [node] have? Answer with one integer.'' The
shortest-path template is ``What is the shortest-path length from node [source]
to node [target], counted in edges? If no path exists, answer unreachable.''
The core study templates use ``What is the degree of [node]?'' and ``What is the
shortest-path distance between [source] and [target]?''

When the initial graph is given as an image, the image takes the place of
the adjacency matrix, while the updates and question remain textual. In the final-state design, the optional
description appears after the update and before the question. The
native conversation template of each model formats this common content and opens the
assistant response. Model-specific role markers and control tokens enclose
the components specified here. The model-specific end-of-turn tokens (\Cref{tab:prompt-slots}) are reported in
\Cref{app:models}.

For the core $K_4$ and final-state constructions, all candidate answers
to a question on a four-node simple graph are scored. Degree
candidates are
$\{0,1,2,3\}$, whereas shortest-path candidates are
$\{1,2,3,\texttt{unreachable}\}$.
In the topology extension with $n$ nodes, the corresponding candidate
sets are $\{0,\ldots,n-1\}$ for degree and
$\{1,\ldots,n-1,\texttt{unreachable}\}$ for shortest path; update-incorporation
diagnostics use \texttt{yes} and \texttt{no}. Each scored candidate contains
one complete answer followed by the model-specific end-of-turn token.

Token-level details and the distinction between likelihood scoring and
diagnostic generation appear in \Cref{app:models}.

\section{Models, Scoring, and Internal Locations}
\label{app:models-locations}

\subsection{Evaluation setting}
\label{app:models}

The core behavioral and internal analyses use Qwen3-VL-8B-Instruct and
Gemma-4-12B-it. The topology extension adds Qwen3.5-9B for behavioral evaluation.
All reported
margins use complete-answer likelihoods.

\textbf{Models.} The core study evaluates
\texttt{Qwen/Qwen3-VL-8B-}\allowbreak\texttt{Instruct} and
\texttt{google/gemma-4-12B-}\allowbreak\texttt{it}, and the held-out topology
extension adds \texttt{Qwen/Qwen3.5-9B} \citep{qwen2026qwen35}. All activation
analyses use the two core models. The five further models scored on the
core prompts are \texttt{Qwen/Qwen3.5-4B}, \texttt{Qwen/Qwen3.5-9B},
\texttt{Qwen/Qwen3.8-27B}, \texttt{google/gemma-4-E4B-it}, and
\texttt{google/}\allowbreak\texttt{gemma-4-26B-A4B-it}
(\Cref{app:further-checkpoints}). The code repository lists the exact revision
of every checkpoint in each study.

\textbf{Complete-answer scoring.} We score each candidate answer by teacher-forcing the complete assistant response,
including the model-specific, tokenizer-verified end-of-turn token. Qwen3-VL
uses \texttt{<|im\_end|>} (token ID 151645), Qwen3.5 uses the same token string
with token ID 248046, and Gemma uses \texttt{<turn|>} (token ID 106). The score
is the sum of the conditional token log-likelihoods over the answer and its
terminator, without length normalization, and uses the natural
logarithm. An alternative such as
\texttt{unreachable} is therefore scored as a complete response; if it spans
multiple tokens, every token contributes.

\textbf{Generation and runtime.} The core evaluation configuration specifies greedy decoding with at most 32
new tokens when generation is required. Gemma's chat template is applied
with the reasoning mode disabled (\texttt{enable\_thinking=false}), as is the
Qwen3.5 template in the topology extension. The Qwen3-VL-8B-Instruct template
has no reasoning mode. The primary analyses use
complete-answer scoring.

The topology extension uses BF16 weights without quantization and the
\texttt{eager} attention implementation. Diagnostic generation is greedy
(one beam, no sampling), with reasoning disabled and a maximum of 32 new tokens.
Candidate scoring is performed separately for every prompt. The screening accuracies of this
extension and the parsing check on freely generated responses have different roles,
specified in \Cref{app:transfer-eligibility}; the eligibility rules use
the accuracy of the most likely candidate answer.

The core study uses a fixed software environment with PyTorch 2.11.0, torchvision 0.26.0,
Transformers 5.13.0, and safetensors 0.8.0. Inference uses BF16 weights on
NVIDIA RTX PRO 6000 Blackwell GPUs, with one GPU for each
model run.

\subsection{Residual-stream locations and token positions}
\label{app:sites}

The prespecified sites lie at approximately 80\% of decoder depth; \Cref{tab:sites}
gives the exact zero-based layer indices. Measurements use decoder-block outputs at
two locations in the token sequence. The \emph{second-update span} comprises the tokens that express
the second textual update. The \emph{pre-answer position} is the final prefix
token immediately before the assistant answer begins.

The Qwen3-VL module is \texttt{model.language\_model.}\allowbreak
\texttt{layers.28}, and the Gemma module is
\texttt{model.language\_model.}\allowbreak\texttt{layers.38}. Both sites
are decoder-block outputs. Token positions are determined separately with each
model's processor.

\begin{table}[ht]
\centering
\scriptsize
\caption{Prespecified residual-stream sites. Layer indices begin at zero; width is
the residual-stream dimension.}
\label{tab:sites}
\rowcolors{2}{gwtablebodya}{gwtablebodyb}
\begin{tabularx}{\columnwidth}{>{\raggedright\arraybackslash}X
  *{4}{>{\centering\arraybackslash}X}}
\toprule
\rowcolor{gwtableheader}
\textcolor{white}{\bfseries Model}
& \textcolor{white}{\bfseries Layers}
& \textcolor{white}{\bfseries Layer}
& \textcolor{white}{\bfseries Width}
& \textcolor{white}{\bfseries Attention} \\
\midrule
Qwen3-VL & 36 & 28 & 4096 & full \\
Gemma & 48 & 38 & 3840 & sliding \\
\bottomrule
\end{tabularx}
\end{table}

The representational similarity analysis averages the recorded hidden states over the
selected tokens, which gives one hidden vector for each second-update span and one for
the single-token pre-answer position. The intervention analysis
interpolates or replaces the hidden states at all
selected token positions within a model. Cross-model comparison uses ranks of
distances in the within-model representational dissimilarity
matrices (RDMs), so it applies directly to models with different
hidden widths.

Interventions with the matched donor and selectivity comparisons use the
prespecified compatibility rules: decoder layer, shape of the recorded states, number of
selected tokens, and their exact absolute positions must match.
 All selectivity controls use the
single-token pre-answer position; matching its absolute position also fixes
the prefix length. The implications of these rules for the cross-type
comparison are specified in \Cref{app:method-details-selectivity}.

\section{Detailed Estimands, Controls, and Inferential Assumptions}
\label{app:method-details}

This section expands on the estimands, intervention controls, and inferential
assumptions used for the core $K_4$ study in \Cref{sec:framework}. Each analysis of the core study
first combines the matched conditions within one graph instance;
aggregation and resampling occur only after this step. The core study's 24
held-out instances are a fixed constructed set, so the reported quantities
summarize this fixed set. The
topology extension, whose design was fixed before held-out evaluation,
uses its own matched instances,
eligibility rules, and joint statistics, summarized below and specified fully
in \Cref{app:topology-transfer}.

\subsection{Behavioral estimands}
\label{app:method-details-estimands}
\label{app:method-details-construction}

\textbf{Primary estimand of order dependence.} Let $n=24$ and let
$i\in\{1,\ldots,n\}$ index a held-out matched graph instance,
$M\in\{T,I\}$ a text or image modality,
$Q\in\{d,\mathrm{sp}\}$ a degree or shortest-path question, and
$r\in\{A,U\}$ an update-relevant or matched-control question. All quantities are
computed separately for each model. For any four quantities $X_{M,Q}$, define
the prespecified interaction between input modality and question type, which takes the
form of $\Psi_i$ in \Cref{eq:primary-estimand} for a general argument, so that
the later estimands can use it:
\begin{equation}
 \mathcal C(X)
 =(X_{T,d}-X_{T,\mathrm{sp}})
  -(X_{I,d}-X_{I,\mathrm{sp}}).
 \label{eq:contrast-operator}
\end{equation}

Using the correct-answer margin in \Cref{eq:margin}, write
$m^r_{i,M,Q}(H)$ for the margin under one matched history. The signed order
contrast follows the $H_{21}-H_{12}$ orientation:
\begin{equation*}
 \Delta^r_{i,M,Q}
 =m^r_{i,M,Q}(H_{21})-m^r_{i,M,Q}(H_{12}).
\end{equation*}
Subtracting the matched-control contrast yields the control-adjusted order
contrast for the update-relevant property,
\begin{equation}
 E_{i,M,Q}=\Delta^A_{i,M,Q}-\Delta^U_{i,M,Q},
 \label{eq:cell-contrast}
\end{equation}
and the contribution of a matched instance to the prespecified interaction is
\begin{equation}
 \Psi_i=\mathcal C(E_i).
 \label{eq:pair-contrast}
\end{equation}
The corresponding mean over the held-out instances is
\begin{equation*}
 \widehat\theta=\frac{1}{24}\sum_{i=1}^{24}\Psi_i.
\end{equation*}
For the decomposition by condition, let
$\overline E_{M,Q}=24^{-1}\sum_i E_{i,M,Q}$; then
$\widehat\theta=\mathcal C(\overline E)$. The matched-history equality implied
by final-state sufficiency sets every tested order contrast in
\Cref{eq:history-contrast} to zero and thus implies $\widehat\theta=0$.
\emph{H1} is the prespecified directional claim $\widehat\theta>0$. A
nonzero value on this set is incompatible with that equality in the tested
construction, whereas a value of zero can also arise when nonzero
contrasts of the conditions cancel. Inferential support for
the directional claim additionally requires that the decision rule below be satisfied.

\textbf{Role of the prespecified interaction.} The three comparisons address different
aspects of history dependence. The raw contrast $\Delta^r_{i,M,Q}$ asks whether
reversing the updates changes the margin for a fixed question. The difference
$E_{i,M,Q}$ places that change in relation to the change for an unaffected
property under the same histories. It allows the control to
vary with order as well. The final contrast $\mathcal C$ asks whether the difference
between degree and shortest-path sensitivity changes with the input modality.
Degree questions concern local adjacency and shortest-path questions concern
paths between nodes; text and images are two modalities for the same
graph. The interaction between question type and input modality therefore describes how the queried
relation and the modality jointly affect the control-adjusted order contrast.

To illustrate what this contrast retains, suppose that the means of the conditions can be written as
$\overline E_{M,Q}=a_M+b_Q$, where $a_M$ depends only on modality and $b_Q$
only on question type. Then
\begin{equation*}
 \mathcal C(\overline E)
 =\bigl[(a_T+b_d)-(a_T+b_{\mathrm{sp}})\bigr]
  -\bigl[(a_I+b_d)-(a_I+b_{\mathrm{sp}})\bigr]=0.
\end{equation*}
Thus a common shift and additive effects of modality and question type
cancel in the interaction. This is an algebraic property of the
contrast.
It also explains why the four control-adjusted order contrasts enter the interaction with different signs: their coefficients, $+1$ and $-1$, encode a difference of differences.

A joint test of the raw order-contrast vector asks whether any component
departs from zero. The core interaction instead tests one prespecified linear
contrast of that vector. It characterizes a particular pattern of departure
from final-state sufficiency.
The topology extension uses a separately specified joint statistic $Q_E$ for
the four control-adjusted contrasts
(\Cref{app:method-details-transfer,app:transfer-estimands}).

\textbf{Final-state-description estimands.} This diagnostic asks whether
providing the final graph reduces the contrast between a graph-changing
instruction and a state-preserving one. It compares different initial graphs
with the same final graph. The two
update conditions are denoted
$u\in\{\mathrm{chg},\mathrm{pres}\}$. Let
$c\in\{c_0,c_T,c_I,c_S\}$ denote no additional final-state description, a
correct text description, a correct image, or a stale image. With
$j\in\mathcal J_Q$ indexing a matched pair of update-relevant and control
questions, the margin is $m^{r,u}_{i,c,M,Q,j}$. There are two degree pairs and
one shortest-path pair: $|\mathcal J_d|=2$ and
$|\mathcal J_{\mathrm{sp}}|=1$. We first subtract the margin under the
graph-changing update from the margin under the state-preserving update within a matched question pair,
then average the contrasts over the pairs of each question type, and finally apply the interaction between
input modality and question type:
\begin{align}
 \Delta^{\mathrm{final},r}_{i,c,M,Q,j}
 &=m^{r,\mathrm{pres}}_{i,c,M,Q,j}
   -m^{r,\mathrm{chg}}_{i,c,M,Q,j}, \\
 E^{\mathrm{final}}_{i,c,M,Q}
 &=\frac{1}{|\mathcal J_Q|}\sum_{j\in\mathcal J_Q}
   \left(\Delta^{\mathrm{final},A}_{i,c,M,Q,j}
         -\Delta^{\mathrm{final},U}_{i,c,M,Q,j}\right), \\
 \Psi^{\mathrm{final}}_{i,c}
 &=\mathcal C(E^{\mathrm{final}}_{i,c}), \\
 \widehat\theta^{\mathrm{final}}_c
 &=\frac{1}{24}\sum_{i=1}^{24}\Psi^{\mathrm{final}}_{i,c}.
\end{align}

For $F\in\{T,I\}$, the reduction produced by a correct final-state
description is
\begin{equation*}
 \widehat\tau_F
 =|\widehat\theta^{\mathrm{final}}_{c_0}|
  -|\widehat\theta^{\mathrm{final}}_{c_F}|.
\end{equation*}
H2 tests $\widehat\tau_F>0$ separately for text and image descriptions within
each model. The stale-versus-correct image contrast is
\begin{equation*}
 \widehat\xi
 =|\widehat\theta^{\mathrm{final}}_{c_S}|
  -|\widehat\theta^{\mathrm{final}}_{c_I}|.
\end{equation*}
H3 tests $\widehat\xi>0$ within each model. Both summaries take absolute values
only after the signed matched-instance contrasts have been averaged. Reversing
the common update-condition orientation therefore leaves H2 and H3 unchanged.
The modality index $M$ refers to the initial graph, whereas $c$ specifies
the description added after the update. Averaging matched question pairs within
$Q$ gives the two degree pairs together the same weight as the single
shortest-path pair; the subsequent operator $\mathcal C$ remains a signed
interaction.

\subsection{Behavioral inference}
\label{app:method-details-inference}

The 95\% confidence intervals are percentile intervals from 10,000 bootstrap
samples of the matched graph instances, with random seed 20260901. Each draw
recomputes the complete contrast from the sampled instances; prompts that share
an instance are resampled together.
These intervals summarize sensitivity to the composition of the fixed
constructed set.

\textbf{H1.}
The positive orientation of $\Psi_i$ was selected on development examples and
fixed before held-out evaluation. For each model, H1 tests
$\widehat\theta>0$ with a one-sided exhaustive sign-flip calculation.
Conditional on the observed magnitudes $|\Psi_1|,\ldots,|\Psi_n|$, it
enumerates all $2^n$ sign configurations. Exactness requires independent sign
symmetry across matched instances under the null. Edge roles were fixed rather
than randomized, so this symmetry is an inferential assumption.

\textbf{H2 and H3.}
For H2, each matched graph instance contributes the two signed contrasts compared
in $\widehat\tau_F$; for H3 it contributes the contrasts compared in
$\widehat\xi$. A bootstrap draw resamples these paired values jointly and
recomputes the difference between the absolute aggregate means. The one-sided
paired-swap calculation enumerates all $2^n$ combinations of within-instance
label exchanges. Its exact interpretation requires the two labels to be exchangeable
under the corresponding sharp null of no condition-specific contrast. The
final-state conditions were systematically crossed rather than randomly
assigned, so label exchangeability is an inferential assumption.

Holm correction is applied separately to four prespecified families: the two
model-specific H1 tests; the four H2 tests formed by two models and two
final-state formats; the two model-specific H3 tests; and the two
modality-specific tests of representational similarity defined below. A behavioral
comparison supports its one-sided hypothesis only when its cluster-bootstrap
lower bound is positive and its Holm-adjusted test rejects at the stated
familywise level. All families use familywise error rate $\alpha=.05$.

\subsection{Inference in the topology extension}
\label{app:method-details-transfer}

The topology extension uses the joint control-adjusted statistic $Q_E$ and
the supporting update-relevant statistic $Q_A$.
These statistics allow condition contrasts of
either sign and use the extension's own instances.
\Cref{app:transfer-eligibility,app:transfer-estimands,app:transfer-scope}
give the screening criteria, complete inference procedure, and nested
cross-model breadth rule.

\subsection{Estimand of representational similarity}
\label{app:method-details-geometry}

We compare how the two models organize history differences across questions.
Within one graph
instance and modality, each model supplies four difference vectors: degree
and shortest path, each with an update-relevant and a control question. The six
pairwise distances among those vectors define a relational structure that can
be compared across models with different hidden widths.

Let $g\in\{1,2\}$ index the two models and let
$\ell\in\{\mathrm{upd},\mathrm{ans}\}$ denote the second-update span or
pre-answer position. Let $k=(Q,r)$ index the four combinations of question type and role in
$\mathcal K=\{(d,A),(d,U),(\mathrm{sp},A),(\mathrm{sp},U)\}$, and let $d_g$
be model $g$'s hidden width. Write the
recorded hidden states as
$Z^{(g)}_{i,M,\ell,k}(H)\in\mathbb R^{t\times d_g}$, where $t$ is the number
of selected token positions, which varies with the
prompt and the location. Representational similarity uses the
mean-pooled vector
\[
 \overline{\mathbf z}^{(g)}_{i,M,\ell,k}(H)
 =\frac{1}{t}\sum_{p=1}^{t}Z^{(g)}_{i,M,\ell,k,p}(H).
\]
This pooling is specific to the representational similarity analysis. The intervention defined
below operates on all $t$ hidden states instead. Exact token roles
and residual-stream sites are specified in \Cref{app:sites}. For each combination,
define the within-model history-difference vector
\begin{equation}
 \mathbf v^{(g)}_{i,M,\ell,k}
 =\overline{\mathbf z}^{(g)}_{i,M,\ell,k}(H_{21})
  -\overline{\mathbf z}^{(g)}_{i,M,\ell,k}(H_{12}).
 \label{eq:geometry-vector}
\end{equation}
For distinct $k,k'\in\mathcal K$, the RDM entry is the cosine dissimilarity
\[
 D^{(g)}_{i,M,\ell}(k,k')
 =1-\frac{
   \langle\mathbf v^{(g)}_{i,M,\ell,k},
          \mathbf v^{(g)}_{i,M,\ell,k'}\rangle}
  {\|\mathbf v^{(g)}_{i,M,\ell,k}\|_2
   \|\mathbf v^{(g)}_{i,M,\ell,k'}\|_2}.
\]
Let $\mathbf d^{(g)}_{i,M,\ell}$ contain the six off-diagonal upper-triangular
entries of $D^{(g)}_{i,M,\ell}$. Cross-model representational similarity is
\[
 \rho_{i,M,\ell}
 =\operatorname{Spearman}\!\left(
   \mathbf d^{(1)}_{i,M,\ell},
   \mathbf d^{(2)}_{i,M,\ell}\right).
\]
This comparison uses within-model distances.
Reversing the common orientation of
all four history-difference vectors leaves the cosine dissimilarities unchanged.
Representational similarity concerns only the ordering of these pairwise
dissimilarities.

Let $J_{i,M}=1$ when both models have finite, nonzero history-difference vectors
and nonconstant RDM rank vectors at both locations. With
$\mathcal I_M=\{i:J_{i,M}=1\}$ and $n_M=|\mathcal I_M|$, the finite-set
summary for modality $M$ is
\begin{equation}
 \widehat\zeta_M
 =\frac{1}{n_M}\sum_{i\in\mathcal I_M}
   \left(\rho_{i,M,\mathrm{upd}}-\rho_{i,M,\mathrm{ans}}\right).
 \label{eq:geometry-contrast}
\end{equation}
Inference is performed only when at least 18 complete matched graph instances
remain, and it uses the complete instances only. For each modality, the one-sided alternative is
$\widehat\zeta_M>0$. The exhaustive sign-flip calculation assumes that all sign
configurations of the matched-instance location differences are equally likely
under the null conditional on their magnitudes. The tests for text and image form the
two-test Holm family listed above.

In the prompt the question follows both updates, so at the second-update
span the vectors $\mathbf v^{(g)}_{i,M,\mathrm{upd},k}$ are equal across the combinations $k$ up to numerical precision, and
$\rho_{i,M,\mathrm{upd}}$ takes values that are fixed by the prompt design (\Cref{app:similarity}). The result of this
analysis is the similarity at the pre-answer position, the mean of $\rho_{i,M,\mathrm{ans}}$
over instances.

\subsection{Intervention estimand and normalization}
\label{app:method-details-intervention}

Each target--donor pair shares the matched graph instance, modality,
question, question role, and internal location; only update order differs. The two
directions are
$12\leftarrow21$ and $21\leftarrow12$, where the left history is the target
and the right history is the donor. If the selected residual-stream
tensors have shape $t\times d$, interpolation in \Cref{eq:intervention} acts on
all $t$ token vectors. Patching at the second update
therefore acts on every token of the update span, whereas patching at the pre-answer
position acts on a single token ($t=1$). We evaluate
$\alpha\in\{0,.25,.5,.75,1\}$ in \Cref{eq:intervention}; $\alpha=1$ is patching at full
strength, and the intermediate values trace the response between the
unaltered target and patching at full strength.

Let $\widetilde m^{\,a\leftarrow b,r}_{i,M,Q,\ell}(\alpha)$ be the margin
after intervening in target history $H_a$. Its change from the margin of the unaltered target
is
\[
 \delta^{a\leftarrow b,r}_{i,M,Q,\ell}(\alpha)
 =\widetilde m^{\,a\leftarrow b,r}_{i,M,Q,\ell}(\alpha)
  -m^r_{i,M,Q}(H_a).
\]
Set $s_{12\leftarrow21}=+1$ and $s_{21\leftarrow12}=-1$ so that both
directions follow the $H_{21}-H_{12}$ orientation. The control-adjusted,
direction-aligned margin change and matched-instance contrast are
\[
 \Gamma^{a\leftarrow b}_{i,M,Q,\ell}(\alpha)
 =s_{a\leftarrow b}
  \left(
   \delta^{a\leftarrow b,A}_{i,M,Q,\ell}(\alpha)
   -\delta^{a\leftarrow b,U}_{i,M,Q,\ell}(\alpha)
  \right),
 \qquad
 \Psi^{a\leftarrow b}_{i,\mathrm{int},\ell}(\alpha)
 =\mathcal C\!\left(
   \Gamma^{a\leftarrow b}_{i,\ell}(\alpha)\right).
\]
The mean effect over the held-out instances is
\begin{equation}
 \widehat\theta^{\,a\leftarrow b}_{\mathrm{int},\ell}(\alpha)
 =\frac{1}{24}\sum_{i=1}^{24}
   \Psi^{a\leftarrow b}_{i,\mathrm{int},\ell}(\alpha).
 \label{eq:intervention-estimand}
\end{equation}
The normalized sample effect is
\begin{equation}
 \widehat\eta^{\,a\leftarrow b}_{\mathrm{int},\ell}(\alpha)
 =\frac{\widehat\theta^{\,a\leftarrow b}_{\mathrm{int},\ell}(\alpha)}
        {\widehat\theta}.
 \label{eq:normalized-intervention}
\end{equation}
This ratio divides the intervention effect by the observed H1 interaction for
the same model. Its interval is obtained by dividing the
limits of the intervention effect's matched-instance bootstrap interval by
the fixed observed $\widehat\theta$. It therefore describes a scaled intervention
effect conditional on the observed denominator.

On this scale, a value of one means that the direction-aligned intervention interaction
equals the observed H1 interaction in magnitude.

The intervention tests whether patching the residual stream affects the prespecified interaction.

At full strength, the pre-answer effect in each direction must have an
unnormalized confidence interval strictly above zero and at least 18 positive
matched-instance effects; each normalized sample effect must be at least $.20$.
At the second-update span, both directional normalized intervals
must lie strictly inside $[-.20,.20]$. The two directions and two locations are
assessed with separate criteria.

\subsection{Selectivity criteria}
\label{app:method-details-selectivity}

Selectivity is evaluated for patching at full strength at the pre-answer position. Let
$\nu\in\{12\leftarrow21,21\leftarrow12\}$ denote the direction,
$a(\nu)$ its target history, and $c$ either patching with the matched donor
or a comparison condition. Write
$\widetilde m^{\nu,c,r}_{i,M,Q}$ for the margin after applying $c$, and define
the direction-aligned margin change
\[
 \omega^{\nu,c,r}_{i,M,Q}
 =s_\nu\left\{
   \widetilde m^{\nu,c,r}_{i,M,Q}
   -m^r_{i,M,Q}(H_{a(\nu)})\right\}.
\]
For question role $r$, define
\[
 C^{\nu,c,r}_i=\mathcal C(\omega^{\nu,c,r}_i),
 \qquad
 B^{\nu,c}_i=C^{\nu,c,A}_i-C^{\nu,c,U}_i,
 \qquad
 \widehat\beta^{\nu,c}=\frac{1}{24}\sum_{i=1}^{24} B^{\nu,c}_i.
\]
For patching with the matched donor, denoted
$c=\mathrm{match}$,
$\widehat\beta^{\nu,\mathrm{match}}
=\widehat\theta^{\,\nu}_{\mathrm{int},\mathrm{ans}}(1)$.

\textbf{Matched control questions.}
The collateral ratio measures how much matched-control margins change relative to
update-relevant margins, irrespective of sign. The structured-control share
measures how much the control questions contribute to the signed
interaction between input modality and question type. The overall size of the change in the control margins
and its contribution to the interaction are thus assessed separately. Define
the absolute margin changes, averaged over the four conditions,
\[
 A_i^\nu=\frac14\sum_{M,Q}|\omega^{\nu,\mathrm{match},A}_{i,M,Q}|,
 \qquad
 U_i^\nu=\frac14\sum_{M,Q}|\omega^{\nu,\mathrm{match},U}_{i,M,Q}|.
\]
The collateral ratio is
\[
 R_{\mathrm{coll}}^\nu
 =\frac{24^{-1}\sum_i U_i^\nu}
        {\max(24^{-1}\sum_i A_i^\nu,10^{-12})}.
\]
Let
$\overline C^{\nu,r}=24^{-1}\sum_i C_i^{\nu,\mathrm{match},r}$. The
structured-control share is
\[
 R_{\mathrm{struct}}^\nu
 =\frac{|\overline C^{\nu,U}|}
        {\max(|\overline C^{\nu,A}|+|\overline C^{\nu,U}|,10^{-12})}.
\]
Each quantity must be at most $.33$ in both directions. The first measures the
absolute margin change on matched controls across the four conditions; the second
measures the control component of the signed interaction.

\textbf{Identity check.}
Replacing a target representation with itself must leave the margin and every
representation coordinate unchanged up to $10^{-6}$. This checks the
patching operation.

\textbf{Random perturbations and alternative donors.} For five fixed
random-direction comparisons, we add activation perturbations with the same
Euclidean norm as the matched donor--target difference. Their fixed seeds are
731, 1459, 2903, 5801,
and 11617. The same-answer comparison uses a donor from the
first different matched graph instance in instance-identifier order that has
the same correct answer and matched modality, question type, and question role. The different-question
comparison uses a different question from the same matched graph instance while
retaining the modality and question type.

For each of these seven comparison controls $c$ and each direction,
\[
 R_c^\nu
 =\frac{|\widehat\beta^{\nu,c}|}
        {\widehat\beta^{\nu,\mathrm{match}}},
 \qquad
 \widehat\beta^{\nu,\mathrm{match}}>0.
\]
Every ratio must be finite and at most $.33$; the five random-direction
comparisons are assessed separately.

\textbf{Cross-type comparison and availability.}
The cross-type comparison tests whether a history difference estimated from
one question type can produce the corresponding effect in the other. It is
a positive-transfer requirement, unlike the small-effect comparison controls
above. For target instance $i$ and question type $Q$, let $Q'$ be the other question type.
With the indices of the fixed model and of the pre-answer location suppressed, the prescribed reference is
\[
 V_{-i,M,Q',r}=\frac1{23}\sum_{j\ne i}
 \left[Z_{j,M,Q',r}(H_{21})-Z_{j,M,Q',r}(H_{12})\right].
\]
It averages within-source history differences equally across the remaining 23
instances while retaining the target modality and question role. The
operation adds $V_{-i,M,Q',r}$ to an $H_{12}$ target or subtracts it from an
$H_{21}$ target. The reference is applied to the target's own state without rescaling. Both source histories must
match the target's decoder layer, shape of the recorded states, number of selected tokens, and
absolute token positions. The complete leave-one-instance-out source set is
required for every target condition.

This control was prespecified only at the single-token pre-answer position. Under
the exact matching requirements above, no target condition has a complete set of 23 source
instances, so the cross-type comparison is unavailable for every condition.
The cross-type criterion
requires a positive confidence interval, at
least 18 positive matched-instance effects, a ratio to the observed H1 estimate of at least $.20$,
a collateral ratio at most $.33$, and a structured-control share at most
$.33$, separately in each direction.

A selectivity conclusion requires the pre-answer intervention criterion,
both matched-control criteria, the identity criterion, all seven
comparison-control ratios, the cross-type criterion, and observations for every
required comparison. A comparison that cannot be formed does not satisfy its
criterion.

The $.20$ and $.33$ bounds, the minimum of 18 positive instances out of 24,
the $10^{-6}$ identity tolerance, and the use of five random directions with fixed seeds are prespecified operational criteria. The decisions on the intervention criteria and on selectivity hold under these bounds, internal locations, donor rules, and controls.

\section{Complete Behavioral Results}
\label{app:behavior-results}

\subsection{Confirmatory comparisons}
\label{app:behavior-confirmatory}

The core study supports the prespecified update-order interaction in both
models. Each graph instance first contributes a signed contrast. H1 averages
these contributions; H2/H3 compare absolute values only after averaging the
signed contributions within each description condition. Resampling repeats
the complete operation, keeping all conditions from an instance together.
\Cref{tab:behavior-confirmation} reports every held-out H1--H3 comparison.
For H1, 21 of 24 instance contributions have the prespecified sign in
each model. The confidence intervals and multiplicity-adjusted tests
determine the confirmatory decisions.

For H2, both additional final-state descriptions reduce the absolute aggregate
contrast for Qwen3-VL. For Gemma, the correct-image comparison supports a reduction and the
correct-text comparison is inconclusive. The results for H3 support a difference between stale
and correct images in both models. In this last comparison,
the two renderings share the same node positions and node labels and differ only
in the edge $e^\star$, which the stale image omits.

\begin{table}[!htbp]
\centering
\small
\setlength{\tabcolsep}{3pt}
\caption{Complete held-out behavioral comparisons. Estimates are
$\widehat\theta$ for H1, $\widehat\tau_F$ for H2, and $\widehat\xi$ for H3.
Intervals are obtained by resampling the 24 matched graph instances; $p$ values are Holm adjusted
within each hypothesis's prespecified comparison family.}
\label{tab:behavior-confirmation}
\rowcolors{2}{gwtablebodya}{gwtablebodyb}
\begin{tabularx}{\textwidth}{l l >{\raggedright\arraybackslash}X r r r l}
\toprule
\rowcolor{gwtableheader}
\textcolor{white}{\bfseries Hypothesis}
& \textcolor{white}{\bfseries Model}
& \textcolor{white}{\bfseries Condition}
& \textcolor{white}{\bfseries Estimate}
& \textcolor{white}{\bfseries 95\% CI}
& \textcolor{white}{\bfseries Holm $p$}
& \textcolor{white}{\bfseries Decision} \\
\midrule
H1 & Qwen3-VL & matched histories & 5.781 & [3.625, 8.073] & $1.69\!\times\!10^{-5}$ & supported \\
H1 & Gemma & matched histories & 3.671 & [2.581, 4.855] & $2.62\!\times\!10^{-6}$ & supported \\
H2 & Qwen3-VL & correct text description & 9.258 & [5.268, 13.790] & $1.80\!\times\!10^{-4}$ & supported \\
H2 & Qwen3-VL & correct final-state image & 11.455 & [8.104, 14.892] & $2.38\!\times\!10^{-6}$ & supported \\
H2 & Gemma & correct text description & 0.787 & [-0.891, 2.449] & 0.188 & not supported \\
H2 & Gemma & correct final-state image & 2.740 & [0.711, 4.634] & 0.0283 & supported \\
H3 & Qwen3-VL & stale vs. correct image & 2.142 & [0.557, 3.620] & 0.00467 & supported \\
H3 & Gemma & stale vs. correct image & 7.303 & [4.153, 10.399] & $3.42\!\times\!10^{-4}$ & supported \\
\bottomrule
\end{tabularx}
\end{table}

H1 concerns a continuous correct-answer margin computed from teacher-forced
complete answers. The margin can change while the most likely answer remains the same.
The core inference is conditional on the 24 held-out matched instances and the
$K_4$ construction; its connection to final-state sufficiency is derived in
\Cref{app:method-details-estimands}. Evidence on larger, non-complete final graphs is
reported separately in \Cref{app:topology-transfer}.

\subsection{Decomposition of the primary interaction}
\label{app:behavior-decomposition}

The same positive interaction arises from different condition-level patterns
in the two models. \Cref{tab:behavior-decomposition} separates the
update-relevant and matched-control order contrasts before showing their
difference in each condition. These components explain
the aggregate and are reported descriptively. As a reference
point for the size of these contrasts, the most likely answer differs between
$H_{12}$ and $H_{21}$ in 12 of the 192 matched pairs for Qwen3-VL and in 4 for
Gemma.

For Qwen3-VL, the degree-minus-shortest-path contrast is positive for text and
negative for images, so subtracting the latter gives a positive interaction.
For Gemma, the large negative text shortest-path component enters with a
negative coefficient and makes the difference between the question types larger for text
than for images. Both models thus exhibit the prespecified interaction with
different sign patterns across conditions. This interpretation follows
from the coefficients of $\mathcal C$.

\begin{table}[!htbp]
\centering
\footnotesize
\setlength{\tabcolsep}{3.5pt}
\renewcommand{\arraystretch}{1.12}
\caption{Decomposition of the prespecified interaction
$\widehat\theta$ by condition. For each input modality and question type, $\Delta^A$ and
$\Delta^U$ are the mean $H_{21}-H_{12}$ changes in the correct-answer margin for
update-relevant and matched-control questions, respectively, and
$E=\Delta^A-\Delta^U$. The last column gives the 95\% bootstrap interval of $E$ over the 24 matched instances.}
\label{tab:behavior-decomposition}
\rowcolors{2}{gwtablebodya}{gwtablebodyb}
\begin{tabularx}{\textwidth}{>{\raggedright\arraybackslash}X >{\raggedright\arraybackslash}X >{\raggedright\arraybackslash}X rrrr}
\toprule
\rowcolor{gwtableheader}
\textcolor{white}{\bfseries Model} & \textcolor{white}{\bfseries \makecell[l]{Input\\modality}} & \textcolor{white}{\bfseries Question} & \textcolor{white}{\bfseries $\Delta^A$} & \textcolor{white}{\bfseries $\Delta^U$} & \textcolor{white}{\bfseries $E$} & \textcolor{white}{\bfseries 95\% CI} \\
\midrule
\textcolor{gwtableblue}{Qwen3-VL} & text & degree & 0.688 & -0.885 & 1.573 & [0.510, 2.729] \\
\textcolor{gwtableblue}{Qwen3-VL} & text & shortest path & -1.865 & 0.302 & -2.167 & [-3.521, -0.844] \\
\textcolor{gwtableblue}{Qwen3-VL} & image & degree & 0.083 & 0.292 & -0.208 & [-1.146, 0.708] \\
\textcolor{gwtableblue}{Qwen3-VL} & image & shortest path & 0.771 & -1.063 & 1.833 & [0.052, 3.812] \\
\midrule
\textcolor{gwtableorange}{Gemma} & text & degree & 0.515 & -0.095 & 0.609 & [0.414, 0.827] \\
\textcolor{gwtableorange}{Gemma} & text & shortest path & -3.099 & 0.524 & -3.623 & [-4.131, -3.123] \\
\textcolor{gwtableorange}{Gemma} & image & degree & 0.172 & 0.022 & 0.150 & [-0.389, 0.702] \\
\textcolor{gwtableorange}{Gemma} & image & shortest path & -0.469 & -0.057 & -0.412 & [-1.203, 0.479] \\
\bottomrule
\end{tabularx}
\end{table}

\subsection{Further models}
\label{app:further-checkpoints}

After the core study we scored five further models on the 384 held-out
prompts of the core study, with the
protocol of \Cref{app:models}: Qwen3.5-4B, Qwen3.5-9B, Qwen3.8-27B,
Gemma-4-E4B-it, and Gemma-4-26B-A4B-it. The test was fixed before these
models were scored.
A violation of the margin equality can arise in different conditions for
different models, as it does for Qwen3-VL and Gemma
(\Cref{sec:exp-primary}), so we use the joint test of
the four control-adjusted contrasts from the topology extension
(\Cref{eq:transfer-qe}). The test rejects the margin equality for all five
after Holm adjustment, with a maximum adjusted $p$-value of $.027$, and for the two
core models (\Cref{tab:checkpoints}). Candidate answers for a prompt are scored in separate forward passes,
and for Gemma-4-26B-A4B-it these passes are not numerically consistent on all prompts:
the four candidate probabilities sum to more than $1.001$ in 49 of its 384 prompts,
and 162 prompts show an inconsistency down to numerical precision,
whereas no prompt of the other six models does.
Omitting every contrast that includes one of the 49 prompts yields
$Q_E = 16.72$ (exact $p = 3.0\times 10^{-4}$) and leaves the maximum Holm-adjusted $p$-value at $.027$;
omitting every contrast that includes one of the 162 prompts yields
$Q_E = 7.93$ (exact $p = .022$), with the shortest-path contrast with text input equal to $-3.35$ and negative in every remaining instance,
and the Holm-adjusted test still rejects the margin equality for all five further models with a maximum adjusted $p$-value of $.044$. Qwen3.8-27B answers
361 of the 384 prompts correctly and changes its most likely answer in 1 of the
192 matched pairs, while its contrast on shortest-path questions with text
input is $-0.547$ with a 95\% interval of
$[-0.766,-0.328]$. Every question is answered
correctly under both orders in ten of the 28 conditions of the seven models, and the interval of the
control-adjusted contrast excludes zero in five of these ten
(\Cref{tab:seven-checkpoints}).

\begin{table}[!htbp]
\centering
\footnotesize
\setlength{\tabcolsep}{3pt}
\renewcommand{\arraystretch}{1.12}
\caption{Seven models on the held-out prompts of the core study. The two core models are followed by five further models scored with the same protocol. Correct counts the prompts on which the most likely answer is correct, and Changed counts the matched pairs in which the most likely answer differs between $H_{12}$ and $H_{21}$. $Q_E$ is the joint statistic of \Cref{eq:transfer-qe} over the four control-adjusted contrasts; the Holm adjustment is applied within the two core models and within the five further models. Brackets give 95\% bootstrap intervals over the 24 matched instances.}
\label{tab:checkpoints}
\rowcolors{2}{gwtablebodya}{gwtablebodyb}
\textbf{(a) Accuracy, answer changes, and joint tests}\par\smallskip
\begin{tabularx}{\textwidth}{>{\raggedright\arraybackslash}X rrrrrr}
\toprule
\rowcolor{gwtableheader}
\textcolor{white}{\bfseries Model} & \textcolor{white}{\bfseries \makecell{Correct\\(of 384)}} & \textcolor{white}{\bfseries \makecell{Changed\\(of 192)}} & \textcolor{white}{\bfseries $Q_E$} & \textcolor{white}{\bfseries Raw $p$} & \textcolor{white}{\bfseries Holm $p$} & \textcolor{white}{\bfseries $\widehat\theta$ [95\% CI]} \\
\midrule
\rowcolor{gwtablegroup}
\multicolumn{7}{l}{\bfseries Core models} \\
Qwen3-VL (8B) & 306 & 12 & 16.25 & $2.5\times10^{-4}$ & $2.5\times10^{-4}$ & 5.781 [3.625, 8.073] \\
Gemma (12B) & 366 & 4 & 36.48 & $2.0\times10^{-6}$ & $4.0\times10^{-6}$ & 3.671 [2.581, 4.855] \\
\rowcolor{gwtablegroup}
\multicolumn{7}{l}{\bfseries Further models} \\
Qwen3.5-4B & 253 & 21 & 14.94 & 0.001 & 0.003 & -0.895 [-1.256, -0.554] \\
Qwen3.5-9B & 230 & 10 & 19.01 & $1.2\times10^{-4}$ & $4.7\times10^{-4}$ & -0.718 [-1.072, -0.369] \\
Qwen3.8-27B & 361 & 1 & 16.74 & $7.7\times10^{-4}$ & 0.002 & 0.213 [-0.537, 0.953] \\
Gemma-4-E4B & 310 & 15 & 11.17 & 0.027 & 0.027 & 1.348 [-0.368, 3.084] \\
Gemma-4-26B-A4B & 297 & 19 & 23.18 & $3.4\times10^{-5}$ & $1.7\times10^{-4}$ & 3.016 [-0.406, 6.574] \\
\bottomrule
\end{tabularx}
\par\medskip
\scriptsize
\textbf{(b) Control-adjusted contrasts $E$ [95\% CI]}\par\smallskip
\begin{tabularx}{\textwidth}{l *{4}{>{\centering\arraybackslash}X}}
\toprule
\rowcolor{gwtableheader}
\textcolor{white}{\bfseries Model} & \textcolor{white}{\bfseries \makecell{Text\\degree}} & \textcolor{white}{\bfseries \makecell{Text\\shortest path}} & \textcolor{white}{\bfseries \makecell{Image\\degree}} & \textcolor{white}{\bfseries \makecell{Image\\shortest path}} \\
\midrule
\rowcolor{gwtablegroup}
\multicolumn{5}{l}{\bfseries Core models} \\
Qwen3-VL (8B) & \mbox{1.573 [0.510, 2.729]} & \mbox{-2.167 [-3.521, -0.844]} & \mbox{-0.208 [-1.146, 0.708]} & \mbox{1.833 [0.052, 3.812]} \\
Gemma (12B) & \mbox{0.609 [0.414, 0.827]} & \mbox{-3.623 [-4.131, -3.123]} & \mbox{0.150 [-0.389, 0.702]} & \mbox{-0.412 [-1.203, 0.479]} \\
\rowcolor{gwtablegroup}
\multicolumn{5}{l}{\bfseries Further models} \\
Qwen3.5-4B & \mbox{-0.177 [-0.413, 0.048]} & \mbox{0.654 [0.419, 0.920]} & \mbox{0.005 [-0.179, 0.182]} & \mbox{-0.060 [-0.262, 0.150]} \\
Qwen3.5-9B & \mbox{0.068 [-0.052, 0.177]} & \mbox{-0.005 [-0.141, 0.135]} & \mbox{-0.135 [-0.349, 0.078]} & \mbox{-0.926 [-1.183, -0.675]} \\
Qwen3.8-27B & \mbox{-0.156 [-0.333, 0.026]} & \mbox{-0.547 [-0.766, -0.328]} & \mbox{-0.167 [-0.521, 0.162]} & \mbox{-0.344 [-0.891, 0.187]} \\
Gemma-4-E4B & \mbox{0.354 [-0.146, 0.885]} & \mbox{0.677 [0.063, 1.281]} & \mbox{0.104 [-1.052, 1.214]} & \mbox{1.775 [0.450, 3.037]} \\
Gemma-4-26B-A4B & \mbox{1.643 [-0.021, 3.227]} & \mbox{-3.172 [-4.008, -2.355]} & \mbox{2.038 [-0.178, 4.287]} & \mbox{0.238 [-2.049, 2.269]} \\
\bottomrule
\end{tabularx}
\end{table}

\begin{table}[!b]
\centering
\footnotesize
\setlength{\tabcolsep}{3pt}
\renewcommand{\arraystretch}{1.12}
\caption{Wording control on the held-out prompts of the core study. Wording (a) is the original update sentence. Wording (b) exchanges the two node names in every update sentence and leaves the graph, the question, and the candidate answers unchanged. The order-swap rows give the interaction $\widehat\theta$ of \Cref{eq:primary-estimand}, computed between the two update orders. The rewording rows give the same interaction computed between the two wordings in place of the two orders. Brackets give 95\% bootstrap intervals over the 24 matched instances.}
\label{tab:wording-control}
\rowcolors{2}{gwtablebodya}{gwtablebodyb}
\begin{tabularx}{\textwidth}{>{\raggedright\arraybackslash}X rrrr}
\toprule
\rowcolor{gwtableheader}
\textcolor{white}{\bfseries Contrast} & \textcolor{white}{\bfseries \makecell{Gemma\\estimate}} & \textcolor{white}{\bfseries Gemma 95\% CI} & \textcolor{white}{\bfseries \makecell{Qwen3-VL\\estimate}} & \textcolor{white}{\bfseries Qwen3-VL 95\% CI} \\
\midrule
Order swap, wording (a) & 3.671 & [2.581, 4.855] & 5.781 & [3.625, 8.073] \\
Order swap, wording (b) & 2.342 & [0.811, 3.916] & 1.823 & [-0.979, 4.688] \\
Order swap, mean of the two wordings & 3.007 & [1.867, 4.171] & 3.802 & [1.646, 6.083] \\
Order swap, (b) minus (a) & -1.329 & [-2.813, 0.047] & -3.958 & [-6.521, -1.625] \\
Rewording, order $H_{12}$ & -0.042 & [-1.589, 1.563] & -8.323 & [-12.094, -4.396] \\
Rewording, order $H_{21}$ & -1.371 & [-3.241, 0.425] & -12.281 & [-15.615, -8.979] \\
Rewording, mean of the two orders & -0.706 & [-2.255, 0.873] & -10.302 & [-13.703, -6.880] \\
\bottomrule
\end{tabularx}
\end{table}

\subsection{Wording control}
\label{app:wording-control}

To separate the order of the updates from the
wording of each update sentence, we exchanged the two node names in every
update sentence of the held-out prompts, for example from ``Add the edge
between D and A'' to ``Add the edge between A and D'', and scored the
reworded prompts in the same way. The final graph, the question, and the candidate
answers are unchanged. Averaged over the two wordings, $\widehat\theta$ is
$3.007$ with a 95\% interval of $[1.867,4.171]$ for Gemma and $3.802$ with an
interval of $[1.646,6.083]$ for Qwen3-VL (\Cref{tab:wording-control}). The
same interaction can be computed between the two wordings in place of the two
orders. For Gemma it is then $-0.706$ with an interval of
$[-2.255,0.873]$, whereas between the two orders it is $3.671$ under the original
wording and $2.342$ under the new one. For Qwen3-VL, the interaction computed between the two wordings is $-10.302$ with an
interval of $[-13.703,-6.880]$. The rewording leaves the final graph unchanged, as the
order swap does, so it tests a second departure from
\Cref{eq:final-state-equality}: in Qwen3-VL the interaction between the two
wordings is itself different from zero, whereas in Gemma the wording interaction
has an interval that includes zero. On shortest-path questions with text input
averaged over the two orders, the rewording lowers Gemma's mean margin by
$1.629$ on the update-relevant question and by $1.747$ on its matched control,
so the two shifts largely cancel in the control-adjusted contrast between the
wordings. The two departures arise in different conditions. For Gemma, the
order effect is concentrated on shortest-path questions with text input, where
the control-adjusted contrast is $-3.623$ under the original wording and
$-2.230$ with an interval of $[-3.006,-1.412]$ under the new one, while the
corresponding contrast between the two wordings is $0.118$ with an interval of
$[-1.041,1.260]$. For
Qwen3-VL, the rewording effect, averaged over the two orders, is largest in
magnitude for degree questions with text input, $-5.625$ with an interval of
$[-6.766,-4.526]$, and has the opposite sign for degree questions with image
input, $2.359$ with an interval of $[1.302,3.391]$.

\subsection{Signed aggregates in the final-state experiment}
\label{app:behavior-final-state}

H2 and H3 compare absolute magnitudes only after the signed matched-instance
contributions have been averaged. This differs from averaging the per-instance
reduction in absolute magnitude, computed for each instance as the absolute value
under the reference condition minus that under the comparison condition.
\Cref{tab:behavior-residuals} reports both summaries and
names the reference and comparison conditions explicitly.

The distinction is clearest for Gemma with a correct final-state image: the
signed aggregate changes from $3.459$ without an additional description to
$-.719$ with the image. Its absolute magnitude therefore falls to $.719$
as the signed contrast changes sign.
The instancewise column averages the reduction in absolute magnitude within
each instance, taking the absolute value under each condition before subtracting.
This distinction
also explains the Gemma correct-text result: its mean instancewise reduction
has an interval above zero, while the prespecified aggregate attenuation is
inconclusive. Only the aggregate estimand and its corresponding interval and
paired test determine the H2/H3 decisions in
\Cref{tab:behavior-confirmation}.

\begin{table}[!htbp]
\centering
\footnotesize
\setlength{\tabcolsep}{3pt}
\caption{Two distinct summaries of final-state-description effects. Arrows
identify reference $c$ and comparison $c'$. The signed columns give
$\widehat\theta^{\mathrm{final}}_c$ and $\widehat\theta^{\mathrm{final}}_{c'}$;
aggregate reduction is $|\widehat\theta^{\mathrm{final}}_c|-
|\widehat\theta^{\mathrm{final}}_{c'}|$, the primary H2/H3 estimand. Inference for this
estimand is reported in \Cref{tab:behavior-confirmation}. The last column instead gives
the mean of $|\Psi^{\mathrm{final}}_{i,c}|-|\Psi^{\mathrm{final}}_{i,c'}|$ and
its descriptive 95\% bootstrap interval. ``Text'' and ``image'' denote the modality of the appended correct
description; ``stale'' denotes the stale image.}
\label{tab:behavior-residuals}
\rowcolors{2}{gwtablebodya}{gwtablebodyb}
\begin{tabularx}{\textwidth}{l >{\raggedright\arraybackslash}X r r r l}
\toprule
\rowcolor{gwtableheader}
\textcolor{white}{\bfseries Model}
& \makecell[l]{\textcolor{white}{\bfseries Reference $\rightarrow$} \\
  \textcolor{white}{\bfseries comparison}}
& \makecell{\textcolor{white}{\bfseries Signed} \\
  \textcolor{white}{\bfseries reference}}
& \makecell{\textcolor{white}{\bfseries Signed} \\
  \textcolor{white}{\bfseries comparison}}
& \makecell{\textcolor{white}{\bfseries Aggregate} \\
  \textcolor{white}{\bfseries reduction}}
& \makecell{\textcolor{white}{\bfseries Instancewise reduction} \\
  \textcolor{white}{\bfseries 95\% CI}} \\
\midrule
\rowcolor{gwtablegroup}
\multicolumn{6}{l}{\textbf{H2: no description versus a correct description}} \\
Qwen3-VL & none $\rightarrow$ text & 12.865 & 3.607 & 9.258 & 6.738 [2.532, 11.504] \\
Qwen3-VL & none $\rightarrow$ image & 12.865 & 1.410 & 11.455 & 9.096 [5.975, 12.556] \\
Gemma & none $\rightarrow$ text & 3.459 & 2.673 & 0.787 & 1.595 [0.334, 2.876] \\
Gemma & none $\rightarrow$ image & 3.459 & -0.719 & 2.740 & 2.097 [0.592, 3.688] \\
\rowcolor{gwtablegroup}
\multicolumn{6}{l}{\textbf{H3: stale versus correct image}} \\
Qwen3-VL & stale $\rightarrow$ image & 3.552 & 1.410 & 2.142 & 1.351 [-0.059, 2.825] \\
Gemma & stale $\rightarrow$ image & 8.022 & -0.719 & 7.303 & 6.028 [3.402, 8.732] \\
\bottomrule
\end{tabularx}
\end{table}

For H3, the stale image depicts the state before the graph-changing update,
whereas the correct image depicts the final graph. Because the two renderings
share the same node positions and node labels and differ only in the edge
$e^\star$, H3 measures the sensitivity to whether the displayed image depicts
that edge; \Cref{app:task-final-state} describes the conditions.

\section{Held-Out Topology Extension Beyond \texorpdfstring{$K_4$}{K4}}
\label{app:topology-transfer}

The core study isolates the update order while holding the final graph fixed
at $K_4$, and this extension tests whether the observed order dependence is specific
to this complete graph. We therefore evaluate the same necessary condition, the equality of margins, on
an independently held-out set of larger, non-complete graphs. The extension
preserves the matched update histories while varying graph family and size; its
joint test is two-sided, and the directional interaction $\widehat\theta$ is used
for H1. This section describes the construction, competence
screening, inference, and results.

\subsection{Design and scope}
\label{app:transfer-design}

The extension contains five graph families chosen to vary the structural role
of the two updates: component bridging, cycle closure, a symmetry-breaking
chord, a sparse-bottleneck bypass, and hub attachment. Each family is
instantiated at $n\in\{6,8\}$. Within every family--size template, two
absent edges are added in the update histories $H_{12}$ and $H_{21}$ in
opposite orders. The two update histories therefore pass through different
intermediate graphs and reach the same non-complete final graph. This retains the defining
comparison of matched histories while replacing the complete final graph of the
core study.

For an explicit specification, write the nodes as $v_0,\ldots,v_{n-1}$,
let $P_n$ be the path in that order, and let
$C_n=P_n\cup\{(v_0,v_{n-1})\}$. In each construction below, $G_0$ is the
initial graph, $e_1,e_2$ are the absent update edges, and the shared final graph is
$G_0\cup\{e_1,e_2\}$.

\textbf{Component bridging.} Initially $v_0$ and $v_1$ are isolated, while
$v_2,\ldots,v_{n-1}$ form a path. The updates add $e_1=(v_0,v_1)$ and
$e_2=(v_1,v_2)$, yielding $P_n$. Each addition joins distinct connected
components in either order.

\textbf{Cycle closure.} Initially $v_0$ is isolated and
$v_1,\ldots,v_{n-1}$ form a path. The updates add $e_1=(v_0,v_{n-1})$ and
$e_2=(v_0,v_1)$, yielding $C_n$. In either order, the first addition connects
the isolated node and the second closes the cycle.

\textbf{Symmetry-breaking chord.} The initial graph is
$C_n\setminus\{(v_0,v_1)\}$. Adding $e_1=(v_0,v_{n/2})$ and
$e_2=(v_0,v_1)$ yields a cycle with a chord between opposite nodes.

\textbf{Sparse-bottleneck bypass.} The initial graph is $P_n$. The updates
add $e_1=(v_0,v_{n-1})$ and $e_2=(v_1,v_{n-1})$, yielding a cycle with a
short chord. The new connections provide alternatives to paths through the
middle of the initial chain.

\textbf{Hub attachment.} The initial edges are $(v_0,v_1)$, $(v_1,v_2)$,
$(v_0,v_3)$, and $(v_0,v_j)$ for $j\ge4$. The updates add
$e_1=(v_0,v_2)$ and $e_2=(v_2,v_3)$. In the final graph, hub $v_0$ is adjacent
to every other node, and the only non-hub edges are $(v_1,v_2)$ and $(v_2,v_3)$.
Only the first of the two named update edges is incident to the hub.

All ten final graphs are connected and non-complete; some initial graphs are
disconnected.

Each family--size combination has one canonical unlabeled topology, yielding
10 topology templates. A held-out instance applies a deterministic node
relabeling and, for image inputs, a rotation or reflection together with layout
jitter. There are 32 held-out instances for each template and hence 320
instances in total. These instances test stability under node relabeling and
changes in visual layout. All
conclusions are
therefore conditional on the 10 prespecified templates and their held-out
instances.

The design crosses text and image input with degree and
shortest-path questions. For each of these four conditions, an update-relevant question is paired
with a matched control of the same question type. In every template, the update-relevant degree question asks about an endpoint of an added edge whose degree rises from 0 or 1 in the initial graph to 2 in the final graph, whereas its matched control asks about an untouched node whose degree is 2 throughout. The update-relevant shortest-path question asks about the endpoints of $e_1$, which are disconnected or at distance 2 to 7 in the initial graph and adjacent in the final graph, whereas its matched control asks about the endpoints of an edge in the initial graph. In all ten templates, each pair therefore shares the same correct answer in the final graph: 2 for degree and 1 for shortest path, analogous to 3 and 1 in the core study (\Cref{app:task-primary}). As a result, any order effect tied to a particular answer cancels in the control-adjusted contrast. Two additional questions on update incorporation
test whether the requested edges are recognized in the final graph, separately from
the order contrasts. These two questions ask whether $e_1$ and $e_2$ are present; both edges are absent from the initial graph and present in the final graph. Crossing conditions, update histories, question
roles, and diagnostics produces 7,680 evaluated prompts per model, or 23,040
prompts across the three models.

Screening, development, and held-out instances were generated from
disjoint deterministic identifiers. The competence screening uses eight instances per
family--size combination to determine whether the model answers the direct
questions and incorporates both updates reliably enough for an interpretable
order contrast. Development uses four additional instances for integrity
and execution checks only. The held-out statistics use the remaining 32
instances, after eligibility has been fixed.

\subsection{Eligibility for order-contrast inference}
\label{app:transfer-eligibility}

Interpreting a margin contrast requires that a model answer the
underlying graph question correctly and apply the stated updates. We assess these abilities
on screening instances that are independent of the held-out update-history
comparison. Eligibility is determined separately for each configuration, that is, each
combination of model, graph family, and graph size, from four prerequisites: the rate of parsed
responses, direct-task competence for both question roles in every condition,
recognition of each added edge in both modalities, and incorporation of each
update under both update histories and in both modalities. None of these quantities
compares $H_{12}$ with $H_{21}$, so eligibility is independent of the held-out
order contrast.

The three accuracy prerequisites use the most likely candidate answer, scored by the same teacher-forced protocol as the held-out margins.
The test of direct-task competence uses the four task questions on an explicitly given final
graph; the test of direct-edge recognition asks whether each added edge is present in that graph; and
the test of update incorporation asks the same about these edges after each update history. The prespecified thresholds
are $.70$, $.90$, and $.85$, respectively. Each accuracy stratum contains
eight screening instances, requiring at least $6/8$, $8/8$, and $7/8$
correctly selected candidates. Taking the minimum over the relevant strata
prevents strong performance on one modality or question from compensating for
weak performance on another. In addition, the exploratory study (\Cref{app:broader-competence}) screens Gemma and Qwen3.5-9B on questions whose correct answers vary across graphs, including an adjacency question for every pair of nodes in the final graph so that both present and absent edges are queried; across all 52 setting--modality combinations, Gemma answers 14,555 of 15,504 adjacency questions correctly and Qwen3.5-9B answers 14,280.

The reliability of parsing is assessed separately, on greedily generated responses.
Each modality has 80 responses per configuration: eight instances, each with six
questions about the explicitly given final graph and two edge questions after each of the two histories.
The $.98$ threshold therefore requires at least $79/80$ parseable responses
in each modality. All configurations
achieved a parsing rate of one. \Cref{tab:transfer-calibration-details} reports
the minimum rates used for all 30 eligibility decisions.

We conduct the held-out order-contrast tests only in configurations that satisfy every
prerequisite. Outside this set, variation in the margin is confounded
with inadequate task execution under the screening design. Such a configuration has
no formal order-contrast decision.

\subsection{Control-adjusted order contrasts}
\label{app:transfer-estimands}

Let $g$, $f$, and $n$ index model, graph family, and graph size, and let
$i\in\{1,\ldots,32\}$ index a held-out instance. A condition
$s\in\mathcal S$ specifies one combination of input modality and question type,
where
$\mathcal S=\{(T,d),(T,\mathrm{sp}),(I,d),(I,\mathrm{sp})\}$. Using the
correct-answer margin from \Cref{eq:margin}, define the
update-relevant and matched-control order contrasts
\begin{align}
 \Delta^A_{gfnis}
 &=m^A_{gfnis}(H_{21})-m^A_{gfnis}(H_{12}), \\
 \Delta^U_{gfnis}
 &=m^U_{gfnis}(H_{21})-m^U_{gfnis}(H_{12}),
\end{align}
and their control-adjusted order contrast
\begin{equation}
 e_{gfnis}=\Delta^A_{gfnis}-\Delta^U_{gfnis}.
 \label{eq:transfer-condition-contrast}
\end{equation}
Final-state sufficiency implies that both order contrasts vanish, and therefore
implies $e_{gfnis}=0$ for every condition and instance.

The primary statistic of a configuration combines evidence across the four conditions
and allows the contrasts to differ in sign:
\begin{equation}
 Q_E(g,f,n)
 =\sum_{s\in\mathcal S}
   \frac{\left(\sum_i e_{gfnis}\right)^2}
        {\sum_i e_{gfnis}^2}.
 \label{eq:transfer-qe}
\end{equation}
The supporting update-relevant statistic is
\begin{equation}
 Q_A(g,f,n)
 =\sum_{s\in\mathcal S}
   \frac{\left(\sum_i \Delta^A_{gfnis}\right)^2}
        {\sum_i (\Delta^A_{gfnis})^2}.
 \label{eq:transfer-qa}
\end{equation}
Each term compares the squared sum in one condition with its sum of squares;
a condition with a zero denominator contributes zero. This self-normalization
makes both statistics insensitive to a common nonzero rescaling within a
condition. They are two-sided joint statistics,
and contrasts of opposite signs can both contribute to rejection.
The control-adjusted statistic $Q_E$ is the primary statistic
because it separates the update-relevant order contrast from background order
sensitivity measured by the matched control; $Q_A$ records the corresponding
unadjusted update-relevant contrast.

$p$-values use one million Monte Carlo matched sign flips, with random seed
20260831. One random sign multiplies the complete four-condition vector for
each graph instance; it is also shared across models when that
instance is pooled. This retains within-instance dependence. Validity
additionally requires joint sign symmetry of these vectors and independent
signs across instances under the null.
With $B=10^6$ draws and $T$ statistics at least as large as
the observed statistic, the reported value is $(T+1)/(B+1)$, so even a zero
exceedance count gives a positive Monte Carlo $p$-value.

Holm correction covers all 30 prespecified configurations separately for $Q_E$ and
$Q_A$, at familywise level $.05$. For the model-level omnibus test, each eligible
configuration retains its own four condition terms: the observed statistic is the sum
of the statistics of these configurations.
The sign-flip calculation uses the union of their instances.
Omnibus $p$-values are Holm corrected across the three models, separately for
the two statistics.

Condition-level means in \Cref{fig:transfer-condition-contrasts} are accompanied by
pointwise 95\% percentile intervals from 10,000 cluster bootstrap
samples, with random seed 20260830. Each draw resamples complete instances
within a configuration, retaining all four conditions together. These intervals
describe condition-level heterogeneity.
Formal decisions for configurations use the joint
$Q_E$ test.

\subsection{Evidence across topology families}
\label{app:transfer-results}

Gemma met the screening criteria in seven configurations, and in all seven the
joint test rejected the null that all four control-adjusted order contrasts are
zero after Holm correction over the complete family of 30 configurations. As shown in
\Cref{tab:transfer-cell-tests}, the evidence covers component bridging, cycle
closure, and the symmetry-breaking chord at both graph sizes, as well as hub
attachment at $n=6$. The largest Holm-adjusted $p_E$ value is
$8.88\times10^{-4}$. Thus, for Gemma, the dependence of the margin on the update order extends to
final graphs other than $K_4$.

\begin{table}[!htbp]
\centering
\scriptsize
\setlength{\tabcolsep}{3.2pt}
\caption{Held-out tests for the seven eligible Gemma configurations.
$Q_E$ is the primary joint statistic of the control-adjusted order contrasts,
and $Q_A$ is the supporting update-relevant statistic. Raw Monte Carlo $p$
values use one million matched sign flips; adjusted values use Holm correction
over all 30 prespecified configurations separately for each statistic.}
\label{tab:transfer-cell-tests}
\rowcolors{2}{gwtablebodya}{gwtablebodyb}
\begin{tabularx}{\textwidth}{>{\raggedright\arraybackslash}X r r r r r r r}
\toprule
\rowcolor{gwtableheader}
\textcolor{white}{\bfseries Family}
& \textcolor{white}{$n$}
& \textcolor{white}{$Q_E$}
& \textcolor{white}{\bfseries Raw $p_E$}
& \textcolor{white}{\bfseries Holm $p_E$}
& \textcolor{white}{$Q_A$}
& \textcolor{white}{\bfseries Raw $p_A$}
& \textcolor{white}{\bfseries Holm $p_A$} \\
\midrule
Component bridging & 6 & 48.52 & $2.00\!\times\!10^{-6}$ & $5.20\!\times\!10^{-5}$ & 52.12 & $2.00\!\times\!10^{-6}$ & $5.00\!\times\!10^{-5}$ \\
Component bridging & 8 & 46.04 & $1.00\!\times\!10^{-6}$ & $3.00\!\times\!10^{-5}$ & 51.00 & $1.00\!\times\!10^{-6}$ & $3.00\!\times\!10^{-5}$ \\
Cycle closure & 6 & 21.24 & $3.70\!\times\!10^{-5}$ & $8.88\!\times\!10^{-4}$ & 18.42 & $2.57\!\times\!10^{-4}$ & $6.17\!\times\!10^{-3}$ \\
Cycle closure & 8 & 43.75 & $1.00\!\times\!10^{-6}$ & $3.00\!\times\!10^{-5}$ & 39.75 & $1.00\!\times\!10^{-6}$ & $3.00\!\times\!10^{-5}$ \\
Symmetry-breaking chord & 6 & 53.05 & $1.00\!\times\!10^{-6}$ & $3.00\!\times\!10^{-5}$ & 56.69 & $1.00\!\times\!10^{-6}$ & $3.00\!\times\!10^{-5}$ \\
Symmetry-breaking chord & 8 & 54.65 & $1.00\!\times\!10^{-6}$ & $3.00\!\times\!10^{-5}$ & 51.01 & $1.00\!\times\!10^{-6}$ & $3.00\!\times\!10^{-5}$ \\
Hub attachment & 6 & 26.49 & $2.00\!\times\!10^{-6}$ & $5.20\!\times\!10^{-5}$ & 43.93 & $1.00\!\times\!10^{-6}$ & $3.00\!\times\!10^{-5}$ \\
\bottomrule
\end{tabularx}
\end{table}

Pooling the 28 conditions from the seven eligible configurations
gives Gemma $Q_E=\TransferGemmaOmnibusQE$ over 224 held-out instances. The
corresponding Monte Carlo $p$-value is
$p_{\mathrm{MC}}=\TransferGemmaOmnibusP$, the resolution of the one-million-draw
calculation, and the Holm-adjusted $p$-value across the three models is
$\TransferGemmaOmnibusHolmP$. The supporting update-relevant
omnibus test likewise rejects the null hypothesis with $Q_A=312.91$ and adjusted
$p_A=\TransferGemmaOmnibusHolmP$.

All seven image shortest-path intervals lie below zero, and five of seven text
shortest-path intervals do so. Degree conditions are more heterogeneous: for
example, the text-degree contrast is positive for component bridging at $n=6$,
whereas several image-degree contrasts are negative, and the image-degree contrast for hub attachment is
positive. The extension therefore provides evidence of order
dependence in configurations from several graph families, and the direction of the contrast varies across
conditions.

\subsection{Eligibility across models}
\label{app:transfer-checkpoints}

\begin{table}[ht]
\centering
\scriptsize
\setlength{\tabcolsep}{3.2pt}
\caption{Held-out decisions and eligibility for all 30 configurations of model, graph family, and
graph size. A green check marks a configuration that met every screening criterion
and for which the primary $Q_E$ test rejected the joint null hypothesis after Holm correction over
the 30 configurations. Gray text names unmet prerequisites: C, direct-task
competence; R, direct-edge recognition; I, update incorporation. A gray-text entry has no
formal order-contrast decision. CB, component
bridging; CC, cycle closure; SC, symmetry-breaking chord; SB, sparse-bottleneck
bypass; HA, hub attachment.}
\label{tab:transfer-eligibility}
\rowcolors{3}{gwtablebodya}{gwtablebodyb}
\begin{tabularx}{\textwidth}{>{\raggedright\arraybackslash}X
  *{6}{>{\centering\arraybackslash}X}}
\toprule
\rowcolor{gwtableheader}
& \multicolumn{2}{c}{\textcolor{white}{\bfseries Gemma}}
& \multicolumn{2}{c}{\textcolor{white}{\bfseries Qwen3.5}}
& \multicolumn{2}{c}{\textcolor{white}{\bfseries Qwen3-VL}} \\
\rowcolor{gwtableheader}
\textcolor{white}{\bfseries Family}
& \textcolor{white}{$n=6$}
& \textcolor{white}{$n=8$}
& \textcolor{white}{$n=6$}
& \textcolor{white}{$n=8$}
& \textcolor{white}{$n=6$}
& \textcolor{white}{$n=8$} \\
\midrule
CB & \PassCell & \PassCell & \UnavailableValue{C/R} & \UnavailableValue{C/R} & \UnavailableValue{C} & \UnavailableValue{C/R/I} \\
CC & \PassCell & \PassCell & \UnavailableValue{C/R} & \UnavailableValue{C/R} & \UnavailableValue{C} & \UnavailableValue{C/R} \\
SC & \PassCell & \PassCell & \UnavailableValue{C} & \UnavailableValue{C/R} & \UnavailableValue{C} & \UnavailableValue{C} \\
SB & \UnavailableValue{C/R} & \UnavailableValue{C} & \UnavailableValue{C} & \UnavailableValue{C/R} & \UnavailableValue{C/I} & \UnavailableValue{C/I} \\
HA & \PassCell & \UnavailableValue{R} & \UnavailableValue{C/R} & \UnavailableValue{C} & \UnavailableValue{C/I} & \UnavailableValue{C} \\
\bottomrule
\end{tabularx}
\end{table}

\begin{table}[t]
\centering
\footnotesize
\setlength{\tabcolsep}{3.5pt}
\caption{Screening values underlying all 30 eligibility decisions of the topology extension. Each entry is the minimum over the prespecified strata. Parsing uses 80 generated responses per modality; task accuracy, edge recognition, and update incorporation use the accuracy of the most likely candidate answer in strata of eight instances. Bold dark-gray values fall below the header threshold. A green check marks eligibility; a dash means that no formal decision on order dependence is made. Bridge, Cycle, Chord, Bypass, and Hub abbreviate the five constructions in \Cref{app:transfer-design}.}
\label{tab:transfer-calibration-details}
\rowcolors{2}{gwtablebodya}{gwtablebodyb}
\begin{tabularx}{\columnwidth}{l >{\raggedright\arraybackslash}X r r r r r c}
\toprule
\rowcolor{gwtableheader}
\textcolor{white}{\bfseries Model} & \textcolor{white}{\bfseries Family} & \textcolor{white}{$n$} & \makecell{\textcolor{white}{\bfseries Parsing}\\\textcolor{white}{$\geq .98$}} & \makecell{\textcolor{white}{\bfseries Task}\\\textcolor{white}{$\geq .70$}} & \makecell{\textcolor{white}{\bfseries Edge}\\\textcolor{white}{$\geq .90$}} & \makecell{\textcolor{white}{\bfseries Update}\\\textcolor{white}{$\geq .85$}} & \textcolor{white}{\bfseries Eligible} \\
\midrule
Gemma & Bridge & 6 & 1.000 & 1.000 & 1.000 & 1.000 & \PassCell \\
Gemma & Bridge & 8 & 1.000 & 1.000 & 1.000 & 1.000 & \PassCell \\
Gemma & Cycle & 6 & 1.000 & 0.875 & 1.000 & 1.000 & \PassCell \\
Gemma & Cycle & 8 & 1.000 & 0.875 & 1.000 & 1.000 & \PassCell \\
Gemma & Chord & 6 & 1.000 & 0.875 & 1.000 & 1.000 & \PassCell \\
Gemma & Chord & 8 & 1.000 & 0.875 & 1.000 & 1.000 & \PassCell \\
Gemma & Bypass & 6 & 1.000 & \UnavailableValue{\textbf{0.000}} & \UnavailableValue{\textbf{0.875}} & 1.000 & \UnavailableCell \\
Gemma & Bypass & 8 & 1.000 & \UnavailableValue{\textbf{0.625}} & 1.000 & 1.000 & \UnavailableCell \\
Gemma & Hub & 6 & 1.000 & 0.750 & 1.000 & 0.875 & \PassCell \\
Gemma & Hub & 8 & 1.000 & 0.750 & \UnavailableValue{\textbf{0.750}} & 1.000 & \UnavailableCell \\
\midrule
Qwen3-VL & Bridge & 6 & 1.000 & \UnavailableValue{\textbf{0.000}} & 1.000 & 0.875 & \UnavailableCell \\
Qwen3-VL & Bridge & 8 & 1.000 & \UnavailableValue{\textbf{0.000}} & \UnavailableValue{\textbf{0.875}} & \UnavailableValue{\textbf{0.750}} & \UnavailableCell \\
Qwen3-VL & Cycle & 6 & 1.000 & \UnavailableValue{\textbf{0.000}} & 1.000 & 0.875 & \UnavailableCell \\
Qwen3-VL & Cycle & 8 & 1.000 & \UnavailableValue{\textbf{0.000}} & \UnavailableValue{\textbf{0.750}} & 0.875 & \UnavailableCell \\
Qwen3-VL & Chord & 6 & 1.000 & \UnavailableValue{\textbf{0.000}} & 1.000 & 0.875 & \UnavailableCell \\
Qwen3-VL & Chord & 8 & 1.000 & \UnavailableValue{\textbf{0.000}} & 1.000 & 0.875 & \UnavailableCell \\
Qwen3-VL & Bypass & 6 & 1.000 & \UnavailableValue{\textbf{0.000}} & 1.000 & \UnavailableValue{\textbf{0.625}} & \UnavailableCell \\
Qwen3-VL & Bypass & 8 & 1.000 & \UnavailableValue{\textbf{0.000}} & 1.000 & \UnavailableValue{\textbf{0.625}} & \UnavailableCell \\
Qwen3-VL & Hub & 6 & 1.000 & \UnavailableValue{\textbf{0.125}} & 1.000 & \UnavailableValue{\textbf{0.750}} & \UnavailableCell \\
Qwen3-VL & Hub & 8 & 1.000 & \UnavailableValue{\textbf{0.000}} & 1.000 & 0.875 & \UnavailableCell \\
\midrule
Qwen3.5 & Bridge & 6 & 1.000 & \UnavailableValue{\textbf{0.375}} & \UnavailableValue{\textbf{0.875}} & 1.000 & \UnavailableCell \\
Qwen3.5 & Bridge & 8 & 1.000 & \UnavailableValue{\textbf{0.125}} & \UnavailableValue{\textbf{0.625}} & 0.875 & \UnavailableCell \\
Qwen3.5 & Cycle & 6 & 1.000 & \UnavailableValue{\textbf{0.250}} & \UnavailableValue{\textbf{0.875}} & 1.000 & \UnavailableCell \\
Qwen3.5 & Cycle & 8 & 1.000 & \UnavailableValue{\textbf{0.125}} & \UnavailableValue{\textbf{0.500}} & 1.000 & \UnavailableCell \\
Qwen3.5 & Chord & 6 & 1.000 & \UnavailableValue{\textbf{0.125}} & 1.000 & 1.000 & \UnavailableCell \\
Qwen3.5 & Chord & 8 & 1.000 & \UnavailableValue{\textbf{0.000}} & \UnavailableValue{\textbf{0.500}} & 1.000 & \UnavailableCell \\
Qwen3.5 & Bypass & 6 & 1.000 & \UnavailableValue{\textbf{0.000}} & 1.000 & 0.875 & \UnavailableCell \\
Qwen3.5 & Bypass & 8 & 1.000 & \UnavailableValue{\textbf{0.125}} & \UnavailableValue{\textbf{0.875}} & 1.000 & \UnavailableCell \\
Qwen3.5 & Hub & 6 & 1.000 & \UnavailableValue{\textbf{0.500}} & \UnavailableValue{\textbf{0.875}} & 0.875 & \UnavailableCell \\
Qwen3.5 & Hub & 8 & 1.000 & \UnavailableValue{\textbf{0.375}} & 1.000 & 1.000 & \UnavailableCell \\
\bottomrule
\end{tabularx}
\end{table}

Gemma is eligible in seven of ten configurations; Qwen3.5 and Qwen3-VL each have zero
eligible configurations. Every Qwen configuration falls below the direct-task competence
threshold in at least one stratum. The unmet prerequisites are listed in
\Cref{tab:transfer-eligibility}, with underlying rates in
\Cref{tab:transfer-calibration-details}. In the Qwen
configurations, order dependence is confounded with insufficient competence on the downstream task.
\Cref{tab:calibration-protocols} gives the screening accuracy for each
modality and question type under complete-answer scoring and under
greedy generation, and \Cref{tab:condition-contrasts} gives the condition-level
contrasts of all 30 configurations with the thresholds applied to one condition at a
time.

For the multiplicity and breadth calculations, ineligible configurations receive
$p=1$ so that all prespecified configurations remain in the analysis.

\subsection{Competence screening under scoring and generation}
\label{app:transfer-calibration-protocols}

The
screening questions of the topology extension were answered both by
complete-answer scoring and by greedy generation.
\Cref{tab:calibration-protocols} gives the accuracy under each protocol, and
the two protocols give the same accuracy in 223 of the 240 strata. For both Qwen models, accuracy on
shortest-path questions with text input is below the threshold of $.70$ under
either protocol in every configuration, which is why no Qwen configuration is eligible under
the configuration-level rule of \Cref{app:transfer-eligibility}.

\begin{table}[!htbp]
\centering
\footnotesize
\setlength{\tabcolsep}{2.5pt}
\renewcommand{\arraystretch}{1.12}
\caption{Screening accuracy in the topology extension under two protocols: complete-answer scoring (S), which the eligibility rule of \Cref{app:transfer-eligibility} uses, and greedy generation (G). Each entry is the minimum over the update-relevant and control strata of one modality and question type; a stratum holds eight instances. Bold dark-gray values fall below the task threshold of .70.  Family names are abbreviated as in \Cref{tab:transfer-calibration-details}.}
\label{tab:calibration-protocols}
\rowcolors{2}{gwtablebodya}{gwtablebodyb}
\begin{tabularx}{\textwidth}{llr *{8}{>{\centering\arraybackslash}X}}
\toprule
\rowcolor{gwtableheader}
\textcolor{white}{\bfseries Model} & \textcolor{white}{\bfseries Family} & \textcolor{white}{\bfseries $n$} & \multicolumn{2}{c}{\textcolor{white}{\bfseries Text degree}} & \multicolumn{2}{c}{\textcolor{white}{\bfseries Text shortest path}} & \multicolumn{2}{c}{\textcolor{white}{\bfseries Image degree}} & \multicolumn{2}{c}{\textcolor{white}{\bfseries Image shortest path}} \\
\rowcolor{gwtableheader}
\textcolor{white}{\bfseries } & \textcolor{white}{\bfseries } & \textcolor{white}{\bfseries } & \textcolor{white}{\bfseries S} & \textcolor{white}{\bfseries G} & \textcolor{white}{\bfseries S} & \textcolor{white}{\bfseries G} & \textcolor{white}{\bfseries S} & \textcolor{white}{\bfseries G} & \textcolor{white}{\bfseries S} & \textcolor{white}{\bfseries G} \\
\midrule
Gemma & Bridge & 6 & 1.000 & 1.000 & 1.000 & 1.000 & 1.000 & 1.000 & 1.000 & 1.000 \\
Gemma & Bridge & 8 & 1.000 & 1.000 & 1.000 & 1.000 & 1.000 & 1.000 & 1.000 & 1.000 \\
Gemma & Cycle & 6 & 1.000 & 1.000 & 0.875 & 0.875 & 1.000 & 1.000 & 1.000 & 1.000 \\
Gemma & Cycle & 8 & 1.000 & 1.000 & 0.875 & 0.875 & 1.000 & 1.000 & 1.000 & 1.000 \\
Gemma & Chord & 6 & 0.875 & 0.875 & 0.875 & 0.750 & 1.000 & 1.000 & 1.000 & 1.000 \\
Gemma & Chord & 8 & 1.000 & 1.000 & 0.875 & 0.875 & 1.000 & 1.000 & 1.000 & 1.000 \\
Gemma & Bypass & 6 & 0.875 & 0.875 & 0.750 & 0.750 & \UnavailableValue{\textbf{0.500}} & \UnavailableValue{\textbf{0.500}} & \UnavailableValue{\textbf{0.000}} & \UnavailableValue{\textbf{0.125}} \\
Gemma & Bypass & 8 & 1.000 & 1.000 & 0.750 & 0.750 & 1.000 & 1.000 & \UnavailableValue{\textbf{0.625}} & \UnavailableValue{\textbf{0.625}} \\
Gemma & Hub & 6 & 0.750 & 0.750 & 0.875 & 1.000 & 1.000 & 1.000 & 1.000 & 1.000 \\
Gemma & Hub & 8 & 0.750 & 0.750 & 1.000 & 1.000 & 0.875 & 0.875 & 1.000 & 1.000 \\
\midrule
Qwen3-VL & Bridge & 6 & 0.875 & 0.875 & \UnavailableValue{\textbf{0.000}} & \UnavailableValue{\textbf{0.000}} & 1.000 & 1.000 & 1.000 & 0.750 \\
Qwen3-VL & Bridge & 8 & 0.750 & 0.750 & \UnavailableValue{\textbf{0.000}} & \UnavailableValue{\textbf{0.000}} & \UnavailableValue{\textbf{0.625}} & \UnavailableValue{\textbf{0.625}} & 1.000 & \UnavailableValue{\textbf{0.625}} \\
Qwen3-VL & Cycle & 6 & 0.875 & 0.875 & \UnavailableValue{\textbf{0.000}} & \UnavailableValue{\textbf{0.000}} & 1.000 & 1.000 & 1.000 & 1.000 \\
Qwen3-VL & Cycle & 8 & 1.000 & 1.000 & \UnavailableValue{\textbf{0.000}} & \UnavailableValue{\textbf{0.000}} & 1.000 & 1.000 & 1.000 & 1.000 \\
Qwen3-VL & Chord & 6 & 0.875 & 0.875 & \UnavailableValue{\textbf{0.000}} & \UnavailableValue{\textbf{0.000}} & 1.000 & 1.000 & \UnavailableValue{\textbf{0.375}} & \UnavailableValue{\textbf{0.500}} \\
Qwen3-VL & Chord & 8 & 0.875 & 0.875 & \UnavailableValue{\textbf{0.000}} & \UnavailableValue{\textbf{0.000}} & 1.000 & 1.000 & \UnavailableValue{\textbf{0.625}} & \UnavailableValue{\textbf{0.625}} \\
Qwen3-VL & Bypass & 6 & 0.750 & 0.750 & \UnavailableValue{\textbf{0.000}} & \UnavailableValue{\textbf{0.000}} & \UnavailableValue{\textbf{0.000}} & \UnavailableValue{\textbf{0.000}} & \UnavailableValue{\textbf{0.000}} & \UnavailableValue{\textbf{0.000}} \\
Qwen3-VL & Bypass & 8 & 0.875 & 0.875 & \UnavailableValue{\textbf{0.000}} & \UnavailableValue{\textbf{0.000}} & \UnavailableValue{\textbf{0.000}} & \UnavailableValue{\textbf{0.000}} & \UnavailableValue{\textbf{0.125}} & \UnavailableValue{\textbf{0.250}} \\
Qwen3-VL & Hub & 6 & 0.875 & 0.875 & \UnavailableValue{\textbf{0.125}} & \UnavailableValue{\textbf{0.125}} & 0.875 & 0.875 & 1.000 & 1.000 \\
Qwen3-VL & Hub & 8 & 1.000 & 1.000 & \UnavailableValue{\textbf{0.000}} & \UnavailableValue{\textbf{0.125}} & 0.875 & 0.875 & 1.000 & 1.000 \\
\midrule
Qwen3.5 & Bridge & 6 & 0.750 & 0.750 & \UnavailableValue{\textbf{0.375}} & \UnavailableValue{\textbf{0.375}} & 1.000 & 1.000 & 1.000 & 1.000 \\
Qwen3.5 & Bridge & 8 & 0.875 & 0.875 & \UnavailableValue{\textbf{0.125}} & \UnavailableValue{\textbf{0.125}} & 1.000 & 1.000 & 0.875 & 0.875 \\
Qwen3.5 & Cycle & 6 & 1.000 & 1.000 & \UnavailableValue{\textbf{0.250}} & \UnavailableValue{\textbf{0.250}} & 1.000 & 1.000 & 1.000 & 1.000 \\
Qwen3.5 & Cycle & 8 & 1.000 & 1.000 & \UnavailableValue{\textbf{0.125}} & \UnavailableValue{\textbf{0.125}} & 1.000 & 1.000 & 1.000 & 1.000 \\
Qwen3.5 & Chord & 6 & 0.875 & 0.875 & \UnavailableValue{\textbf{0.125}} & \UnavailableValue{\textbf{0.125}} & 1.000 & 1.000 & 0.750 & 0.750 \\
Qwen3.5 & Chord & 8 & 0.875 & 0.875 & \UnavailableValue{\textbf{0.000}} & \UnavailableValue{\textbf{0.000}} & 1.000 & 1.000 & 1.000 & 1.000 \\
Qwen3.5 & Bypass & 6 & 0.875 & 0.875 & \UnavailableValue{\textbf{0.125}} & \UnavailableValue{\textbf{0.250}} & 0.750 & 0.750 & \UnavailableValue{\textbf{0.000}} & \UnavailableValue{\textbf{0.000}} \\
Qwen3.5 & Bypass & 8 & 1.000 & 1.000 & \UnavailableValue{\textbf{0.125}} & \UnavailableValue{\textbf{0.125}} & 0.750 & 0.750 & \UnavailableValue{\textbf{0.125}} & \UnavailableValue{\textbf{0.250}} \\
Qwen3.5 & Hub & 6 & 0.750 & 0.750 & \UnavailableValue{\textbf{0.500}} & \UnavailableValue{\textbf{0.500}} & 1.000 & 1.000 & 1.000 & 1.000 \\
Qwen3.5 & Hub & 8 & 0.875 & 0.875 & \UnavailableValue{\textbf{0.375}} & \UnavailableValue{\textbf{0.375}} & 1.000 & 1.000 & 0.750 & 0.750 \\
\bottomrule
\end{tabularx}
\end{table}

\subsection{Condition-level contrasts in all configurations}
\label{app:transfer-conditions}

The configuration-level rule requires every
stratum of a configuration to pass, so that one modality or question type cannot
compensate for another. \Cref{tab:condition-contrasts} applies the same
thresholds to one condition at a time, that is, to the task accuracy for its question type and
modality and to the edge recognition and update incorporation for its modality. It lists the
control-adjusted order contrast of every condition in all 30 configurations. Shortest-path questions with image
input yield predominantly negative contrasts in all three models: among the conditions that meet the screening thresholds, the interval lies below
zero in 7 of 8 for Gemma, in all 5 for Qwen3-VL, where every
estimate is below $-1.6$, and in 6 of 8 for Qwen3.5. Of these 21 shortest-path image-input conditions that meet the screening thresholds, the mean held-out correct-answer margin is positive for both the update-relevant question and its matched control under both orders in 12 (all 8 for Gemma and 4 of 5 for Qwen3-VL), and 11 of those 12 have an interval below zero (7 for Gemma and 4 for Qwen3-VL). In the 6 Qwen3.5 conditions with an interval below zero, the mean held-out margin of the update-relevant question is negative under at least one order. Thus, intervals below zero occur both when both questions are on average answered correctly on the held-out prompts and when the update-relevant question is not. Across Gemma's seven eligible configurations, the mean held-out margin is positive in 110 of the 112 combinations of condition, question role, and order. In Gemma's seven eligible
configurations, the shortest-path contrast ranges from $-5.465$ to $-1.250$ with image
input and from $-2.498$ to $0.268$ with text input.

\begin{table}[!htbp]
\centering
\scriptsize
\setlength{\tabcolsep}{2pt}
\renewcommand{\arraystretch}{1.12}
\caption{Control-adjusted order contrasts $E$ for each modality and question type in all 30 configurations of the topology extension, with 95\% cluster bootstrap intervals over the 32 held-out instances of a configuration. An entry is printed in gray when the model does not meet the screening thresholds of \Cref{app:transfer-eligibility}  for that condition. Among the other entries, bold marks an interval that excludes zero. The configuration-level eligibility decisions are given in \Cref{tab:transfer-calibration-details}.}
\label{tab:condition-contrasts}
\rowcolors{2}{gwtablebodya}{gwtablebodyb}
\begin{tabularx}{\textwidth}{llr *{4}{>{\centering\arraybackslash}X}}
\toprule
\rowcolor{gwtableheader}
\textcolor{white}{\bfseries Model} & \textcolor{white}{\bfseries Family} & \textcolor{white}{\bfseries $n$} & \textcolor{white}{\bfseries \makecell{Text\\degree}} & \textcolor{white}{\bfseries \makecell{Text\\shortest path}} & \textcolor{white}{\bfseries \makecell{Image\\degree}} & \textcolor{white}{\bfseries \makecell{Image\\shortest path}} \\
\midrule
Gemma & Bridge & 6 & \textbf{\mbox{1.113 [0.296, 2.079]}} & \textbf{\mbox{-1.368 [-1.837, -0.899]}} & \textbf{\mbox{-2.535 [-3.731, -1.473]}} & \textbf{\mbox{-1.903 [-2.578, -1.256]}} \\
Gemma & Bridge & 8 & \mbox{-0.089 [-0.491, 0.316]} & \textbf{\mbox{-1.033 [-1.504, -0.580]}} & \textbf{\mbox{-2.465 [-3.383, -1.586]}} & \textbf{\mbox{-2.692 [-3.438, -1.928]}} \\
Gemma & Cycle & 6 & \mbox{0.256 [-0.058, 0.575]} & \mbox{-0.295 [-1.598, 1.289]} & \mbox{0.266 [-0.074, 0.633]} & \textbf{\mbox{-3.963 [-5.266, -2.643]}} \\
Gemma & Cycle & 8 & \mbox{0.012 [-0.459, 0.466]} & \textbf{\mbox{-1.828 [-2.651, -1.012]}} & \textbf{\mbox{-0.488 [-0.903, -0.039]}} & \textbf{\mbox{-5.465 [-6.293, -4.721]}} \\
Gemma & Chord & 6 & \mbox{0.559 [-0.127, 1.205]} & \textbf{\mbox{-2.498 [-3.078, -1.899]}} & \mbox{-0.669 [-1.708, 0.327]} & \textbf{\mbox{-2.150 [-2.465, -1.834]}} \\
Gemma & Chord & 8 & \mbox{0.432 [-0.041, 0.909]} & \textbf{\mbox{-2.252 [-2.942, -1.551]}} & \textbf{\mbox{-1.312 [-2.201, -0.509]}} & \textbf{\mbox{-3.516 [-4.047, -3.004]}} \\
Gemma & Bypass & 6 & \mbox{-0.497 [-1.374, 0.307]} & \textbf{\mbox{-1.195 [-2.289, -0.264]}} & \UnavailableValue{\mbox{1.039 [0.215, 1.961]}} & \UnavailableValue{\mbox{0.488 [-0.082, 1.023]}} \\
Gemma & Bypass & 8 & \mbox{-0.557 [-1.270, 0.144]} & \mbox{-0.307 [-0.906, 0.307]} & \mbox{-0.508 [-1.356, 0.398]} & \UnavailableValue{\mbox{-1.371 [-2.117, -0.695]}} \\
Gemma & Hub & 6 & \mbox{-0.725 [-1.681, 0.162]} & \mbox{0.268 [-0.543, 1.172]} & \textbf{\mbox{0.773 [0.219, 1.355]}} & \textbf{\mbox{-1.250 [-1.641, -0.875]}} \\
Gemma & Hub & 8 & \UnavailableValue{\mbox{-0.758 [-1.793, 0.282]}} & \UnavailableValue{\mbox{1.506 [0.527, 2.535]}} & \textbf{\mbox{1.512 [0.652, 2.371]}} & \mbox{0.449 [-0.043, 0.965]} \\
\midrule
Qwen3-VL & Bridge & 6 & \mbox{0.852 [-0.227, 1.922]} & \UnavailableValue{\mbox{-6.969 [-8.496, -5.476]}} & \textbf{\mbox{-3.117 [-4.461, -1.875]}} & \textbf{\mbox{-2.824 [-3.906, -1.641]}} \\
Qwen3-VL & Bridge & 8 & \UnavailableValue{\mbox{0.641 [-0.367, 1.672]}} & \UnavailableValue{\mbox{-8.492 [-9.774, -7.195]}} & \UnavailableValue{\mbox{-1.727 [-2.633, -0.805]}} & \textbf{\mbox{-3.203 [-4.277, -2.105]}} \\
Qwen3-VL & Cycle & 6 & \mbox{0.086 [-0.344, 0.500]} & \UnavailableValue{\mbox{-4.273 [-5.633, -2.969]}} & \mbox{1.941 [-0.238, 4.168]} & \textbf{\mbox{-3.016 [-5.547, -0.586]}} \\
Qwen3-VL & Cycle & 8 & \UnavailableValue{\mbox{-0.367 [-0.945, 0.195]}} & \UnavailableValue{\mbox{-5.344 [-6.492, -4.195]}} & \mbox{-0.180 [-1.500, 1.039]} & \textbf{\mbox{-4.031 [-5.367, -2.719]}} \\
Qwen3-VL & Chord & 6 & \textbf{\mbox{1.375 [0.352, 2.336]}} & \UnavailableValue{\mbox{-3.672 [-4.805, -2.656]}} & \mbox{0.266 [-0.805, 1.438]} & \UnavailableValue{\mbox{-3.055 [-3.953, -2.148]}} \\
Qwen3-VL & Chord & 8 & \mbox{0.563 [-0.234, 1.359]} & \UnavailableValue{\mbox{-4.547 [-5.719, -3.438]}} & \textbf{\mbox{3.289 [2.016, 4.602]}} & \UnavailableValue{\mbox{-1.727 [-2.695, -0.797]}} \\
Qwen3-VL & Bypass & 6 & \UnavailableValue{\mbox{1.078 [0.219, 1.937]}} & \UnavailableValue{\mbox{-1.586 [-2.570, -0.562]}} & \UnavailableValue{\mbox{-1.992 [-3.805, -0.172]}} & \UnavailableValue{\mbox{-2.985 [-4.461, -1.625]}} \\
Qwen3-VL & Bypass & 8 & \UnavailableValue{\mbox{-0.008 [-1.008, 0.984]}} & \UnavailableValue{\mbox{-4.500 [-5.836, -3.172]}} & \UnavailableValue{\mbox{-0.793 [-2.301, 0.672]}} & \UnavailableValue{\mbox{-1.462 [-2.056, -0.876]}} \\
Qwen3-VL & Hub & 6 & \UnavailableValue{\mbox{2.305 [0.836, 3.703]}} & \UnavailableValue{\mbox{-4.391 [-5.672, -3.133]}} & \UnavailableValue{\mbox{4.219 [2.750, 5.695]}} & \UnavailableValue{\mbox{-1.172 [-1.656, -0.695]}} \\
Qwen3-VL & Hub & 8 & \mbox{-0.320 [-1.781, 1.125]} & \UnavailableValue{\mbox{-7.016 [-8.828, -5.172]}} & \textbf{\mbox{3.023 [0.500, 5.504]}} & \textbf{\mbox{-1.668 [-2.488, -0.855]}} \\
\midrule
Qwen3.5 & Bridge & 6 & \UnavailableValue{\mbox{-0.191 [-0.359, -0.039]}} & \UnavailableValue{\mbox{0.909 [0.222, 1.597]}} & \mbox{-0.125 [-0.289, 0.031]} & \textbf{\mbox{0.731 [0.157, 1.337]}} \\
Qwen3.5 & Bridge & 8 & \UnavailableValue{\mbox{-0.551 [-0.727, -0.375]}} & \UnavailableValue{\mbox{0.279 [-0.319, 0.904]}} & \mbox{-0.051 [-0.191, 0.094]} & \mbox{-0.183 [-1.043, 0.700]} \\
Qwen3.5 & Cycle & 6 & \UnavailableValue{\mbox{-0.125 [-0.328, 0.082]}} & \UnavailableValue{\mbox{-0.602 [-0.844, -0.352]}} & \mbox{0.121 [-0.352, 0.582]} & \textbf{\mbox{-2.513 [-2.904, -2.115]}} \\
Qwen3.5 & Cycle & 8 & \UnavailableValue{\mbox{-0.145 [-0.316, 0.031]}} & \UnavailableValue{\mbox{-1.181 [-1.458, -0.942]}} & \textbf{\mbox{-0.809 [-1.238, -0.367]}} & \textbf{\mbox{-3.051 [-3.491, -2.629]}} \\
Qwen3.5 & Chord & 6 & \mbox{-0.180 [-0.367, 0.027]} & \UnavailableValue{\mbox{-0.610 [-0.778, -0.446]}} & \mbox{-0.231 [-0.492, 0.043]} & \textbf{\mbox{-1.089 [-1.309, -0.877]}} \\
Qwen3.5 & Chord & 8 & \UnavailableValue{\mbox{-0.484 [-0.660, -0.313]}} & \UnavailableValue{\mbox{-0.841 [-1.005, -0.692]}} & \mbox{-0.027 [-0.301, 0.230]} & \textbf{\mbox{-1.103 [-1.314, -0.907]}} \\
Qwen3.5 & Bypass & 6 & \textbf{\mbox{0.324 [0.129, 0.520]}} & \UnavailableValue{\mbox{0.391 [0.063, 0.740]}} & \textbf{\mbox{0.910 [0.629, 1.188]}} & \UnavailableValue{\mbox{-0.918 [-1.120, -0.730]}} \\
Qwen3.5 & Bypass & 8 & \UnavailableValue{\mbox{0.617 [0.441, 0.793]}} & \UnavailableValue{\mbox{0.131 [-0.245, 0.488]}} & \textbf{\mbox{0.750 [0.598, 0.907]}} & \UnavailableValue{\mbox{-0.476 [-0.679, -0.286]}} \\
Qwen3.5 & Hub & 6 & \UnavailableValue{\mbox{-0.113 [-0.332, 0.090]}} & \UnavailableValue{\mbox{-0.247 [-0.486, -0.000]}} & \textbf{\mbox{-1.930 [-2.375, -1.496]}} & \textbf{\mbox{-0.938 [-1.245, -0.624]}} \\
Qwen3.5 & Hub & 8 & \textbf{\mbox{-0.340 [-0.598, -0.094]}} & \UnavailableValue{\mbox{-0.329 [-0.584, -0.083]}} & \textbf{\mbox{-1.672 [-1.996, -1.344]}} & \textbf{\mbox{-0.369 [-0.650, -0.087]}} \\
\bottomrule
\end{tabularx}
\end{table}

\subsection{Scope of the extension}
\label{app:transfer-scope}

For Gemma, the joint null
for the control-adjusted order contrasts is rejected in three non-$K_4$
families at both tested sizes and in a fourth family at $n=6$. These held-out results show that
the order dependence of Gemma also occurs when the final graph is not the complete graph $K_4$ of the
core study. Together with the result of the core study for two models, they extend the evidence for
order dependence across models and graph topologies.

We also specified a stronger nested breadth claim before held-out analysis: at
least three of five graph families had to show order dependence in at least two of the
three models, at both $n=6$ and $n=8$ for every contributing model--family pair. Let $p_{gfn}$ be the raw Monte Carlo $p$-value for
model $g$, graph family $f$, and node count $n$, with the fixed value one
for ineligible configurations. The nested calculation is
\[
 b_{gf}=\max\{p_{gf6},p_{gf8}\},\qquad
 c_f=\min\{1,2b_{(2),f}\},\qquad
 p_{\mathrm{breadth}}=\min\{1,3c_{(3)}\}.
\]
The maximum requires evidence at both sizes. Here $b_{(2),f}$ is the second
smallest of the three model values within family $f$, and $c_{(3)}$ is
the third smallest of the five family values. The latter two steps are
Bonferroni partial-conjunction calculations valid under arbitrary dependence.
They use the raw values of the configurations. Applied separately to $Q_E$ and $Q_A$, this rule gives
$p=\TransferBreadthP$ for each. The breadth criterion is therefore not met.
Because ineligible
configurations enter the nested calculation with the fixed value $p=1$, this result limits the
breadth across models.

Inference is conditional on the ten fixed topology templates and their held-out
instances. The joint tests allow the contrasts to differ in sign across conditions.

The extension measures complete-answer likelihoods, with free generation used
only to check parsing in the eligibility rule;
\Cref{tab:calibration-protocols} compares the accuracy of the generated answers
with that of complete-answer scoring. Its scope is behavioral; the internal interventions
belong to the core study.

\section{Representational Similarity Results}
\label{app:similarity}

For each graph instance and input modality, we form four
history-difference vectors per model: two question types crossed with
update-relevant and control roles. Representational similarity is the Spearman
correlation between the models' six pairwise cosine dissimilarities at a
fixed location. Thus the analysis compares the organization of history
differences within each model's own hidden-state coordinates.

\textbf{Pre-answer position.} At the final prompt token the question has
been read, the four history-difference vectors of an instance differ from one
another, and the six dissimilarities are all distinct. Cross-model
representational similarity at this position is $.060$ for text (95\% CI
[$-.076$, .188]) and $-.024$ for images ([$-.181$, .138]). At this position, the two models do not share a rank
ordering of the six pairwise dissimilarities.

\begin{table}[!b]
\centering
\footnotesize
\caption{Complete results on representational similarity. The estimate for a
location averages, over instances, the Spearman correlation between the two models' vectors of
six RDM distances.
The second-update
correlation is fixed by the prompt design (\Cref{app:similarity}). Intervals
are obtained by resampling the matched graph instances.}
\label{tab:geometry-full}
\rowcolors{2}{gwtablebodya}{gwtablebodyb}
\begin{tabularx}{\textwidth}{l >{\raggedright\arraybackslash}X r r r l}
\toprule
\rowcolor{gwtableheader}
\makecell[l]{\textcolor{white}{\bfseries Input} \\
  \textcolor{white}{\bfseries modality}}
& \textcolor{white}{\bfseries Quantity}
& \textcolor{white}{\bfseries Estimate}
& \textcolor{white}{\bfseries 95\% CI}
& \textcolor{white}{\bfseries Holm $p$}
& \textcolor{white}{\bfseries Interpretation} \\
\midrule
text & \textbf{pre-answer correlation} & \textbf{0.060} & \textbf{[-0.076, 0.188]} & -- & empirical result \\
text & second-update correlation & 0.964 & [0.948, 0.979] & -- & fixed by design \\
text & second update $-$ pre-answer & 0.905 & [0.774, 1.043] & $1.19\!\times\!10^{-7}$ & one term fixed \\
\midrule
image & \textbf{pre-answer correlation} & \textbf{-0.024} & \textbf{[-0.181, 0.138]} & -- & empirical result \\
image & second-update correlation & 0.964 & [0.949, 0.979] & -- & fixed by design \\
image & second update $-$ pre-answer & 0.988 & [0.821, 1.147] & $1.19\!\times\!10^{-7}$ & one term fixed \\
\bottomrule
\end{tabularx}
\end{table}

\textbf{Second-update span.} In the prompt the question follows both
updates (\Cref{app:task-primary}), so the states at the second-update tokens
are fixed before the question is read. The vectors of an update-relevant question
and of its matched control are identical in all 24 instances and both
modalities, and between the two question types the vectors differ only by
numerical noise. This noise makes
the rank vectors nonconstant, so the inclusion rule of
\Cref{app:method-details-geometry} retained all 24 instances. In every
instance and for each model, two of the six dissimilarities are zero up to
floating-point rounding and the other four are tied, so Spearman's
coefficient between two such vectors depends only on how rounding orders the
two zeros. For each modality it is $1.000$ in 11 instances, $.980$ in 3, and
$.920$ in 10, with mean $.964$. The second-update
correlation in \Cref{tab:geometry-full} is therefore
fixed by the prompt design, and the paired difference between the two locations in
\Cref{eq:geometry-contrast} contains this fixed value as one of its two terms.

The analysis uses the four combinations of question type and role, the prespecified layers, and the pooling rule specified in
\Cref{app:method-details-geometry,app:sites}.

\section{Intervention and Selectivity Results}
\label{app:intervention}

\subsection{Interpolation curves}
\label{app:intervention-curves}

The behavioral response to interpolation differs by location. At the
second-update span, the direction-aligned interaction remains close to zero
across the five strengths. At the pre-answer position, it grows with the weight of the matched donor
state, reaching $.802$--$.960$ of the observed H1 interaction
at full strength. \Cref{tab:alpha-curves} gives every point estimate.
The two directions interchange the target and donor histories within the same graph
instance.

\begin{table}[!htbp]
\centering
\small
\caption{Complete normalized intervention curves. Each cell is the
direction-specific held-out estimate at the
indicated $\alpha$, divided by the same model's fixed observed H1 interaction.
A value of one indicates an effect equal to that interaction.
The intervals at full strength and the
prespecified decisions appear in \Cref{tab:intervention-endpoints}. $12\leftarrow21$ denotes an
$H_{12}$ target with an $H_{21}$ donor, and conversely for
$21\leftarrow12$.}
\label{tab:alpha-curves}
\rowcolors{2}{gwtablebodya}{gwtablebodyb}
\begin{tabularx}{\textwidth}{l >{\raggedright\arraybackslash}X c r r r r r}
\toprule
\rowcolor{gwtableheader}
\textcolor{white}{\bfseries Model}
& \textcolor{white}{\bfseries Location}
& \textcolor{white}{\bfseries Direction}
& \textcolor{white}{$0$}
& \textcolor{white}{$.25$}
& \textcolor{white}{$.5$}
& \textcolor{white}{$.75$}
& \textcolor{white}{$1$} \\
\midrule
Qwen3-VL & second-update span & $12\leftarrow21$ & 0.000 & 0.005 & -0.005 & 0.002 & -0.009 \\
Qwen3-VL & second-update span & $21\leftarrow12$ & 0.000 & -0.011 & -0.004 & -0.038 & 0.005 \\
Qwen3-VL & pre-answer & $12\leftarrow21$ & 0.000 & 0.205 & 0.454 & 0.721 & 0.960 \\
Qwen3-VL & pre-answer & $21\leftarrow12$ & 0.000 & 0.209 & 0.468 & 0.724 & 0.955 \\
\midrule
Gemma & second-update span & $12\leftarrow21$ & 0.000 & 0.009 & 0.001 & -0.001 & 0.003 \\
Gemma & second-update span & $21\leftarrow12$ & 0.000 & -0.010 & -0.019 & 0.001 & -0.004 \\
Gemma & pre-answer & $12\leftarrow21$ & 0.000 & 0.226 & 0.421 & 0.628 & 0.804 \\
Gemma & pre-answer & $21\leftarrow12$ & 0.000 & 0.181 & 0.379 & 0.574 & 0.802 \\
\bottomrule
\end{tabularx}
\end{table}

The estimates at intermediate strengths describe the response along the fixed interpolation
path. Confirmatory decisions use patching at full
strength and the location-specific criteria in
\Cref{app:method-details-intervention}.

\subsection{Decisions at full patching strength}
\label{app:intervention-endpoints}

Patching at full strength meets the prespecified location-specific criteria in both
models (\Cref{tab:intervention-endpoints}). At the second-update span, all four normalized intervals lie
strictly within $[-.20,.20]$, satisfying the equivalence criterion in both
directions for both models.

\begin{table}[!htbp]
\centering
\small
\caption{Interventions at full strength and prespecified decisions.
The second-update equivalence criterion requires both directional normalized
95\% intervals for a model to lie strictly within $[-.20,.20]$. The pre-answer
causal-influence criterion requires, in each direction, a positive raw-effect
interval, positive effects in at least 18 of 24 matched instances, and a normalized
point estimate of at least $.20$. Normalized intervals are the limits of the raw
bootstrap interval divided by the fixed observed H1 estimate; the bootstrap resamples
the numerator.}
\label{tab:intervention-endpoints}

\rowcolors{3}{gwtablebodya}{gwtablebodyb}
\begin{tabularx}{\textwidth}{l c >{\centering\arraybackslash}X l}
\toprule
\rowcolor{gwtableheader}
\multicolumn{4}{l}{\textcolor{white}{\bfseries Second-update equivalence}} \\
\rowcolor{gwtableheader}
\textcolor{white}{\bfseries Model}
& \textcolor{white}{\bfseries Direction}
& \textcolor{white}{\bfseries Normalized estimate [95\% CI]}
& \textcolor{white}{\bfseries Equivalence decision} \\
\midrule
Qwen3-VL & $12\leftarrow21$ & $-0.009\;[-0.041, 0.023]$ & equivalent \\
Qwen3-VL & $21\leftarrow12$ & $0.005\;[-0.031, 0.040]$ & equivalent \\
Gemma & $12\leftarrow21$ & $0.003\;[-0.024, 0.033]$ & equivalent \\
Gemma & $21\leftarrow12$ & $-0.004\;[-0.029, 0.022]$ & equivalent \\
\bottomrule
\end{tabularx}

\vspace{4pt}

\rowcolors{3}{gwtablebodya}{gwtablebodyb}
\begin{tabularx}{\textwidth}{l c r r >{\centering\arraybackslash}X l}
\toprule
\rowcolor{gwtableheader}
\multicolumn{6}{l}{\textcolor{white}{\bfseries Pre-answer causal influence}} \\
\rowcolor{gwtableheader}
\textcolor{white}{\bfseries Model}
& \textcolor{white}{\bfseries Direction}
& \shortstack{\textcolor{white}{\bfseries Raw estimate} \\
  \textcolor{white}{\bfseries [95\% CI]}}
& \shortstack{\textcolor{white}{\bfseries Positive} \\
  \textcolor{white}{\bfseries /24}}
& \shortstack{\textcolor{white}{\bfseries Normalized estimate} \\
  \textcolor{white}{\bfseries [95\% CI]}}
& \shortstack{\textcolor{white}{\bfseries Causal-influence} \\
  \textcolor{white}{\bfseries decision}} \\
\midrule
Qwen3-VL & $12\leftarrow21$ & $5.552\;[3.573, 7.656]$ & 21/24 &
$0.960\;[0.618, 1.324]$ & supported \\
Qwen3-VL & $21\leftarrow12$ & $5.521\;[3.542, 7.594]$ & 21/24 &
$0.955\;[0.613, 1.314]$ & supported \\
Gemma & $12\leftarrow21$ & $2.952\;[2.312, 3.593]$ & 23/24 &
$0.804\;[0.630, 0.979]$ & supported \\
Gemma & $21\leftarrow12$ & $2.943\;[2.286, 3.638]$ & 24/24 &
$0.802\;[0.623, 0.991]$ & supported \\
\bottomrule
\end{tabularx}
\end{table}

At the pre-answer position, each direction has a positive unnormalized
interval, positive effects in at least 21 of 24 matched instances, and a normalized
point estimate above $.20$. Both models therefore satisfy the prespecified
causal-influence criterion in both directions. Normalized intervals condition
on the fixed observed H1 denominator, whereas the unnormalized contrast is the
causal estimand (\Cref{app:method-details-intervention}).

\subsection{Selectivity controls}
\label{app:intervention-selectivity}

The available controls do not meet the joint selectivity criterion in either
model. \Cref{tab:selectivity-details} separates three kinds of evidence:
the identity check of the patching operation; the collateral ratio and the structured-control share, which
measure margin changes on matched controls; and comparisons using random
perturbations or alternative donors. Reinserting the original state has zero effect in
every model--direction pair. Qwen3-VL remains below the $.33$ threshold
for all ten random-direction comparisons, but exceeds it for the collateral and
structured-control comparisons in both directions, both different-question
donors, and both same-answer donors. Gemma exceeds the threshold for nine of
ten random-direction controls, both different-question donors, one same-answer
donor, and the collateral ratio in one direction. Thus, at least one available
small-effect control exceeds its threshold in
every model--direction pair.

\begin{table}[!htbp]
\centering
\small
\newcommand{\ThresholdExceeded}[1]{\textbf{#1}\textsuperscript{$\dagger$}}
\caption{Complete pre-answer selectivity results. Identity entries report
zero change. The collateral ratio compares the absolute margin change on
control questions with that on update-relevant questions; the structured share measures the
control contribution to the signed interaction. Random and alternative-donor
entries give the absolute aggregate effect divided by the matched-history effect
in the same direction. Bold $\dagger$ marks a ratio above the prespecified
$.33$ ceiling. Random directions 0--4 use the
five seeds listed in \Cref{app:method-details-selectivity}, in that order.
All 384 cross-type comparisons per model are unavailable; the cross-type criterion
is a positive-transfer requirement.
The left side of each arrow is the target history.}
\label{tab:selectivity-details}
\rowcolors{3}{gwtablebodya}{gwtablebodyb}
\begin{tabularx}{\columnwidth}{>{\raggedright\arraybackslash}p{.28\columnwidth}
  *{4}{>{\centering\arraybackslash}X}}
\toprule
\rowcolor{gwtableheader}
& \multicolumn{2}{c}{\textcolor{white}{\bfseries Qwen3-VL}}
& \multicolumn{2}{c}{\textcolor{white}{\bfseries Gemma}} \\
\rowcolor{gwtableheader}
\textcolor{white}{\bfseries Check or statistic}
& \textcolor{white}{$12\leftarrow21$}
& \textcolor{white}{$21\leftarrow12$}
& \textcolor{white}{$12\leftarrow21$}
& \textcolor{white}{$21\leftarrow12$} \\
\midrule
Identity & 0.000 & 0.000 & 0.000 & 0.000 \\
\rowcolor{gwtablegroup}
\multicolumn{5}{l}{\textbf{Margin changes on matched controls}} \\
Collateral ratio & \ThresholdExceeded{1.015} & \ThresholdExceeded{1.021} & 0.328 & \ThresholdExceeded{0.343} \\
Structured share & \ThresholdExceeded{0.460} & \ThresholdExceeded{0.457} & 0.196 & 0.188 \\
\rowcolor{gwtablegroup}
\multicolumn{5}{l}{\textbf{Random perturbations and alternative donors}} \\
Random direction 0 & 0.092 & 0.045 & \ThresholdExceeded{0.660} & \ThresholdExceeded{1.796} \\
Random direction 1 & 0.043 & 0.060 & \ThresholdExceeded{0.439} & \ThresholdExceeded{0.846} \\
Random direction 2 & 0.026 & 0.008 & \ThresholdExceeded{0.450} & \ThresholdExceeded{1.829} \\
Random direction 3 & 0.056 & 0.026 & \ThresholdExceeded{0.986} & \ThresholdExceeded{1.284} \\
Random direction 4 & 0.011 & 0.053 & 0.063 & \ThresholdExceeded{1.561} \\
Same answer & \ThresholdExceeded{0.430} & \ThresholdExceeded{2.777} & 0.119 & \ThresholdExceeded{1.678} \\
Different question & \ThresholdExceeded{1.927} & \ThresholdExceeded{1.938} & \ThresholdExceeded{1.542} & \ThresholdExceeded{1.401} \\
\rowcolor{gwtablegroup}
\multicolumn{5}{l}{\textbf{Positive transfer}} \\
Cross-type & \multicolumn{4}{c}{\UnavailableValue{unavailable}} \\
\bottomrule
\end{tabularx}
\end{table}

The planned cross-type control is unavailable under the prespecified pre-answer
design. Its additive reference vector requires exact agreement in layer,
shape of the recorded states, number of selected tokens, and absolute prompt positions. No complete
leave-one-out set of 23 source instances from the other question type satisfies all four
requirements, so 384 comparisons per model are unavailable.
The negative selectivity decision rests on
the multiple available controls
that exceed the threshold for each model.

The ratios are point summaries over 24 held-out matched instances.
The joint rule, including the distinct positive
cross-type requirement, is defined in \Cref{app:method-details-selectivity}.

\section{Exploratory Study Across Graph Families and Sizes}
\label{app:broader-experiments}

This earlier study compares a single graph-changing update with a
state-preserving instruction, before and after a correct final-state
description. It first screens for competence on the graph questions, then examines
where the contrast between the two update conditions recurs, and a follow-up
varies the input modality and the final-state description to find the
task conditions that produce it. The study motivated the later held-out
evaluations, which use independent instances
(\Cref{tab:experiments-overview}).

\subsection{Graph suite}
\label{app:broader-variable-suite}

The suite crosses seven deterministic graph families with supported node
counts in $\{4,6,8,10\}$, producing 26 settings, each one graph family at one
size. Each instance is
a pair of graphs that differ by one target-edge change. Text and image inputs
describe the same graphs, while the questions adapt to graph size
and cover edge existence, degree, connectivity, shortest path, and component
count. \Cref{tab:atlas-suite} states the intended structural role and the
sizes of every family. The same edge change can merge components, create a local motif, alter the
redundancy of paths, or complete a dense subgraph, so results are reported for each
setting. These 26 settings each change one edge;
the ten templates in the held-out extension
(\Cref{app:transfer-design}) use two-edge
constructions.

\begin{table}[ht]
\centering
\small
\caption{Graph suite of the exploratory study. Each row is a deterministic graph family, and the listed node counts give 26 settings. The final column gives the structural role of the changed edge.}
\label{tab:atlas-suite}
\rowcolors{2}{gwtablebodya}{gwtablebodyb}
\begin{tabularx}{\columnwidth}{l c X}
\toprule
\rowcolor{gwtableheader}
\textcolor{white}{\bfseries Graph family} & \textcolor{white}{\bfseries Node counts} & \textcolor{white}{\bfseries Structural role} \\
\midrule
Balanced bridge & 4, 6, 8, 10 & Component merge, reachability, and distance \\
Path--cycle closure & 4, 6, 8, 10 & Distance revision without a connectivity change \\
Triangle closure & 4, 6, 8, 10 & Local motif, endpoint degree, and distance \\
Hub attachment & 4, 6, 8, 10 & Shorter paths from a peripheral node through the hub \\
Symmetry-breaking chord & 6, 8, 10 & A chord changes cycle symmetry and distances \\
Bottleneck bypass & 6, 8, 10 & An additional connection between two dense subgraphs \\
Redundant dense edge & 4, 6, 8, 10 & Completion of a near-clique with limited global change \\
\bottomrule
\end{tabularx}
\end{table}

\subsection{Competence screening}
\label{app:broader-competence}

The study uses Qwen3.5-9B
\citep{qwen2026qwen35} and Gemma-4-12B-it
\citep{gemmateam2026gemma4}. Both also appear in the held-out topology
extension, which uses its own competence screening and evaluation splits
(\Cref{app:topology-transfer}).

The screening examines whether a model can answer questions about a directly
presented final graph before any contrast between conditions is examined.
Eligibility is decided separately
for every model, modality, and setting from six graph pairs
and both edit directions. It requires a parsing rate of at least
$.98$, edge-existence accuracy of at least $.90$, and accuracy of at least $.70$
in every supported downstream question type.

Each combination of graph pair, modality, and edit direction contains one
target-edge question, $\binom n2-1$ other adjacency questions, two update-relevant
and two unchanged degree questions, one unchanged connectivity question, and one
update-relevant and one unchanged shortest-path question. A further connectivity
question and a component-count question are update-relevant when the edit changes
components and unchanged otherwise.

The six graph pairs are partitioned in advance into two fixed halves.
Eligibility uses all six pairs, and the aggregation of exploratory patterns
below also requires both halves to pass. An additional
class-balanced adjacency check requires both present-edge recall and
absent-edge specificity to reach $.90$.

\begin{table}[ht]
\centering
\footnotesize
\setlength{\tabcolsep}{4.2pt}
\caption{Competence screening in the exploratory study. Rows are the 26 settings and columns cross model with input modality. A green check means every direct-task criterion was met; a gray dash means at least one was not. The dash denotes ineligibility. Eligibility depends on the direct tasks for six matched graph pairs and both edit directions.}
\label{tab:atlas-competence-matrix}
\rowcolors{3}{gwtablebodya}{gwtablebodyb}
\begin{tabularx}{\columnwidth}{>{\raggedright\arraybackslash}X r *{4}{>{\centering\arraybackslash}X}}
\toprule
\rowcolor{gwtableheader}
& & \multicolumn{2}{c}{\textcolor{white}{\bfseries Qwen3.5-9B}} & \multicolumn{2}{c}{\textcolor{white}{\bfseries Gemma-4-12B-it}} \\
\rowcolor{gwtableheader}
\textcolor{white}{\bfseries Graph family} & \textcolor{white}{$n$} & \textcolor{white}{\bfseries Image} & \textcolor{white}{\bfseries Text} & \textcolor{white}{\bfseries Image} & \textcolor{white}{\bfseries Text} \\
\midrule
Balanced bridge & 4 & \PassCell & \PassCell & \PassCell & \PassCell \\
 & 6 & \UnavailableCell & \UnavailableCell & \PassCell & \UnavailableCell \\
 & 8 & \UnavailableCell & \UnavailableCell & \UnavailableCell & \UnavailableCell \\
 & 10 & \UnavailableCell & \UnavailableCell & \UnavailableCell & \UnavailableCell \\
\addlinespace[1.2pt]
Path--cycle closure & 4 & \UnavailableCell & \PassCell & \PassCell & \PassCell \\
 & 6 & \UnavailableCell & \UnavailableCell & \UnavailableCell & \UnavailableCell \\
 & 8 & \UnavailableCell & \UnavailableCell & \UnavailableCell & \UnavailableCell \\
 & 10 & \UnavailableCell & \UnavailableCell & \UnavailableCell & \UnavailableCell \\
\addlinespace[1.2pt]
Triangle closure & 4 & \PassCell & \PassCell & \PassCell & \PassCell \\
 & 6 & \PassCell & \PassCell & \PassCell & \PassCell \\
 & 8 & \PassCell & \PassCell & \PassCell & \PassCell \\
 & 10 & \PassCell & \PassCell & \PassCell & \PassCell \\
\addlinespace[1.2pt]
Hub attachment & 4 & \PassCell & \PassCell & \PassCell & \PassCell \\
 & 6 & \PassCell & \PassCell & \PassCell & \PassCell \\
 & 8 & \UnavailableCell & \PassCell & \UnavailableCell & \UnavailableCell \\
 & 10 & \UnavailableCell & \PassCell & \UnavailableCell & \UnavailableCell \\
\addlinespace[1.2pt]
Symmetry-breaking chord & 6 & \UnavailableCell & \UnavailableCell & \UnavailableCell & \PassCell \\
 & 8 & \UnavailableCell & \UnavailableCell & \UnavailableCell & \PassCell \\
 & 10 & \UnavailableCell & \UnavailableCell & \UnavailableCell & \UnavailableCell \\
\addlinespace[1.2pt]
Bottleneck bypass & 6 & \UnavailableCell & \UnavailableCell & \UnavailableCell & \PassCell \\
 & 8 & \UnavailableCell & \UnavailableCell & \UnavailableCell & \PassCell \\
 & 10 & \UnavailableCell & \UnavailableCell & \UnavailableCell & \PassCell \\
\addlinespace[1.2pt]
Redundant dense edge & 4 & \UnavailableCell & \PassCell & \PassCell & \PassCell \\
 & 6 & \UnavailableCell & \PassCell & \UnavailableCell & \PassCell \\
 & 8 & \UnavailableCell & \UnavailableCell & \UnavailableCell & \PassCell \\
 & 10 & \UnavailableCell & \UnavailableCell & \UnavailableCell & \PassCell \\
\midrule
\rowcolor{gwtablegroup}
\textbf{Eligible settings} & & \textbf{7} & \textbf{12} & \textbf{10} & \textbf{17} \\
\bottomrule
\end{tabularx}
\end{table}

\Cref{tab:atlas-competence-matrix} gives all $26\times4$ eligibility
decisions. Qwen3.5-9B passes in 7 image and 12 text settings; Gemma passes in 10 image
and 17 text settings. Seventeen combinations of setting and modality are eligible for
both models.

\subsection{Exploratory condition contrasts}
\label{app:broader-history-effects}

The analysis compares a graph-changing update with the same instruction applied to
a graph in which the target edge is already in the requested state, and evaluates both conditions
without and with a complete, correct final-graph description. Within each graph
pair and question type, the correct-answer margin under the graph-changing update is subtracted from that
under the state-preserving update. The signed contrast is this difference for update-relevant questions
minus the corresponding difference for matched controls. The contrasts of the matched question
groups are then averaged within the pair. Write this contrast as $C^0$ without
a description and $C^F$ with one. For graph-changing histories, a separate
quantity $S$ is the initial-state answer's log score minus the final-state
answer's log score, averaged over update-relevant questions whose answers
differ between states.

Five prespecified patterns summarize the exploratory results. A positive
\emph{pre-description contrast} concerns $C^0$, and a positive
\emph{post-description contrast} concerns $C^F$. A \emph{signed contrast
reduction} concerns $C^0-C^F$ in a question type that already shows a positive $C^0$.
H2 instead compares absolute aggregate magnitudes.

\emph{Initial-answer preference} requires positive $S$ after a correct
description in at least two eligible question types. \emph{Preference disagreement
across question types} instead concerns opposite signs of $S$ across
question types without a description.

\textbf{Prerequisites.} Support for a pattern is evaluated separately by input modality and edit
direction. An eligible downstream question type must have complete matched
groups, a parsing rate of at least $.98$, and an accuracy of the most likely candidate answer of at least $.70$
when the final graph is given directly and in both state-preserving conditions. Update
incorporation is checked on target-edge questions in the graph-changing conditions
before and after the correct description: the accuracy of the freely generated answer and that of the most likely
candidate answer must each reach $.85$, and the median final-minus-initial answer
log-score must be positive.

\textbf{Positive contrasts and preferences.} For the first four patterns, a
question-type effect has stable positive
support when all six pair contributions are present, at least four are
positive, and the mean is positive in each fixed replicate half. In addition,
its mean divided by its sample standard deviation must be at least $.25$
(or the variance must be zero with a positive mean). For pre- and
post-description contrasts, a matched candidate-accuracy contrast of at least
$.10$ is an alternative to this standardized-margin condition. The standardized-margin
condition alone applies to signed contrast reduction and initial-answer
preference. Signed reduction must satisfy its rule in the same question type
as a supported pre-description contrast. Initial-answer preference requires
stable positive support in at least two eligible question types.

\textbf{Opposite preferences across question types.} Preference disagreement
uses a different rule: in the graph-changing condition
without a description, eligible question types must have initial-minus-final score
contrasts with opposite signs. Each included question type must have an absolute
standardized mean of at least $.25$, or a nonzero mean with zero variance.

\textbf{Selection criterion and units of counting.} For a pattern to be selected as the subject of a later study,
supporting entries must also pass the competence screening
in both fixed halves. At least four settings from at least two
graph families must support a pattern within a fixed model, modality, and
edit direction.

\begin{table}[ht]
\centering
\footnotesize
\setlength{\tabcolsep}{3.4pt}
\caption{Exploratory patterns in the order defined in the text. Entries give the number of supporting settings, with the number of represented graph families in parentheses. Green bold entries meet the selection criterion; blue entries have some support but do not meet it. Columns separate input modality and edit direction. Qwen3.5 and Gemma denote Qwen3.5-9B and Gemma-4-12B-it.}
\label{tab:atlas-stage2-signatures}
\rowcolors{3}{gwtablebodya}{gwtablebodyb}
\begin{tabularx}{\columnwidth}{l >{\raggedright\arraybackslash}X *{4}{>{\centering\arraybackslash}p{.085\columnwidth}}}
\toprule
\rowcolor{gwtableheader}
& & \multicolumn{2}{c}{\textcolor{white}{\bfseries Image}} & \multicolumn{2}{c}{\textcolor{white}{\bfseries Text}} \\
\rowcolor{gwtableheader}
\textcolor{white}{\bfseries Model} & \textcolor{white}{\bfseries Exploratory pattern} & \textcolor{white}{\bfseries Add} & \textcolor{white}{\bfseries Remove} & \textcolor{white}{\bfseries Add} & \textcolor{white}{\bfseries Remove} \\
\midrule
Qwen3.5 & Pre-description contrast & \textcolor{gwtableblue}{2 (2)} & 0 (0) & \textcolor{gwpass}{\bfseries 7 (3)} & \textcolor{gwtableblue}{2 (1)} \\
 & Post-description contrast & 0 (0) & \textcolor{gwtableblue}{2 (2)} & \textcolor{gwpass}{\bfseries 6 (3)} & \textcolor{gwtableblue}{3 (2)} \\
 & Signed contrast reduction & \textcolor{gwtableblue}{2 (2)} & 0 (0) & \textcolor{gwpass}{\bfseries 5 (2)} & \textcolor{gwtableblue}{2 (1)} \\
 & Initial-answer preference & 0 (0) & 0 (0) & 0 (0) & 0 (0) \\
  & Preference disagreement across question types & \textcolor{gwtableblue}{1 (1)} & 0 (0) & 0 (0) & 0 (0) \\
\midrule
Gemma & Pre-description contrast & \textcolor{gwpass}{\bfseries 4 (4)} & \textcolor{gwpass}{\bfseries 5 (2)} & \textcolor{gwpass}{\bfseries 13 (5)} & \textcolor{gwpass}{\bfseries 13 (6)} \\
 & Post-description contrast & \textcolor{gwtableblue}{1 (1)} & \textcolor{gwpass}{\bfseries 5 (3)} & \textcolor{gwpass}{\bfseries 4 (2)} & \textcolor{gwpass}{\bfseries 11 (5)} \\
 & Signed contrast reduction & \textcolor{gwtableblue}{2 (2)} & \textcolor{gwpass}{\bfseries 4 (2)} & \textcolor{gwpass}{\bfseries 13 (5)} & \textcolor{gwpass}{\bfseries 10 (5)} \\
 & Initial-answer preference & 0 (0) & 0 (0) & 0 (0) & 0 (0) \\
  & Preference disagreement across question types & 0 (0) & 0 (0) & 0 (0) & 0 (0) \\
\bottomrule
\end{tabularx}
\end{table}

\begin{table}[b]
\centering
\footnotesize
\setlength{\tabcolsep}{3.4pt}
\caption{Support in both models for text input with edge addition. Entries give the number of supporting settings, with graph families in parentheses. Shared counts the settings that support the pattern in both models; the final column lists these settings.}
\label{tab:atlas-stage2-overlap}
\rowcolors{2}{gwtablebodya}{gwtablebodyb}
\begin{tabularx}{\columnwidth}{l c c c X}
\toprule
\rowcolor{gwtableheader}
\textcolor{white}{\bfseries Pattern} & \textcolor{white}{\bfseries Qwen3.5} & \textcolor{white}{\bfseries Gemma} & \textcolor{white}{\bfseries Shared} & \textcolor{white}{\bfseries Shared settings} \\
\midrule
Pre-description contrast & 7 (3) & 13 (5)  & 5 (3) & Triangle closure ($n=6,8,10$), hub attachment ($n=6$), redundant dense edge ($n=4$) \\
Post-description contrast & 6 (3)  & 4 (2) & 4 (2) & Triangle closure ($n=6,8,10$), redundant dense edge ($n=4$) \\
Signed contrast reduction & 5 (2) & 13 (5)  & 4 (2) & Triangle closure ($n=6,8,10$), hub attachment ($n=6$) \\
\bottomrule
\end{tabularx}
\end{table}

\Cref{tab:atlas-stage2-signatures} counts supporting settings and graph
families separately within each
modality and edit direction. Both models meet the selection criterion for
pre-description contrast, post-description contrast, and signed reduction
for text input with edge addition.
\Cref{tab:atlas-stage2-overlap} gives the overlap between the models in that
condition: five settings support the pre-description contrast in both,
while four support each of the other two patterns. In both models,
initial-answer preference does not meet the selection criterion.

\subsection{Follow-up on a four-node dense graph}
\label{app:broader-anchor-b}

The follow-up varies the input modality and the final-state description
for the addition of one redundant edge to a dense four-node graph. It used Qwen3-VL-8B-Instruct
\citep{bai2025qwen3vl} and Gemma on 16 matched graph pairs, before the held-out data of the
core study were first accessed.

Let $s\in\{\mathrm{text},\mathrm{image}\}$ denote the input modality and
$t\in\{\mathrm{none},\mathrm{text},\mathrm{image}\}$ the added final-state
description. Here $m_{\mathrm{noop}}$ is the margin under a state-preserving
instruction and $m_{\mathrm{edit}}$ under a graph-changing instruction. The
shortest-path contrast for a combination of input modality and description is
\begin{equation}
R_{s,t}
=
\bigl(m_{\mathrm{noop}}-m_{\mathrm{edit}}\bigr)_{\mathrm{update\text{-}relevant}}
-
\bigl(m_{\mathrm{noop}}-m_{\mathrm{edit}}\bigr)_{\mathrm{matched\ control}},
\label{eq:anchor-b-route-effect}
\end{equation}
formed within each graph pair before aggregation. It is the control-adjusted contrast
between the state-preserving and the graph-changing update without a description, or the
remaining contrast after a correct description in the specified format.

\begin{table}[ht]
\centering
\footnotesize
\setlength{\tabcolsep}{3.5pt}
\caption{Follow-up on a four-node dense graph, using 16 matched graph pairs. Each entry reports the mean control-adjusted margin contrast and its 95\% paired-bootstrap interval. The contrast is the state-preserving-minus-graph-changing difference for update-relevant questions minus that for matched controls. Bold intervals exclude zero. Text and image descriptions give the correct final graph.}
\label{tab:anchor-b-route-effects}
\rowcolors{2}{gwtablebodya}{gwtablebodyb}
\begin{tabularx}{\columnwidth}{l l *{2}{>{\centering\arraybackslash}X}}
\toprule
\rowcolor{gwtableheader}
\textcolor{white}{\bfseries Input modality} & \textcolor{white}{\bfseries Final-state description} & \textcolor{white}{\bfseries Qwen3-VL} & \textcolor{white}{\bfseries Gemma} \\
\midrule
Text & None & \makecell[c]{\textbf{-7.641 [-10.109, -5.187]}} & \makecell[c]{-1.609 [-4.223, 0.516]} \\
 & Correct text & \makecell[c]{\textbf{-3.844 [-6.656, -1.109]}} & \makecell[c]{\textbf{-1.055 [-1.970, -0.149]}} \\
 & Correct image & \makecell[c]{0.031 [-0.594, 0.625]} & \makecell[c]{\textbf{2.133 [1.293, 3.078]}} \\
\midrule
Image & None & \makecell[c]{\textbf{4.453 [2.438, 6.828]}} & \makecell[c]{\textbf{3.200 [2.239, 4.121]}} \\
 & Correct text & \makecell[c]{0.969 [-0.211, 2.281]} & \makecell[c]{\textbf{0.477 [0.223, 0.739]}} \\
 & Correct image & \makecell[c]{\textbf{1.523 [0.406, 2.758]}} & \makecell[c]{-0.039 [-0.953, 0.891]} \\
\bottomrule
\end{tabularx}
\end{table}

\Cref{tab:anchor-b-route-effects} shows that the contrast varies
across input modalities and final-state descriptions, and its sign
differs between the models. These observations guided the design of the core study.

\subsection{Relation to the held-out studies}
\label{app:broader-heldout-k4}
\label{app:broader-heldout-studies}

The follow-up and the core study share a four-node dense graph but use
different contrasts. The exploratory study and its follow-up compare one
graph-changing update with a state-preserving one. The core study instead
starts from $K_4$ with two missing edges, applies both graph-changing additions in
opposite orders, and compares update histories that reach the identical $K_4$. Its
H1 estimand is the prespecified interaction defined in
\Cref{eq:primary-estimand}, with the full specification in
\Cref{app:method-details-estimands}.
The held-out H2/H3 diagnostic retains a one-update comparison, but evaluates
absolute aggregate attenuation and the stale-image contrast under its own
prespecified rules.

The topology extension preserves the reversed-order comparison on larger,
non-complete templates. The core study and the topology extension each use independent held-out instances.

\section{Evaluation Scope and Provenance}
\label{app:provenance}

\subsection{Evaluation scope}

\textbf{Core models on $K_4$.}
Per model, the 24 held-out matched instances supply 384 prompts with
matched histories and 576 prompts for each of the four description conditions used in H2
and H3. Each of the 384 activation records
contains the hidden states at both internal locations. The 192 prompt pairs with matched histories yield
$192\times2\times2\times5=3{,}840$ interventions: two directions, two locations,
and five strengths. There are also 3,072 available control interventions and
384 unavailable cross-type comparisons per model. All use the same 24
instances as units of analysis.

\textbf{Held-out topology extension.}
Three models are evaluated on five graph families at $n\in\{6,8\}$.
The ten fixed templates each have 32 held-out instances, yielding
320 instances and 7,680 evaluated prompts per model, or 23,040 overall.
\Cref{app:transfer-design,app:transfer-checkpoints} give the composition of these
prompts and the eligibility decisions.

\subsection{Development and held-out decisions}

\textbf{Core $K_4$ study.}
Separate development examples fixed the positive $H_{21}-H_{12}$ orientation.
The two models, estimands, internal locations, intervention strengths, control
rules, and statistical tests were fixed before the 24 held-out instances were
evaluated once. These choices were recorded in a private analysis plan.
The further models (\Cref{app:further-checkpoints}) and the wording
control (\Cref{app:wording-control}) were scored on the same 24 instances after
the core study, and the joint test applied to the further models was fixed
before they were scored.

\textbf{Held-out topology extension.}
The splits use distinct instance identifiers: eight screening instances per
family--size combination determine eligibility without reference to the order contrasts, four development
instances support integrity checks, and 32 held-out instances supply the final
statistics. Families, sizes, conditions, competence and
update-incorporation prerequisites, joint statistics, multiplicity correction, and
the cross-model breadth rule were fixed before held-out evaluation
(\Cref{app:transfer-design,app:transfer-estimands,app:transfer-scope}).

\subsection{Reproduction materials}

The code, the model revisions and configurations, and a sample of the prompts
and scores are available at \coderepo, and the project page is at
\projectpage. On the held-out prompts of the
core study, the released code reproduces all 24 instance effects of both core
models exactly, as well as the results of activation patching in \Cref{sec:exp-internal} at
both internal locations. The specifications appear in
\Cref{app:task,app:models-locations,app:method-details,app:topology-transfer};
\Cref{app:broader-experiments} describes the separate exploratory study.

\end{document}